%% file: main.tex
\documentclass[10pt,twocolumn,letterpaper]{article}
\usepackage[pagenumbers]{preprint}

\input{preamble}

\title{\sophytitlemark: Physically Plausible Video Generation via Self-Distillation}

\author{Md Haider Zama \quad David Romero \quad Salman Khan \quad Ivan Laptev \quad Fabio Pizzati\\
Mohamed bin Zayed University of Artificial Intelligence (MBZUAI)\\
Abu Dhabi, United Arab Emirates\\
{\tt\small \{md.zama, david.romero, salman.khan, ivan.laptev, fabio.pizzati\}@mbzuai.ac.ae}\\
{\small Project page: \url{https://haiderzm.github.io/sophy/}}
}

\begin{document}
\maketitle
\input{sec/0_abstract}    
\input{sec/1_intro}
\input{sec/2_related}

\input{sec/3_method}
\input{sec/4_experiments}
\input{sec/5_conclusions}

{
    \small
    \bibliographystyle{ieeenat_fullname}

\input{main.bbl}
}

\input{sec/X_suppl}

\end{document}

%% file: preamble.tex
\usepackage{adjustbox}
\usepackage{amsmath}

\usepackage{xspace}
\usepackage{booktabs}
\usepackage{booktabs,subcaption,pgfplots}
\pgfplotsset{compat=1.18}
\usepackage{graphicx,array,xcolor}
\usepackage{mwe} %
\usepackage{graphicx,array,xcolor}
\usepackage{mwe} %
\definecolor{keyframegreen}{HTML}{175C38}
\definecolor{errorred}{HTML}{E74C3C}

\usepackage{multicol}
\usepackage{enumitem}
\usepackage{multirow}
\usepackage{colortbl}

\definecolor{linkblue}{rgb}{0.21,0.49,0.74}
\usepackage[pagebackref,breaklinks,colorlinks,allcolors=linkblue]{hyperref}

\DeclareRobustCommand{\methodname}{{\fontencoding{T1}\fontfamily{bch}\fontseries{b}\fontshape{it}\selectfont SoPhy}\xspace}
\newsavebox{\sophynamebox}
\DeclareRobustCommand{\sophytitlemark}{%
  \sbox{\sophynamebox}{\methodname{}}%
  \mbox{%
    \raisebox{-0.3em}{%
      \includegraphics[height=3.5ex]{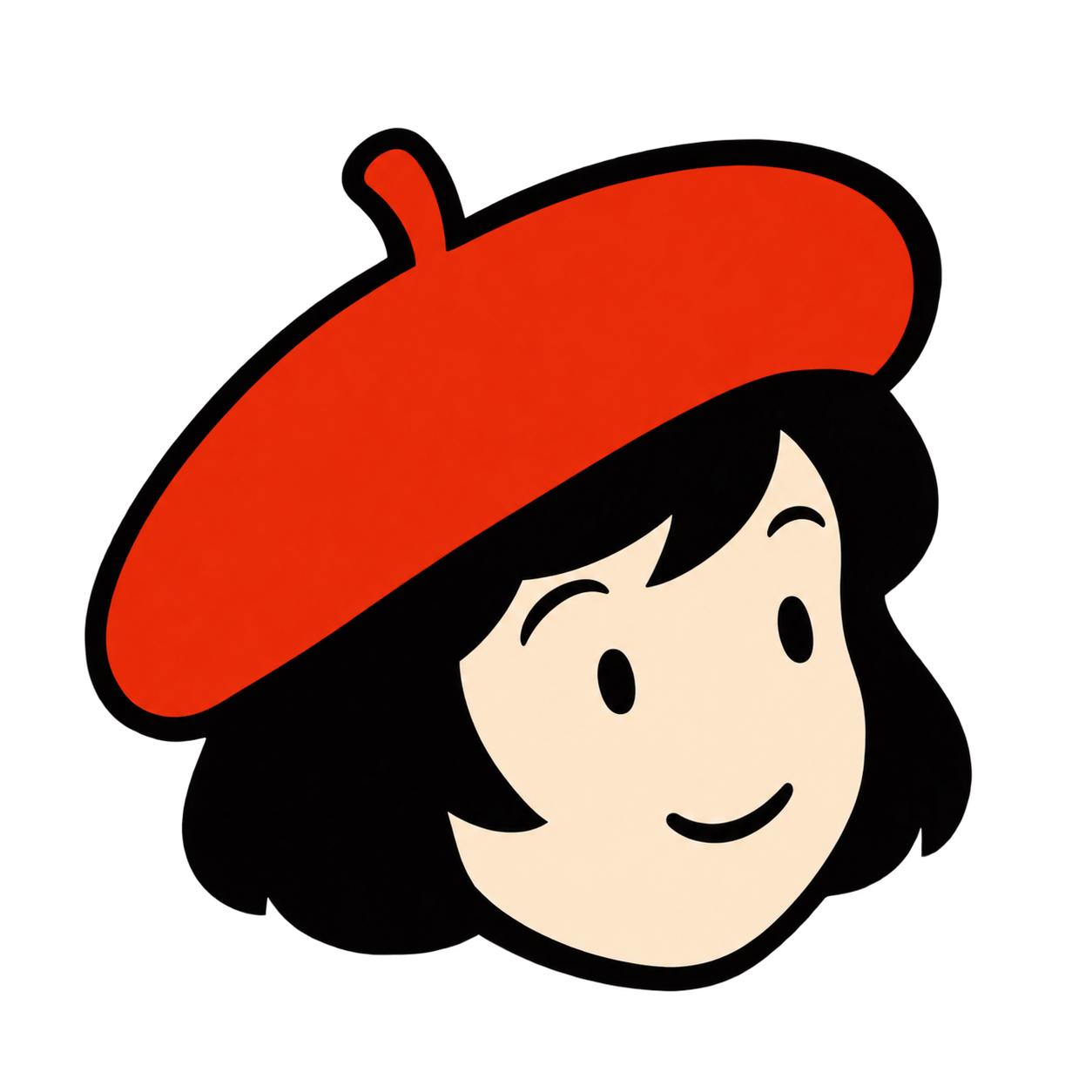}}%
    \kern.19em\usebox{\sophynamebox}%
  }%
}

%% file: sec/0_abstract.tex
\begin{abstract}
Video diffusion models can synthesize visually realistic scenes but often struggle to generate physically plausible motion and interactions. Recent approaches address this limitation by transferring knowledge from separately pretrained video understanding models. We investigate whether useful physical guidance can instead be obtained from the generative model itself. Our approach builds on a simple observation: conditioning a video model on sparse keyframes improves the physical plausibility of the videos generated through interpolation. Motivated by this property, we introduce \methodname{}, a method for improving physical plausibility with self-distillation. We first adapt a pretrained video diffusion model to keyframe interpolation and use it as a teacher for a student without the additional keyframe information. By aligning pairwise relations between their intermediate features, we transfer the physical plausibility benefits of interpolation to video generation. We update the teacher through an exponential moving average of the student to benefit from improved physical plausibility. Our experiments demonstrate improved physical plausibility over representation alignment baselines using large pretrained models.\looseness=-1
\end{abstract}

%% file: sec/1_intro.tex
\begin{figure}
    \centering
    \includegraphics[width=\linewidth]{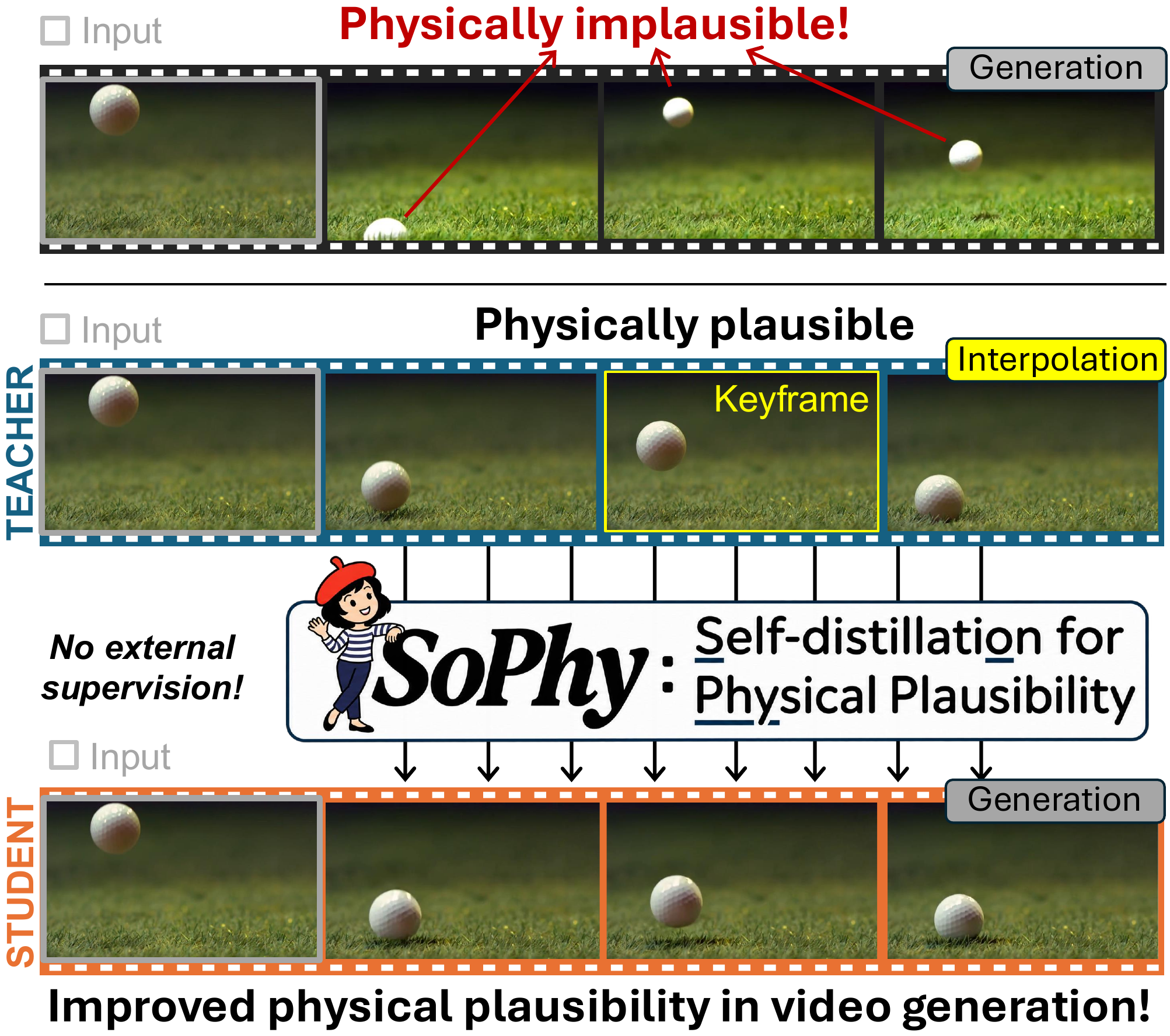}
    \caption{\textbf{Interpolation as teacher.} Video models exhibit limited physical plausibility during generation (top). We observe that the same model produces more physically plausible videos when conditioned on keyframes for interpolation (middle). \methodname{} exploits this property through teacher-student self-distillation to train video generators yielding more physically plausible outputs (bottom).}
    \label{fig:teaser}
\end{figure}

\section{Introduction}
\label{sec:introduction}
Video diffusion models have made substantial progress in synthesizing realistic scenes and complex motion. However, visual quality does not ensure physical plausibility: objects may change shape, move inconsistently, or interact in ways that violate basic physical constraints. These limitations affect the realism of generated content and hinder the use of video models as world simulators.

Recent approaches improve physical plausibility by transferring knowledge from self-supervised video models pretrained on large video collections. For instance, VideoREPA~\cite{zhang2025videorepa} identifies a gap in physical understanding between a video diffusion model and a separately pretrained video encoder, and aligns their representations to improve generation. While effective, this strategy derives its supervision from an external encoder. The benefit of this supervision may depend on the physical knowledge that the encoder provides beyond that already captured by the target generator. As video models become more capable, this advantage should not be taken for granted. Rather than assuming such a gap, we investigate whether useful physical guidance can be obtained from the generative model itself by providing it with additional information about the scene evolution.

Our starting point is a simple observation: providing a video model with a few keyframes can substantially improve the physical plausibility of the frames generated between them. These keyframes constrain the evolution of the scene, while leaving the model to infer the missing motion and interactions. As shown in Figure~\ref{fig:teaser}, the model can produce more plausible dynamics when interpolating than when generating without these observations. This gap suggests that the model can use its learned commonsense knowledge effectively when part of the scene evolution is given. Our intuition is to turn this capability into a training signal for video generation.

This behavior is reminiscent of the generation--verification gap observed in language models, which can verify factual answers more reliably than they generate them~\cite{davidson2026future}. Although interpolation and verification are different tasks, both suggest that generation alone may not fully reveal the capabilities available under additional guidance. In our setting, sparse keyframes provide this guidance, allowing us to construct a more informed teacher from the video model itself.

Motivated by this observation, we introduce \methodname{}:
\underline{S}elf-distillati\underline{o}n for
\underline{Phy}sical Plausibility.
We first adapt a pretrained video diffusion model to keyframe interpolation. We then use it as a teacher for a student that receives only the conditioning available at inference. By aligning pairwise relations between their intermediate features, we transfer the teacher's guidance to the student without requiring the additional keyframes at generation time. During training, we update the teacher through an exponential moving average of the student.

Our supervision is constructed directly from the training videos, requiring neither an external teacher model nor specific datasets or annotations. The framework can be applied flexibly to either text-to-video (T2V) or image-to-video (I2V) generation tasks by adapting the conditioning available to the student.
Our contributions are the following:
\begin{itemize}[topsep=2pt,itemsep=0pt,parsep=0pt]
    \item We identify keyframe interpolation as supervision for improving physical plausibility in video generation.
    \item We propose \methodname{}, a self-distillation framework that transfers physical knowledge from a keyframe-informed teacher derived from the generative model itself.
    \item We evaluate \methodname{} in image-to-video and text-to-video use cases, demonstrating improved physical plausibility in the generated videos.
\end{itemize}

%% file: sec/2_related.tex
\section{Related work}
\label{sec:related}

\paragraph{Conditional video generation}

Video diffusion models are trained with a range of conditioning signals: text~\cite{wan2025,cogvideox,hunyuanvideo},
a first frame for I2V generation~\cite{svd,cosmos,magi1}, 
and richer inputs that fix large parts of the output: spatial control maps in the style of ControlNet~\cite{controlnet}
such as depth, edges or segmentation~\cite{videocomposer,cosmos_transfer}, camera trajectories~\cite{cameractrl},
motion trajectories~\cite{motion_prompting}, arbitrary frames and masks~\cite{vace}, reference and multi-shot
context~\cite{contextmaster}, sparse keyframe controls~\cite{sparsectrl}, or pairs of keyframes~\cite{generative_inbetweening}.
With keyframes, the model
only has to fill in the motion between known states, a far more constrained task than predicting the future from a
single frame; VChain~\cite{vchain} and Chain-of-Events~\cite{chain_of_events} exploit this at inference by first
generating intermediate keyframes with a multimodal model. Such approaches require stronger conditioning at test
time. We instead use it as \emph{privileged information during training only}: a keyframe-conditioned model acts as a teacher for an I2V student that receives only the first frame and the prompt (or only the
prompt, for T2V).

\vspace{-5px}
\paragraph{Representation alignment for videos}
REPA~\cite{yu2025repa} showed that aligning diffusion-transformer features with a pretrained self-supervised encoder
improves image generation. VideoREPA~\cite{zhang2025videorepa} extends this to video with a token-relation distillation
loss towards V-JEPA~2~\cite{vjepa2} or VideoMAE~V2~\cite{videomaev2}, improving physical plausibility;
MoAlign~\cite{moalign} aligns with a motion-centric subspace. Recently, PhysAlign~\cite{physalign} added 3D guidance to representation alignment, still using VideoREPA as physical feature guidance. Other works rely on the generator's own representations: VideoJAM~\cite{videojam} predicts motion
jointly with appearance, DiTFlow~\cite{Pondaven_2025_CVPR} shows that cross-frame attention encodes motion, and probing
studies decode physical plausibility from intermediate diffusion-transformer layers~\cite{invisible_hand}. We also use token-relation distillation, but the target comes from the same model conditioned on keyframes (an EMA teacher) rather
than from external networks. Closest to our setting is HPSD~\cite{hpsd}, where one model acts as teacher with a
privileged first frame and prompt and as text-to-video student (see also MILD~\cite{static_to_dynamic} for distillation
from image experts). Unlike HPSD, our privileged information is temporal (future keyframes of the ground truth video), we align
intermediate token relations rather than output velocities, and we train on videos without sampling student
rollouts, targeting physical plausibility. 

\vspace{-5px}
\paragraph{Physical plausibility in video generation}
Despite their visual quality, video generators frequently violate basic physics, as measured by recent physical benchmarks that analyze outputs explicitly~\cite{physicsiq,phyco,pisa,newtphys}, use video-language judges~\cite{videophy,videophy2,phygenbench}, or compare likelihoods of valid and violating
videos~\cite{likephys}. One line of work makes the physics an explicit input~\cite{phyco,physvid,physgen,force_prompting,kinemask}, requiring additional guidance at test time. NewtonGen uses motion predicted by a learned Newtonian dynamics model and rendered through optical-flow control~\cite{newtongen}. Post-training approaches fine-tune on simulated videos with object-level rewards~\cite{pisa} or optimize verifiable kinematic rewards derived from optical flow~\cite{newtonrewards}; others
fine-tune on videos annotated with physical categories, adding physics-specific expert attention heads and a physical
classifier~\cite{wisa}, or inject physics through predicted world-model features~\cite{physvideogenerator},
simulation-based 4D supervision~\cite{phys4d}, or physical reasoning with language models~\cite{diffphy}. Inference-time methods instead
spend additional compute per sample, searching or selecting trajectories with a latent world model as
reward~\cite{yuan2026inference}, the generator's own self-score~\cite{proprio}, or geometric verifiers on frozen image
encoders~\cite{geophys}. We need no extra inputs or external encoder: the physical prior is distilled into the weights of the model during fine-tuning.

%% file: sec/3_method.tex
\begin{figure*}[t]
    \centering
    \includegraphics[width=\linewidth]{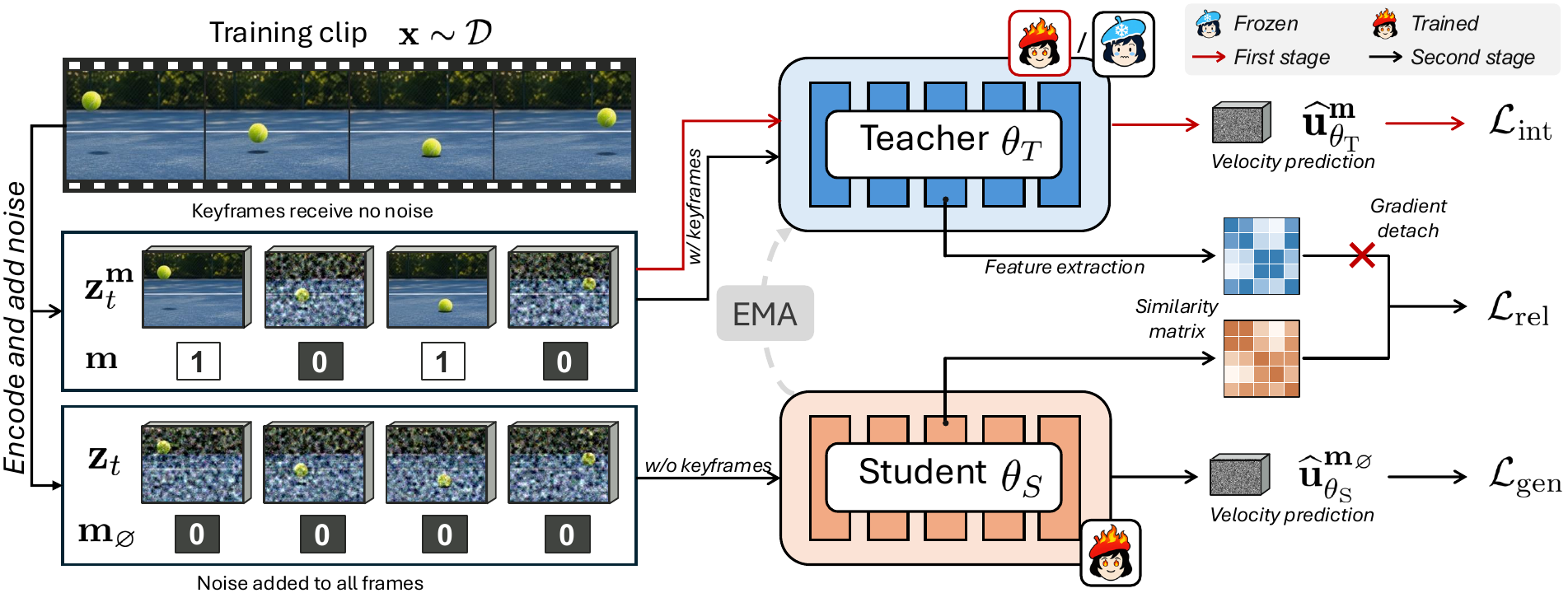}
    \caption{\textbf{\methodname overview (T2V).} We train in two stages. First, we train our model for interpolation, using original videos where noise is injected in parts of the frames. Secondly, we do not propagate the gradient in the interpolation teacher model and we align the representation extracted by the student in fully noised videos. We also update the teacher weights with exponential moving average (EMA).}
    \label{fig:pipeline}
\end{figure*}

\section{Method}
\label{sec:method}

We now introduce \methodname. In short, we first train a teacher for keyframe interpolation in Section~\ref{sec:keyframe-interpolation}, unlocking better physical plausibility in generated videos. In Section~\ref{sec:feature-relation-distillation}, we use the teacher's intermediate features to supervise a student conditioned only on the first frame and the text prompt (or on the prompt alone for text-to-video). Section~\ref{sec:student-training} describes the joint training objective and the teacher update.

\subsection{Video interpolation for physical plausibility}
\label{sec:keyframe-interpolation}

To use our training strategy, it is necessary that the video model that we aim to finetune supports interpolation tasks, alongside pure generation. While alternatives exist in literature~\cite{vace}, we propose a minimal first-stage training strategy inspired by~\cite{cosmos} to adapt our model to an interpolation task, represented in Figure~\ref{fig:pipeline} with red arrows. Let $\mathcal{D}$ denote a dataset of training videos and let $\mathbf{x}\sim\mathcal{D}$ be a video sampled from this dataset. For the sake of explanation, we assume a text-conditional setup, where we omit the conditioning prompt from the equations for brevity. Our mechanism can be applied for image-to-video, with additional first-frame conditioning, without loss of generality. We use the pretrained video encoder $\mathcal{E}$ to obtain the clean latent representation $\mathbf{z}=\mathcal{E}(\mathbf{x})$. Here, $\mathbf{x}\in\mathbb{R}^{F\times C\times H\times W}$ and $\mathbf{z}\in\mathbb{R}^{f\times c\times h\times w}$, with axes ordered as frames, channels, height, and width. Assuming a rectified flow matching~\cite{liu2022flow} objective, at timestep $t\in[0,1]$ we interpolate linearly between the clean latent and Gaussian noise,
\begin{equation}
    \mathbf{z}_t
    =
    (1-t)\mathbf{z}+t\boldsymbol{\epsilon},
    \qquad
    \boldsymbol{\epsilon}\sim\mathcal{N}(\mathbf{0},\mathbf{I}),
    \label{eq:forward-diffusion}
\end{equation}
The noise $\boldsymbol{\epsilon}$ is sampled independently at each latent entry. The velocity along this path is $\mathbf{u}=\partial_t\mathbf{z}_t=\boldsymbol{\epsilon}-\mathbf{z}$. Given $\mathbf{z}_t$ and $t$, the velocity model $v_\theta$, with parameters $\theta$, predicts $\mathbf{u}$ through the per-video flow-matching objective%

\begin{equation}
    \mathcal{L}_{\mathrm{FM}}(\theta)
    =
    \left\|
        v_\theta(\mathbf{z}_t,t)
        -
        \mathbf{u}
    \right\|_2^2.
    \label{eq:diffusion-loss}
\end{equation}

\noindent Now, to adapt the denoiser to interpolation, we provide it with the content and temporal positions of randomly selected keyframes. We sample a binary mask $\mathbf{m}\in\{0,1\}^{f\times1\times h\times w}$ directly in latent space. Its value is one at every spatial position of each selected keyframe, and zero throughout the unobserved frames. Note that since we operate in a latent space, any keyframe in $z$ can correspond to multiple adjacent frames in $x$, depending on $\mathcal{E}$. Assuming at most $K<f$ ground-truth keyframes, we sample at most $K < f$ ground-truth keyframe positions from a mixture of patterns: no keyframes, a short prefix starting at the initial latent frame, evenly spaced positions, and random positions. We use the mask to modify the input of Eq.~\eqref{eq:forward-diffusion}, injecting noise only on a subset of the latent indices. This is:\looseness=-1%

\begin{equation}
    \mathbf{z}_t^{\mathbf{m}}
    =
    \mathbf{m}\odot\mathbf{z}
    +
    (\mathbf{1}-\mathbf{m})\odot\mathbf{z}_t,
    \label{eq:keyframe-input}
\end{equation}
where $\odot$ denotes elementwise multiplication and the mask is broadcast across latent channels. The observed frames retain their clean latents, while all unobserved frames are perturbed at the same noise level.

To condition the generation on clean frames, we concatenate $\mathbf{m}$ to $\mathbf{z}_t^{\mathbf{m}}$ along the channel dimension so that the denoiser can identify the observed frames. We write $\widehat{\mathbf{u}}_\theta^{\mathbf{m}}=v_\theta(\mathbf{z}_t^{\mathbf{m}},\mathbf{m},t)$ for its prediction with this input. Since the velocity target applies to the unobserved frames, we restrict Eq.~\eqref{eq:diffusion-loss} to those frames:%

\begin{equation}
    \mathcal{L}_{\mathrm{int}}(\theta,\mathbf{m})
    =
    \left\|
        (\mathbf{1}-\mathbf{m})\odot
        \left(
            \widehat{\mathbf{u}}_\theta^{\mathbf{m}}
            -
            \mathbf{u}
        \right)
    \right\|_2^2.
    \label{eq:masked-denoising}
\end{equation}
In practice, we average this loss over the unobserved frames, so that its scale does not depend on the number of keyframes.
Finally, we initialize the teacher parameters $\theta_{\mathrm T}$ from the pretrained denoiser and fine-tune it with LoRA using the interpolation loss $\mathcal{L}_{\mathrm{int}}(\theta_{\mathrm T},\mathbf{m})$. The resulting model $v_{\theta_{\mathrm T}}$ serves as our interpolation teacher.

\subsection{Feature self-distillation}
\label{sec:feature-relation-distillation}

In a second stage of our method, we exploit the interpolation teacher to train a student velocity model $v_{\theta_{\mathrm S}}$, with parameters $\theta_{\mathrm S}$, to generate videos without observing any keyframe beyond its standard input, i.e.\ the first frame for image-to-video and none for text-to-video. For this, we aim to enforce that the feature relationships inside the network evolve in the same manner between student and teacher. Indeed, examples in literature~\cite{Pondaven_2025_CVPR, zhang2025videorepa} shows that cross-frame token correspondences provide motion cues. The teacher observes the outcome at later keyframes, so its feature relations can guide the student toward physically plausible motion consistent with that outcome. For each training video, the two models share the same flow time and noise sample. The teacher receives the keyframe mask $\mathbf{m}$, while the student receives the mask $\mathbf{m}_{\varnothing}$, which is one only on the initial latent frame for image-to-video and all-zero for text-to-video, where each entry denotes a whole latent frame. Hence, the student observes no keyframe beyond its standard input. Both inputs use the same $\mathbf{z}_t=(1-t)\mathbf{z}+t\boldsymbol{\epsilon}$ in Eq.~\eqref{eq:forward-diffusion}. At each teacher keyframe after the initial frame, Eq.~\eqref{eq:keyframe-input} provides the teacher with the clean latent and the student with its noisy counterpart.

Now, we distill how the teacher relates different parts of the video under this additional conditioning. Let $b$ denote a selected transformer block and let $v_\theta^{(b)}$ denote the velocity model evaluated up to the output of this block. We discard the output tokens belonging to the initial latent frame and index the remaining tokens in the same temporal and spatial order for both models. The resulting student and teacher features form matrices $\mathbf{s},\mathbf{t}\in\mathbb{R}^{N\times d_b}$, where $N$ is the total number of spatial tokens across the remaining latent frames and $d_b$ is the feature dimension of block $b$. The student and teacher features at position $i$ are
\begin{equation}
        \mathbf{s}_i
        =
        \left[
            v_{\theta_{\mathrm S}}^{(b)}
            \bigl(
                \mathbf{z}_t^{\mathbf{m}_{\varnothing}},
                \mathbf{m}_{\varnothing},
                t
            \bigr)
        \right]_i,
        \
        \mathbf{t}_i
        =
        \left[
            v_{\theta_{\mathrm T}}^{(b)}
            \bigl(
                \mathbf{z}_t^{\mathbf{m}},
                \mathbf{m},
                t
            \bigr)
        \right]_i.
    \label{eq:block-features}
\end{equation}
Here, $\mathbf{s}_i$ and $\mathbf{t}_i$ correspond to the same spatial position in the same latent frame. Similarly to VideoREPA~\cite{zhang2025videorepa}, we use pairwise feature similarities as supervision. Note that differently from~\cite{zhang2025videorepa}, since the networks share the same architecture, \textit{we do not need to learn any mapping layer}, and we can natively exploit the signal coming from the teacher network. For two positions $i$ and $j$, the cosine similarity between $\mathbf{t}_i$ and $\mathbf{t}_j$ describes their relationship in the teacher's representation. We train the student to reproduce this similarity using its own features:
\begin{equation}
    \mathcal{L}_{\mathrm{rel}}
    =
    \sum_{i=1}^{N}\sum_{j=1}^{N}
    \frac{1}{Z_{ij}}
    \left|
        \frac{\mathbf{s}_i^\top\mathbf{s}_j}
             {\|\mathbf{s}_i\|_2\,\|\mathbf{s}_j\|_2}
        -
        \frac{\mathbf{t}_i^\top\mathbf{t}_j}
             {\|\mathbf{t}_i\|_2\,\|\mathbf{t}_j\|_2}
    \right|.
    \label{eq:sophy-loss}
\end{equation}
Here, \(Z_{ij}\) is the total number of within-frame token pairs if \(i\) and \(j\) share a frame, and of cross-frame token pairs otherwise. During training, we detach the teacher features so that the alignment loss updates only the student parameters.
\subsection{Teacher-student training}
\label{sec:student-training}

Following well-established practices in student-teacher learning~\cite{tarvainen2017mean}, we also use the new parameters of the student to update the teacher, whose ability to interpolate provides the feature targets in Eq.~\eqref{eq:sophy-loss}.
Indeed, improvements in the motion generated by the student may thus benefit the teacher during interpolation.

With $\mathbf{m}_{\varnothing}$, a single pass provides the velocity prediction $\widehat{\mathbf{u}}_{\theta_{\mathrm S}}^{\mathbf{m}_{\varnothing}}$ on all unobserved latent frames and the block features used for distillation. We define a generation loss as $\mathcal{L}_{\mathrm{gen}}=\mathcal{L}_{\mathrm{int}}(\theta_{\mathrm S},\mathbf{m}_{\varnothing})$, needed to enforce generative capabilities.
With $\mathcal{L}_{\mathrm{rel}}$, the full training loss for the student is:
\begin{equation}
    \mathcal{L}_{\mathrm{sophy}}
    =
    \mathcal{L}_{\mathrm{gen}}
    +\lambda_{\mathrm{rel}}\mathcal{L}_{\mathrm{rel}},
    \label{eq:training-loss}
\end{equation}
where $\lambda_{\mathrm{rel}}$ is a nonnegative weight.
Finally, starting from the interpolation teacher obtained in Section~\ref{sec:keyframe-interpolation}, we update its parameters after each student optimization step through an exponential moving average (EMA),
\begin{equation}
    \theta_{\mathrm T}
    \leftarrow
    \beta\,\theta_{\mathrm T}
    +
    (1-\beta)\,\theta_{\mathrm S},
    \qquad
    0\leq\beta<1.
    \label{eq:teacher-ema}
\end{equation}
Here, $\beta$ is the weight assigned to the previous teacher parameters, and $\theta_{\mathrm S}$ denotes the newly updated student parameters.
Averaging transfers persistent changes in the student while limiting the effect of a single update on the next teacher targets.
At inference, we condition the trained student $v_{\theta_S}$ on the text prompt (and, for I2V, the first frame) and generate the video from Gaussian noise with $m_\varnothing$.

%% file: sec/4_experiments.tex
\begin{table*}[t]
    \centering
    \small
    \setlength{\tabcolsep}{3pt}
    \renewcommand{\arraystretch}{1.12}

\newcommand{\refcell}[1]{%
    {\color{black!65}\mdseries\itshape #1}%
}    \begin{tabular*}{\textwidth}{
        @{}c@{\hspace{4pt}}l@{\hspace{6pt}}
        c@{\hspace{7pt}}
        c@{\extracolsep{\fill}}*{4}{c}|*{5}{c}@{}
    }
        & & &
        \multicolumn{5}{c}{\textbf{\textit{PhyCo}}}
        & \multicolumn{5}{c}{\textbf{\textit{Physics-IQ}}} \\
        \toprule

        & \textbf{Method} & \textbf{Params.}
        & \textbf{SP}$\uparrow$ & \textbf{SPT}$\uparrow$
        & \textbf{WSP}$\uparrow$ & \textbf{MSE}$\downarrow$
        & \textbf{Overall}$\uparrow$
        & \textbf{SP}$\uparrow$ & \textbf{SPT}$\uparrow$
        & \textbf{WSP}$\uparrow$ & \textbf{MSE}$\downarrow$
        & \textbf{Overall}$\uparrow$ \\
        \hline
        $\dagger$ & \refcell{\textit{PhyCo+ControlNet+VLM}~\cite{phyco}} & \refcell{2B}
        & - & -
        & - & -
        & -
        & - & - & - & - & \refcell{36.30} \\

        & \refcell{\textit{MAGI-1-4.5B}~\cite{magi1}} & \refcell{4.5B}
        & \refcell{0.317} & \refcell{0.167}
        & \refcell{0.199} & \refcell{0.0072}
        & \refcell{22.02}
        & \refcell{0.260} & \refcell{0.271} & \refcell{0.166}
        & \refcell{0.0127} & \refcell{21.98} \\

        & \refcell{\textit{CogVideoX-5B}~\cite{cogvideox}} & \refcell{5B}
        & \refcell{0.303} & \refcell{0.082} & \refcell{0.182}
        & \refcell{0.0059} & \refcell{18.31}
        & \refcell{0.327} & \refcell{0.199} & \refcell{0.231}
        & \refcell{0.0073} & \refcell{24.50} \\

        & \refcell{\textit{Wan2.2-TI2V-5B}~\cite{wan2025}} & \refcell{5B}
        & \refcell{0.265} & \refcell{0.084}
        & \refcell{0.156} & \refcell{0.0060}
        & \refcell{16.23}
        & \refcell{0.392} & \refcell{0.250} & \refcell{0.269}
        & \refcell{0.0071} & \refcell{29.69} \\

        \hline

        \multirow{6}{*}{%
            \rotatebox[origin=c]{90}{\footnotesize\bfseries Cosmos-2B}}
        & Pretrained & \multirow{6}{*}{2B}
        & 0.247 & 0.113 & 0.140 & 0.0125 & 15.43
        & 0.294 & 0.233 & 0.186 & 0.0179 & 21.97 \\
        
        & Teacher \scriptsize{(only first frame)} &
        & 0.304 & 0.137 & 0.174 & 0.0076 & 19.69
        & 0.348 & 0.288 & 0.233 & 0.0115 & 27.83 \\

        & SFT &
        & 0.372 & 0.354 & 0.231 & 0.0063 & 31.30
        & 0.363 & 0.373 & 0.256 & 0.0123 & 31.83 \\

        & VideoREPA~\cite{zhang2025videorepa} \scriptsize{w/ VideoMAE V2} &
        & 0.411 & 0.283 & 0.251 & 0.0053 & 30.96
        & 0.368 & 0.413 & 0.257 & 0.0086 & 33.75 \\

        & VideoREPA~\cite{zhang2025videorepa} \scriptsize{w/ V-JEPA 2} &
        & 0.411 & 0.368 & 0.259 & 0.0044 & 34.19
        & 0.366 & 0.446 & 0.243 & 0.0076 & 34.41 \\

        & \methodname{} (ours) &
        & \textbf{0.436} & \textbf{0.425} & \textbf{0.287}
        & \textbf{0.0041} & \textbf{37.84}
        & \textbf{0.380} & \textbf{0.477} & \textbf{0.268}
        & \textbf{0.0072} & \textbf{36.77} \\
        \bottomrule
    \multicolumn{13}{c}{$\dagger$: reported numbers from~\cite{phyco}. Uses additional information at inference time.}
    \end{tabular*}

    \caption{\textbf{Image-to-video benchmarks.} We evaluate on PhyCo (in-distribution) and Physics-IQ (out-of-distribution). SoPhy improves significantly over the baseline Cosmos-2B, and outperforms substantially feature alignment with VideoREPA with two large foundation models. We also verify that we improve performance over simple supervised finetuning on physics-aware data as in~\cite{phyco}, and our own trained teacher performance. Our model also performs better than larger pre-trained alternatives (top).
    }
    \label{tab:i2v-quantitative}
\end{table*}

\begin{figure*}[t]
    \centering
    \setlength{\tabcolsep}{0pt}
    \setlength{\arrayrulewidth}{0.4pt}
    \renewcommand{\arraystretch}{1}

    \newcommand{\framewidth}{\dimexpr(\linewidth-46.4pt)/8\relax}
    \newcommand{\frameheight}{\dimexpr(\linewidth-46.4pt)*9/128\relax}

    \newcommand{\sampleframe}[1]{%
        \includegraphics[
            width=\framewidth,
            height=\frameheight
        ]{#1}%
    }

    \setlength{\fboxsep}{0pt}     
    \setlength{\fboxrule}{1.2pt}  

    \newcommand{\keyimg}[1]{%
        \raisebox{\fboxrule}{%
            \fcolorbox{keyframegreen}{white}{%
                \includegraphics[
                    width=\dimexpr\framewidth-2\fboxrule\relax,
                    height=\dimexpr\frameheight-2\fboxrule\relax
                ]{#1}%
            }%
        }%
    }
    \newcommand{\errimg}[1]{%
        \raisebox{\fboxrule}{%
            \fcolorbox{errorred}{white}{%
                \includegraphics[
                    width=\dimexpr\framewidth-2\fboxrule\relax,
                    height=\dimexpr\frameheight-2\fboxrule\relax
                ]{#1}%
            }%
        }%
    }

    \newcommand{\rowlabel}[1]{%
        \makebox[18pt]{%
            \raisebox{\dimexpr\frameheight/2-\height/2\relax}[0pt][0pt]{%
                \rotatebox{90}{\footnotesize #1}%
            }%
        }%
    }

    \begin{tabular}{
        @{}c@{\hspace{4pt}}
        c@{\hspace{2pt}}c@{\hspace{2pt}}c@{\hspace{2pt}}c
        @{\hspace{6pt}}|@{\hspace{6pt}}
        c@{\hspace{2pt}}c@{\hspace{2pt}}c@{\hspace{2pt}}c@{}
    }
        & \multicolumn{4}{@{}c@{\hspace{12.4pt}}}{
            \textbf{\textit{PhyCo}}
        }
        & \multicolumn{4}{c}{
            \textbf{\textit{Physics-IQ}}
        } \\[4pt]

        \rowlabel{GT}
        & \keyimg{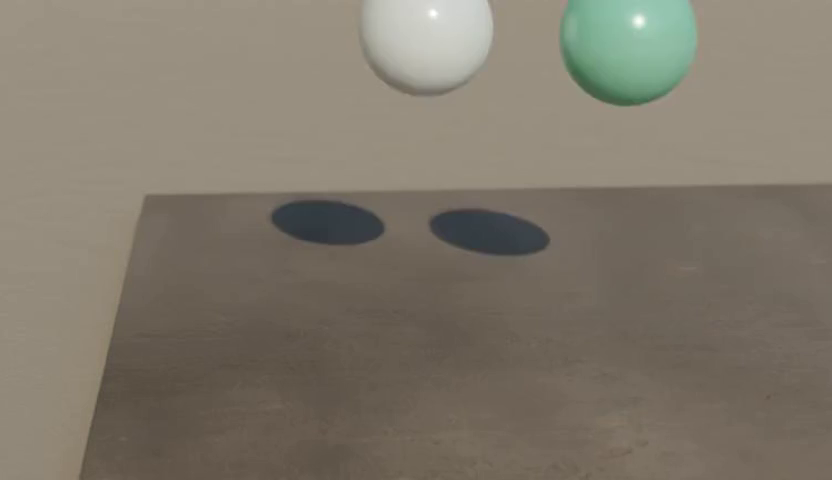}
        & \sampleframe{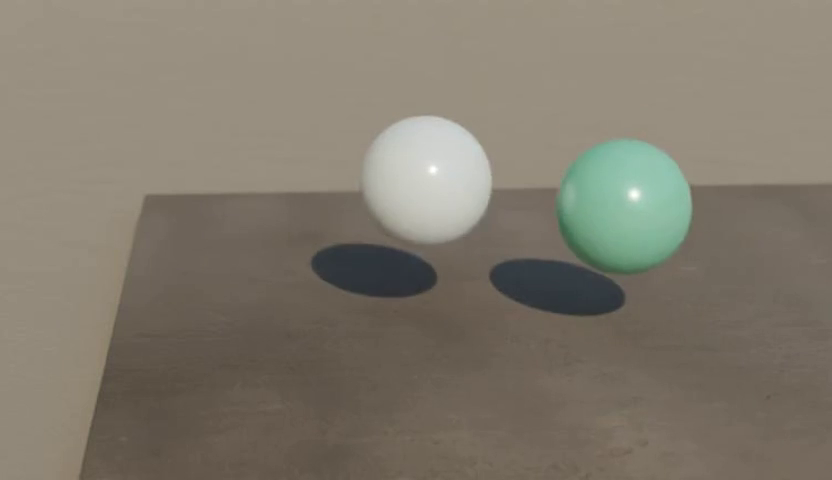}
        & \sampleframe{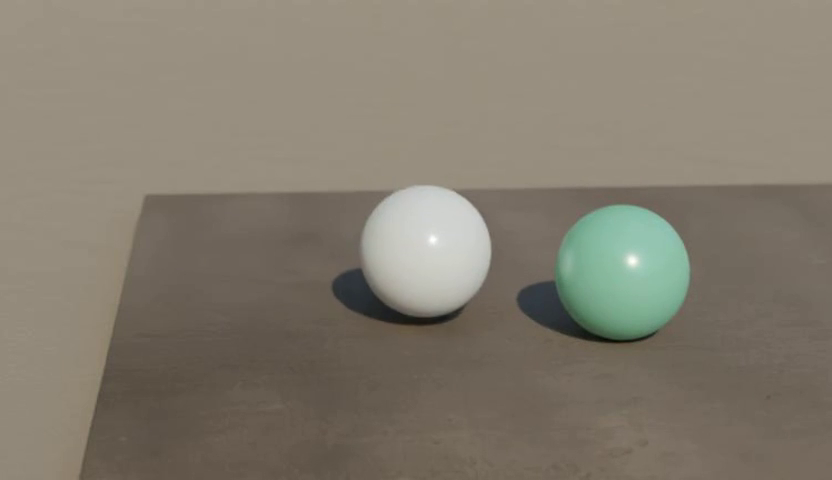}
        & \sampleframe{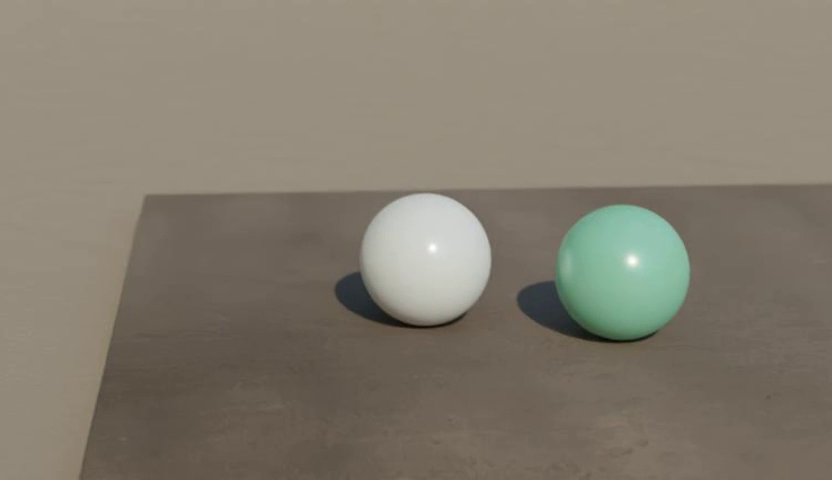}
        & \keyimg{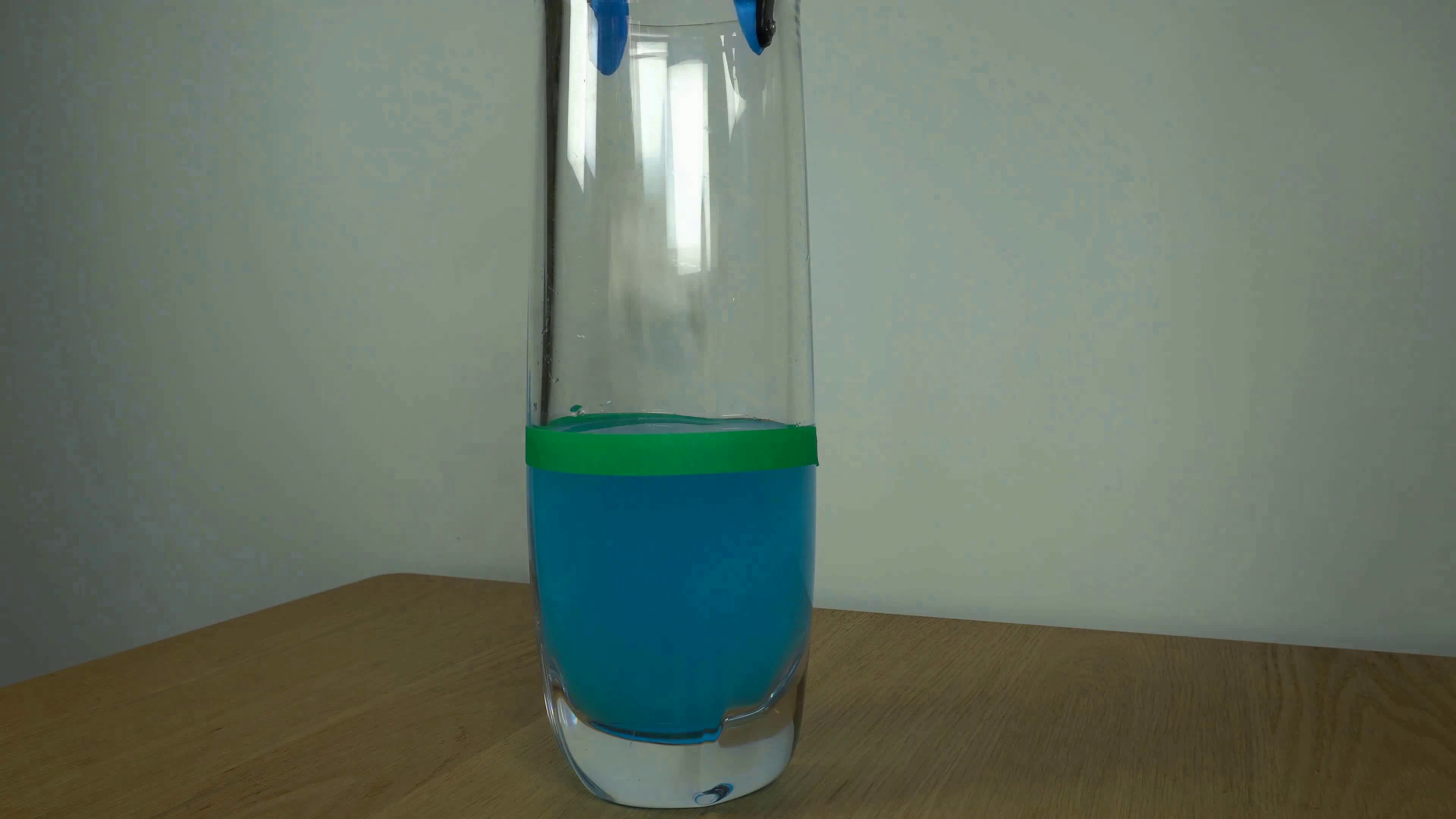}
        & \sampleframe{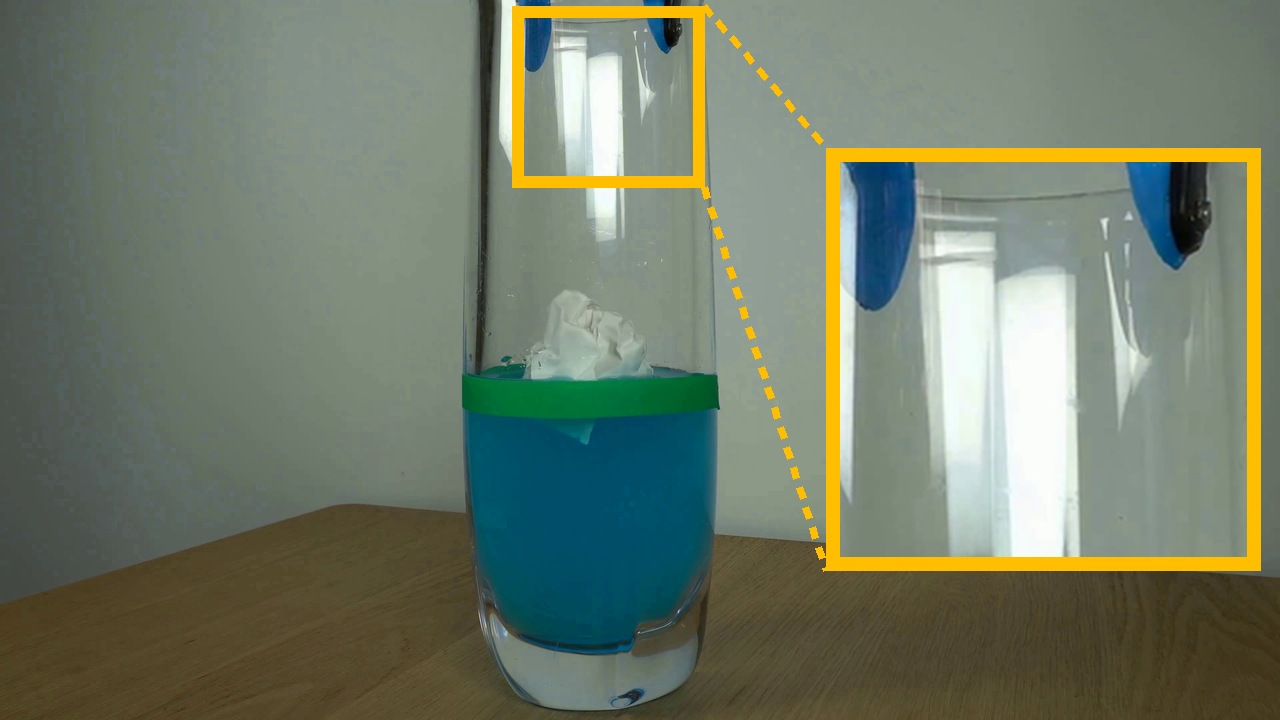}
        & \sampleframe{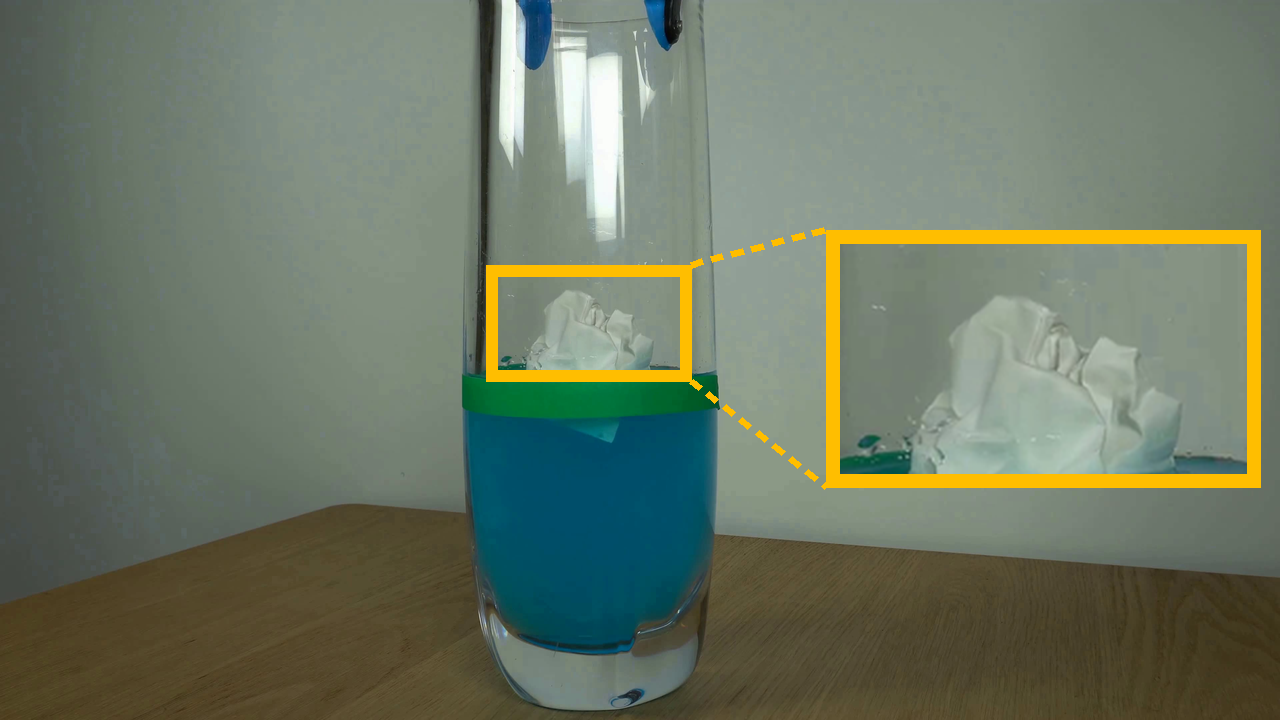}
        & \sampleframe{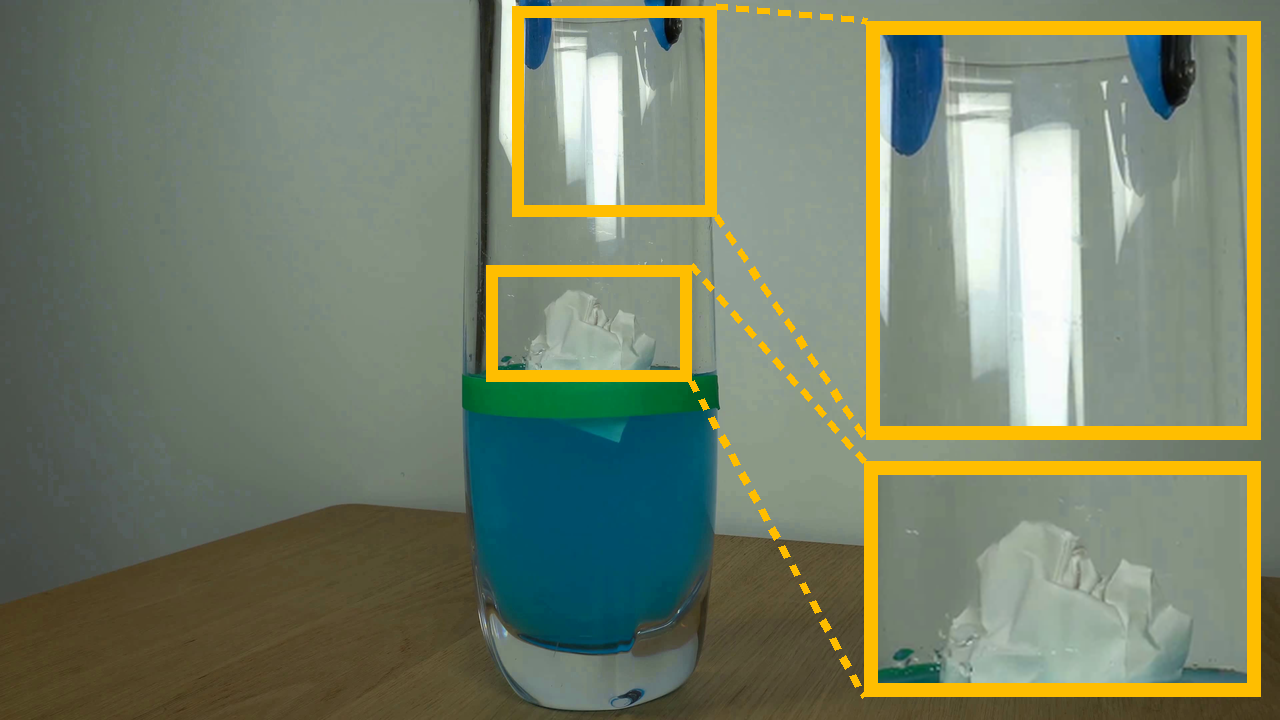} \\[2pt]

        \rowlabel{\shortstack{VideoREPA\\w/ V-JEPA 2}}
        & \keyimg{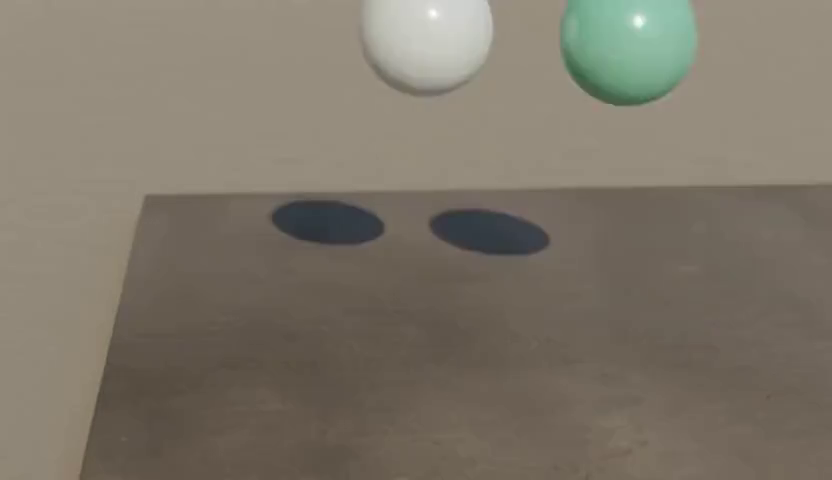}
        & \sampleframe{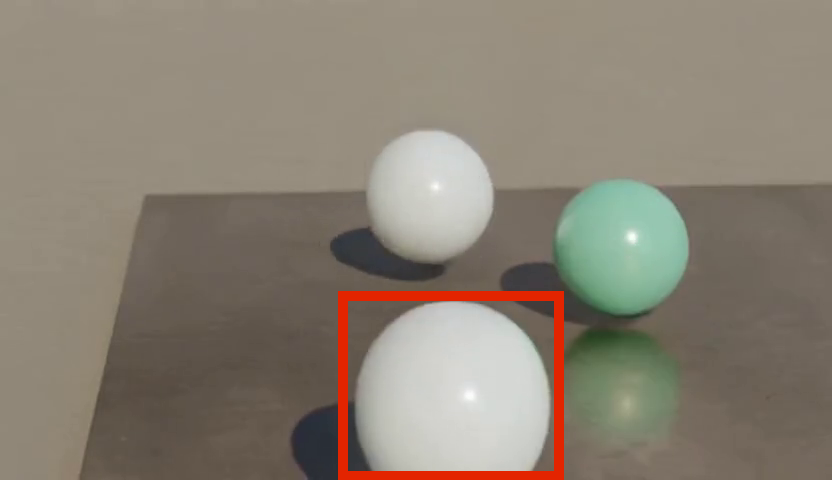}
        & \sampleframe{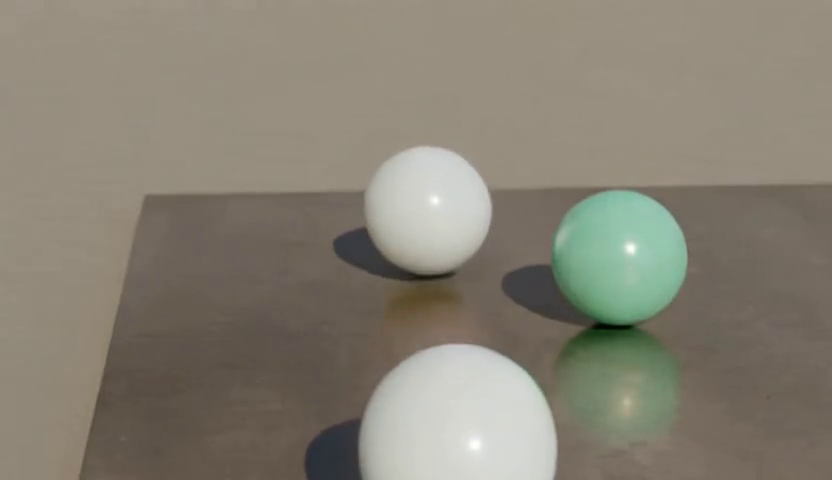}
        & \sampleframe{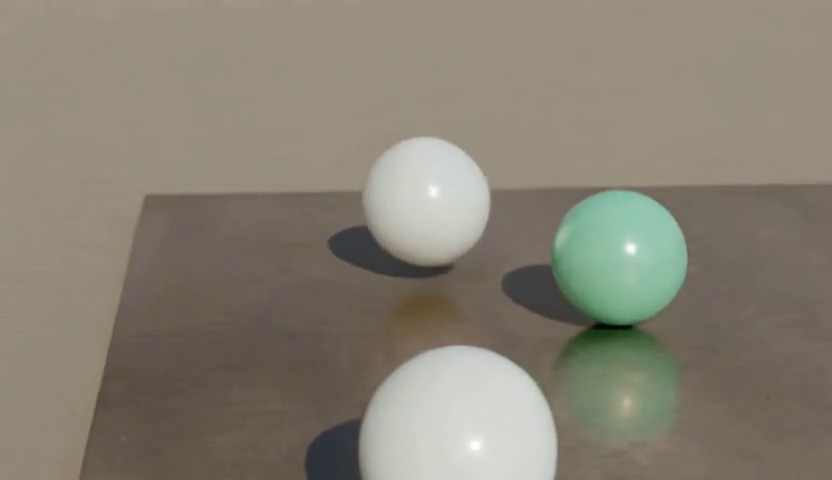}
        & \keyimg{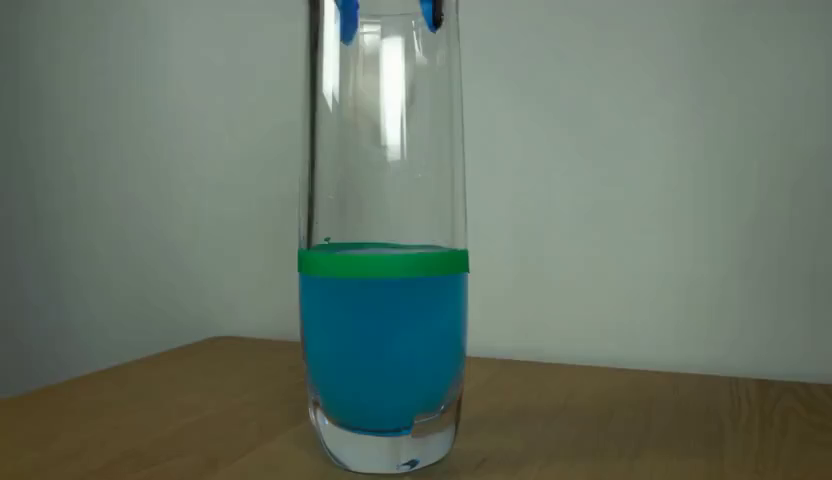}
        & \sampleframe{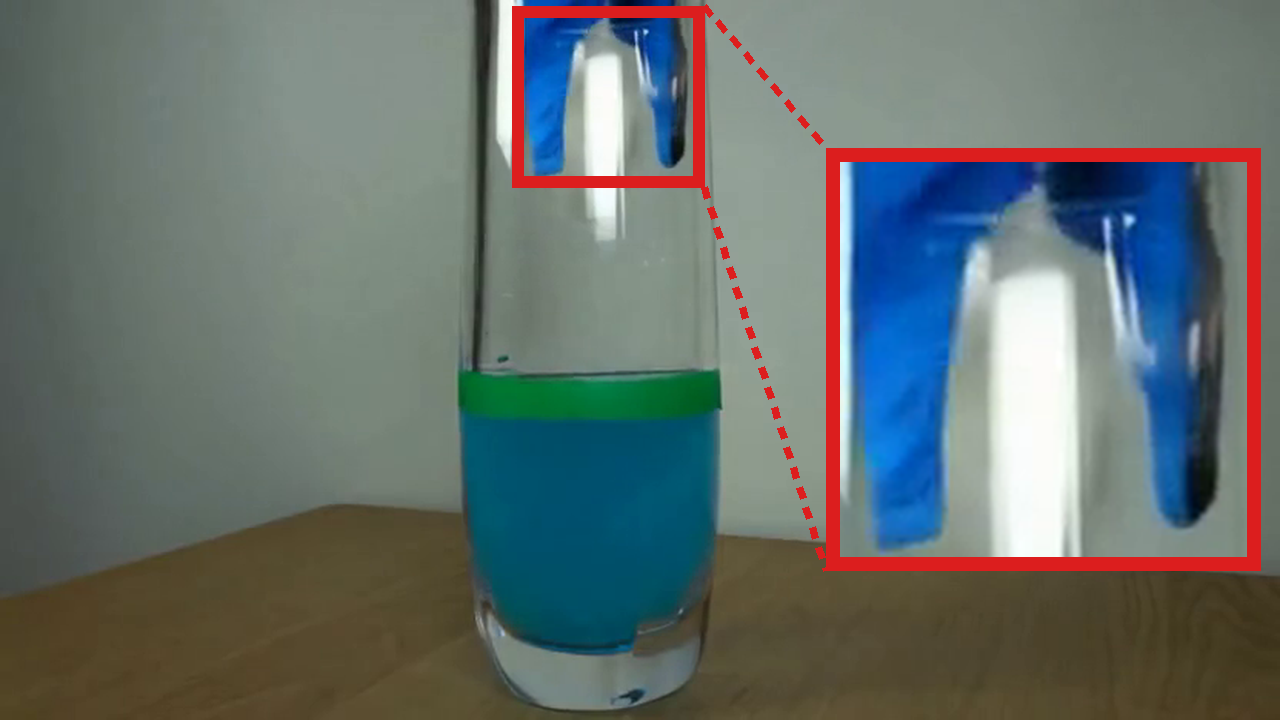}
        & \sampleframe{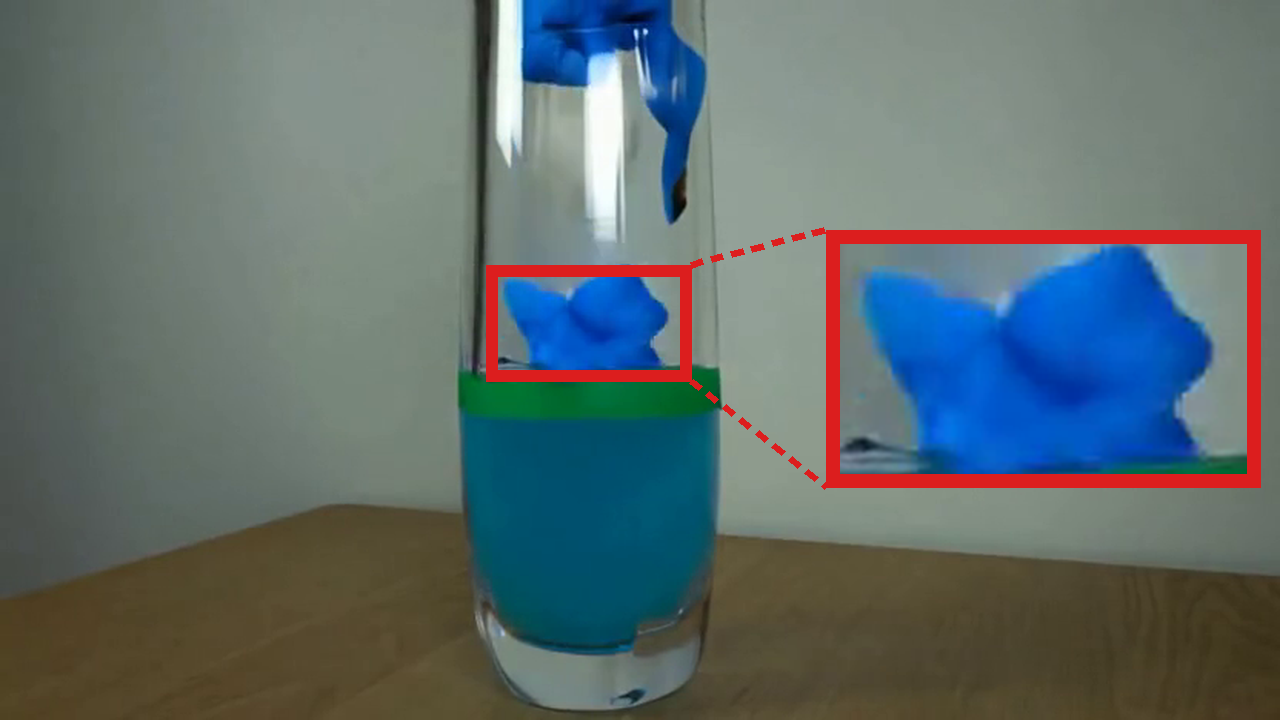}
        & \sampleframe{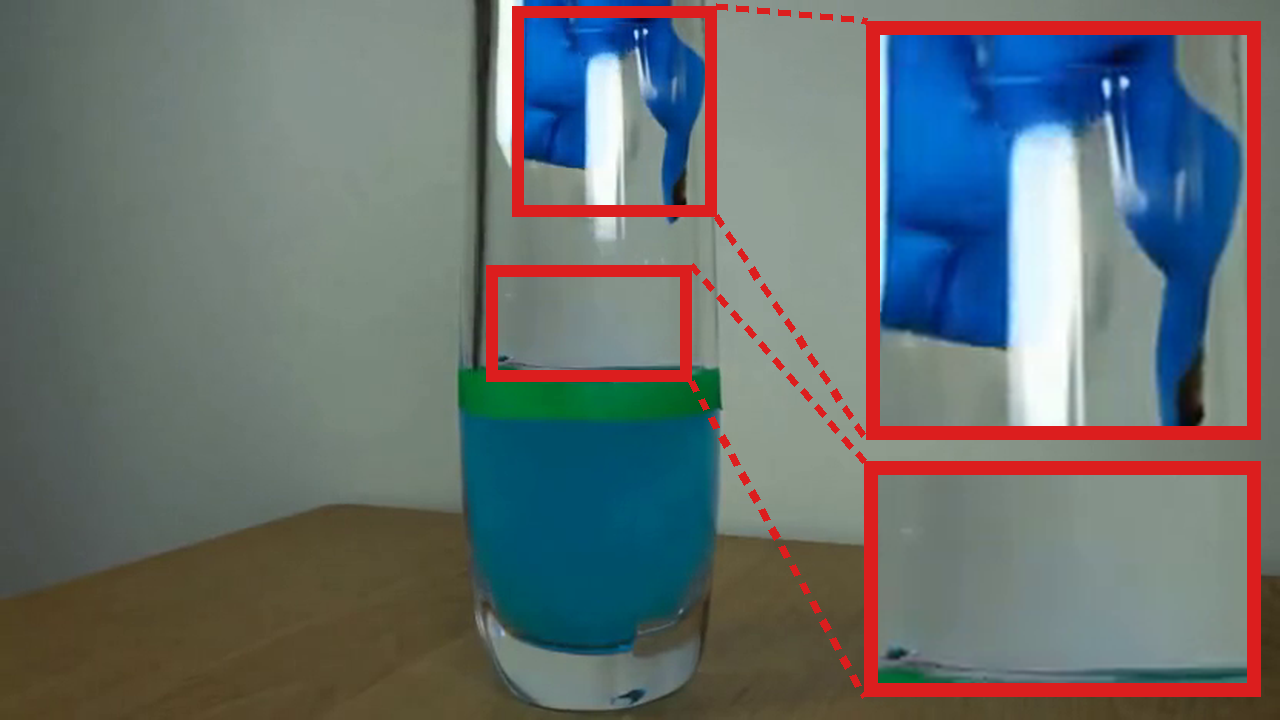} \\[2pt]

        \rowlabel{Ours}
        & \keyimg{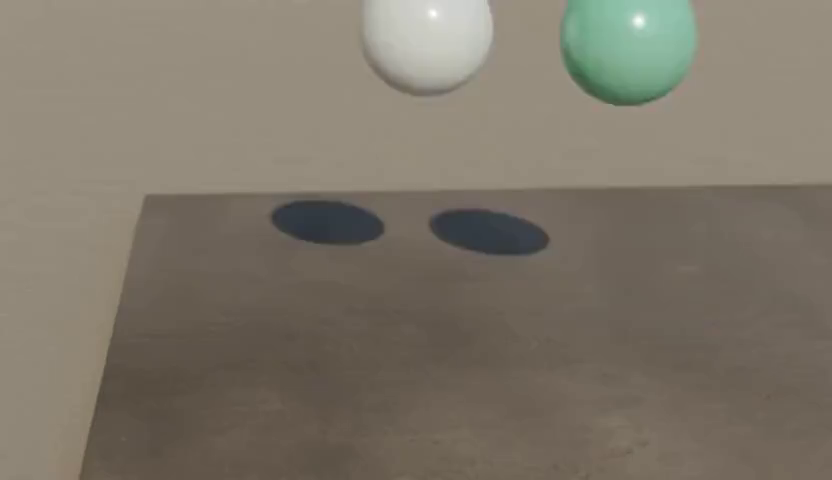}
        & \sampleframe{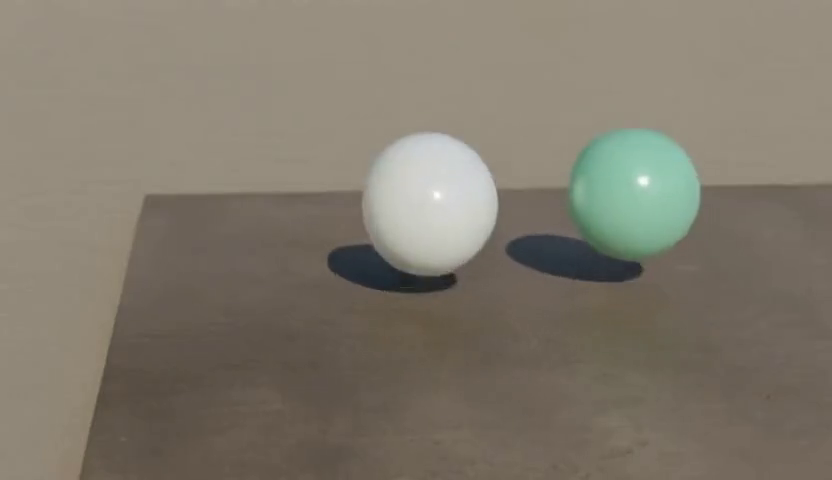}
        & \sampleframe{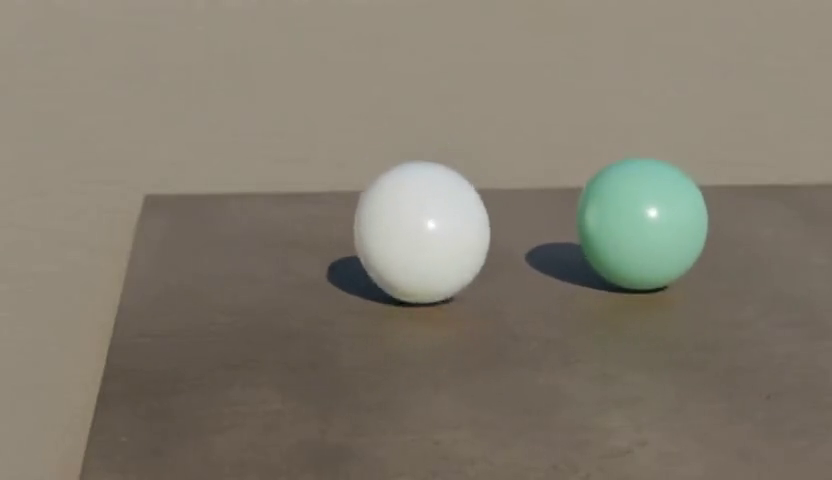}
        & \sampleframe{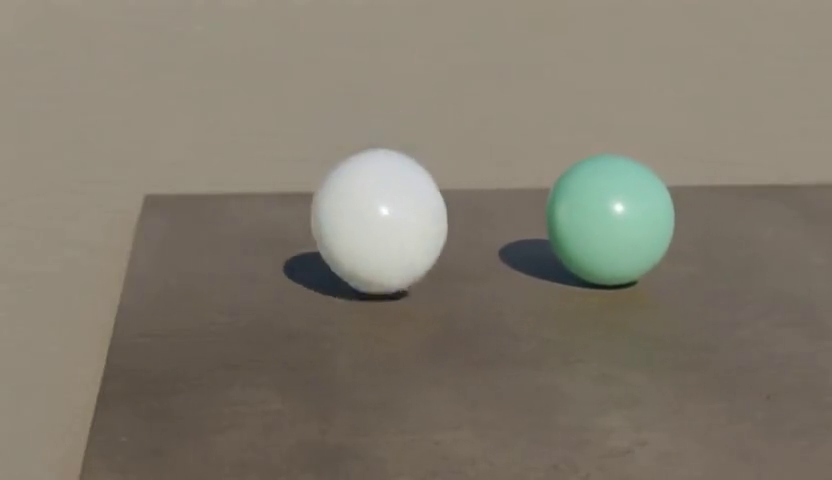}
        & \keyimg{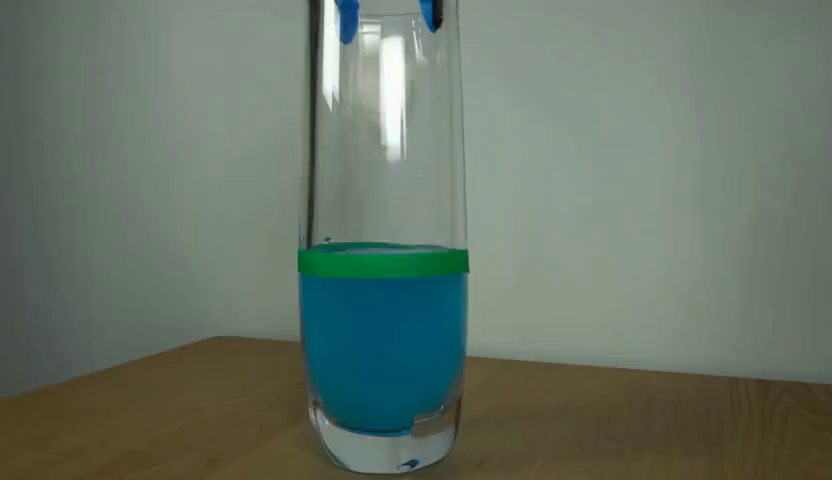}
        & \sampleframe{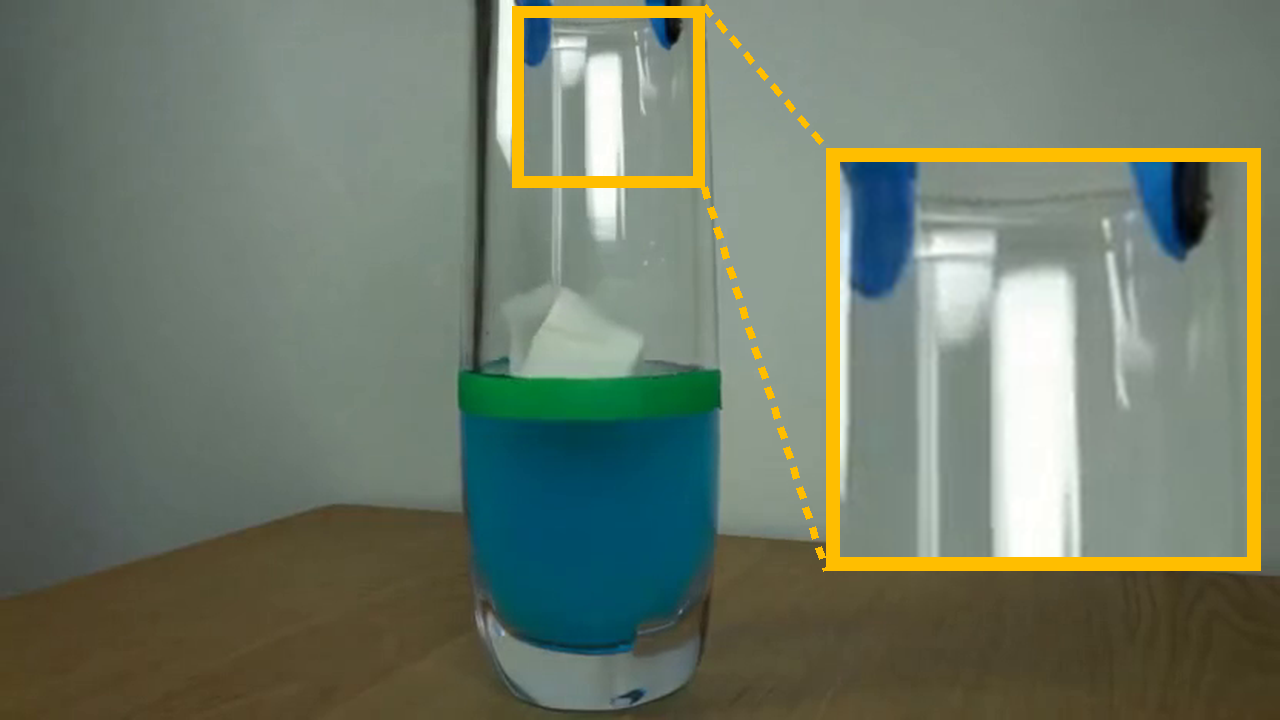}
        & \sampleframe{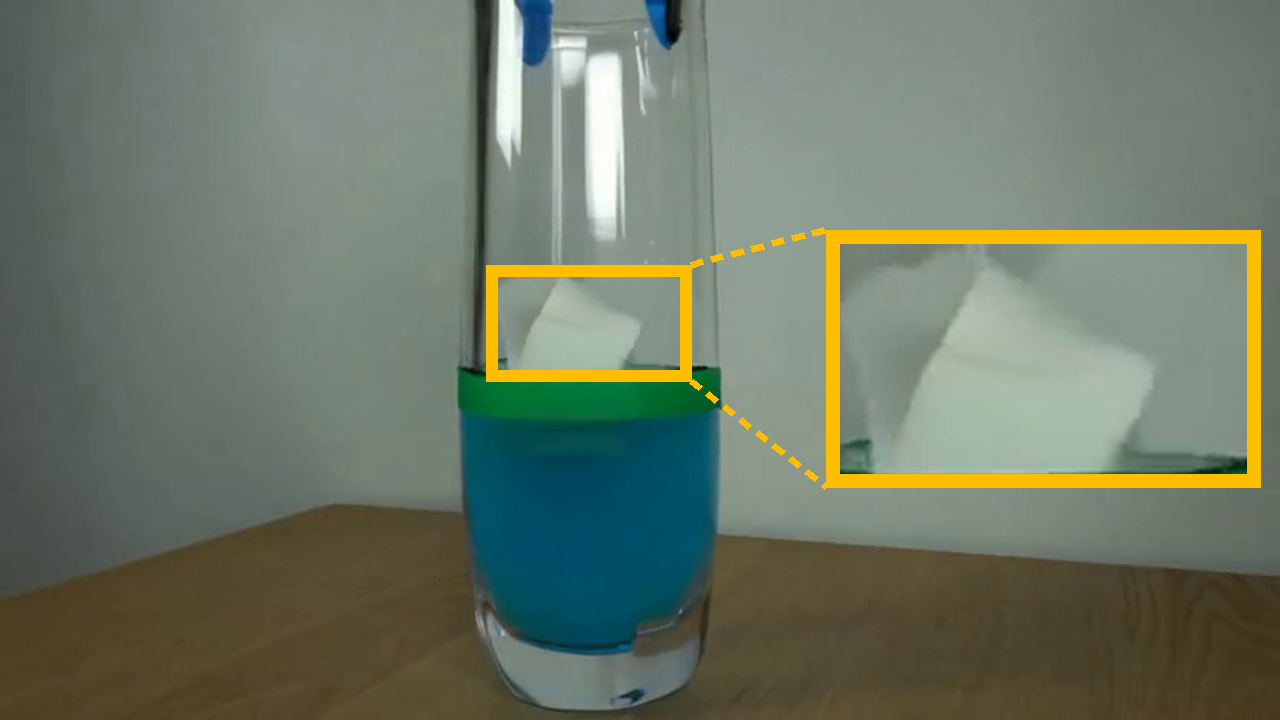}
        & \sampleframe{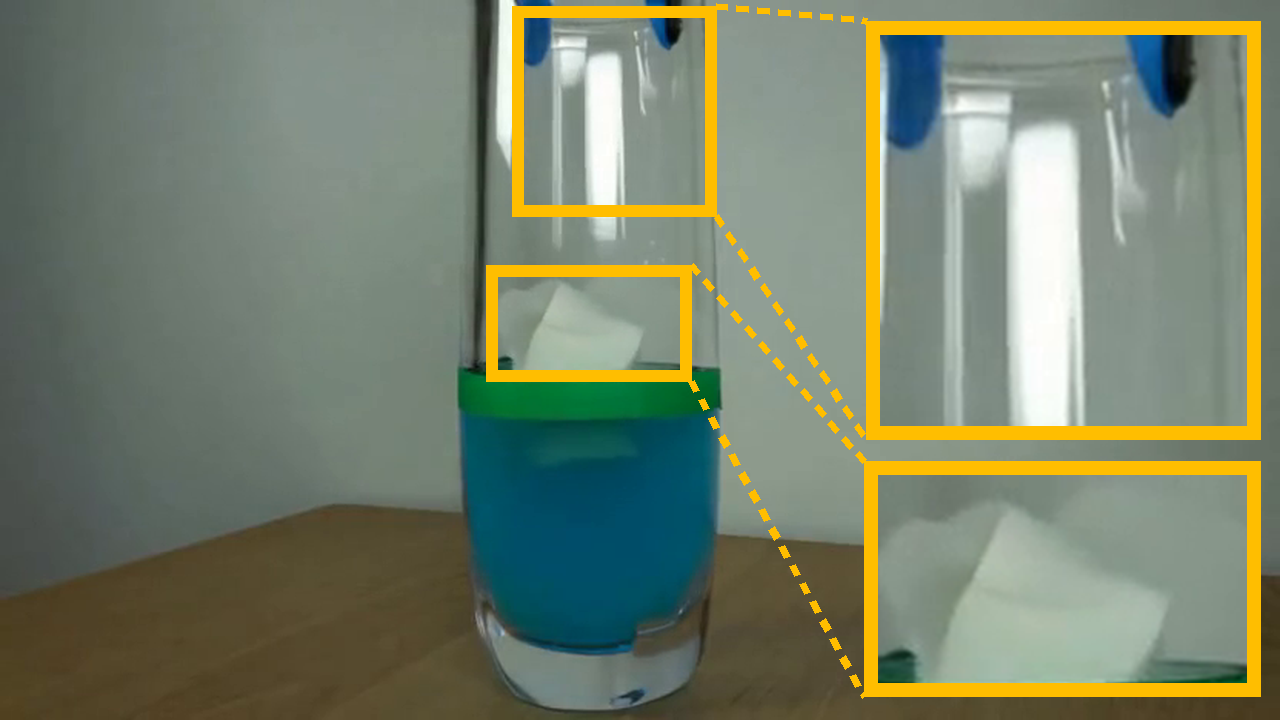}
    \end{tabular}

    \caption{\textbf{Qualitative comparison on PhyCo and Physics-IQ.}
     All models start from the same input frame ({\color{keyframegreen}green}); implausible regions are highlighted in red and our details in yellow. We propose zoomed-in visuals.
    \emph{PhyCo:} VideoREPA creates a third ball out of nowhere, while ours keeps the two dropped balls, which land and rest as in GT.
    \emph{Physics-IQ:} A crumpled piece of paper is released into a glass of blue liquid. VideoREPA never drops it; instead, blue material grows out of the gripper, falls onto the liquid and vanishes, then reappears, violating mass conservation and object permanence. Ours drops the paper, which floats on the surface as in GT.}
    \label{fig:qualitative-i2v}
\end{figure*}

\section{Experiments}\label{sec:exps}

\subsection{Setup}\label{sec:setup}

\paragraph{Tasks and datasets.}
We evaluate \methodname{} on image-to-video (I2V) and text-to-video (T2V) generation.
For I2V, we split the PhyCo dataset~\cite{phyco} into training, validation, and test sets of 24000/45/150 samples, respectively.
We train \methodname{} and the baselines on PhyCo, and evaluate on its test set and Physics-IQ~\cite{physicsiq} to assess performance on in-distribution and out-of-distribution physical scenarios.
We first fine-tune the interpolation teacher on 500 simulated clips of the PhysicalAI-WorldModel Synthetic dataset~\cite{nvidia_physicalai_dataset} and use it as starting weights for ours and baselines.
For T2V, we train on 17994 videos from WISA~\cite{wisa} (11032) and Panda-70M~\cite{panda70m} (6962).
We evaluate physical commonsense on VideoPhy~\cite{videophy} and VideoPhy-2~\cite{videophy2}.

\paragraph{Baselines and networks.}
We use Cosmos-Predict2.5-2B~\cite{cosmos} as our main backbone.
We compare against CogVideoX-5B~\cite{cogvideox}, Wan2.2-TI2V-5B~\cite{wan2025}, and
MAGI-1-4.5B~\cite{magi1} to assess physical plausibility across video models of different sizes.
We also compare with representation alignment methods using the same backbone and training setup, isolating the contribution of the guidance model.
Specifically, we implement VideoREPA~\cite{zhang2025videorepa} with VideoMAE V2~\cite{videomaev2} and V-JEPA 2~\cite{vjepa2} as external teachers.
This uses \textit{the same representation alignment objective as \methodname{} and starts from the same weights}, differing only in the guidance provided, i.e. foundation model alignment for VideoREPA and interpolation features for ours. This proves that isolating the guidance contribution, \methodname{} provides more significant information over physical commonsense.

\paragraph{Metrics.}
For I2V, we follow the Physics-IQ evaluation~\cite{physicsiq} and report Spatial IoU (SP), Spatiotemporal IoU (SPT),
Weighted Spatial IoU (WSP), and masked MSE on PhyCo and Physics-IQ. Overall is the official Physics-IQ score on
Physics-IQ and $100\times(\overline{\text{IoU}}-\text{MSE})$ on PhyCo, which has no second real recording for normalization.
For T2V, we evaluate semantic adherence (SA) and physical commonsense (PC) on VideoPhy~\cite{videophy} and
VideoPhy-2~\cite{videophy2} with their judges (VideoCon-Physics and VideoPhy-2-AutoEval), reporting the fraction of
videos above threshold ($\geq 0.5$ and $\geq 4$, respectively). To verify that visual quality is preserved, we also report VBench~\cite{vbench}, whose Total score combines a Quality and a Semantic score over 16 dimensions, and VBench-I2V~\cite{huang2025vbench}, whose Total score combines Quality with consistency to the input image.

\paragraph{Training configuration.}
We use $K=9$ latent keyframes for the teacher and set the alignment weight to $\lambda_{\mathrm{rel}}=0.1$ for I2V and
$0.4$ for T2V. We fine-tune LoRA adapters (rank 32) with AdamW (weight decay $10^{-3}$) and a batch size of 4 for
6000 iterations, using a peak learning rate of $2.2\times10^{-5}$ with 500 warm-up steps and linear decay.
The EMA teacher is initialized from the keyframe-conditioned model and updated with $\beta=0.9999$ starting at
iteration 1000. Following~\cite{zhang2025videorepa}, we use block 18 for representation alignment.

\begin{figure}[t]
    \centering
    \small
    \captionsetup[subfigure]{font=footnotesize,skip=3pt}

    \begin{subfigure}{\linewidth}
        \centering
        \setlength{\tabcolsep}{3pt}
        \renewcommand{\arraystretch}{1.08}

        \begin{tabular*}{\linewidth}{
            @{\extracolsep{\fill}}lcccc@{}
        }
            \toprule
            \multirow{2}{*}{\textbf{Method}}
            & \multicolumn{2}{c}{\textbf{\textit{VideoPhy}}}
            & \multicolumn{2}{c}{\textbf{\textit{VideoPhy2}}} \\
            \cmidrule(lr){2-3}\cmidrule(l){4-5}
            & SA$\uparrow$ & PC$\uparrow$
            & SA$\uparrow$ & PC$\uparrow$ \\
            \midrule

            Pretrained
            & 36.9 & 9.3
            & 16.1 & 43.5 \\

            VideoREPA \scriptsize{w/ V-JEPA 2}
            & \textbf{65.4} & 28.8
            & \textbf{26.9} & 57.9 \\

            \methodname{} (ours)
            & 60.8 & \textbf{29.1}
            & 26.1 & \textbf{64.3} \\
            \bottomrule
        \end{tabular*}

        \caption{Quantitative results.}
        \label{tab:videophy-comparison}
    \end{subfigure}

    \par\vspace{8pt}

    \begin{subfigure}{\linewidth}
        \centering
        \setlength{\tabcolsep}{0pt}
        \renewcommand{\arraystretch}{1}

        \newcommand{\videowidth}{\dimexpr(\linewidth-20pt)/3\relax}
        \newcommand{\videoheight}{\dimexpr(\linewidth-20pt)*3/16\relax}

        \newcommand{\videoframe}[1]{%
            \includegraphics[
                width=\videowidth,
                height=\videoheight
            ]{#1}%
        }

        \newcommand{\videolabel}[1]{%
            \makebox[12pt]{%
                \raisebox{\dimexpr\videoheight/2-\height/2\relax}{%
                    \rotatebox{90}{\scriptsize #1}%
                }%
            }%
        }

        \noindent\hspace*{16pt}%
        \parbox{\dimexpr\linewidth-32pt\relax}{%
            \centering\scriptsize\itshape
            An apple falls into a vat of cider, sending up a spray.
        }%
        \hspace*{16pt}\par\vspace{3pt}

        \parbox[c]{\dimexpr\linewidth-16pt\relax}{%
            \begin{tabular}{
                @{}c@{\hspace{4pt}}
                c@{\hspace{2pt}}c@{\hspace{2pt}}c@{}
            }
                \videolabel{\shortstack{VideoREPA\\w/ V-JEPA 2}}
                & \videoframe{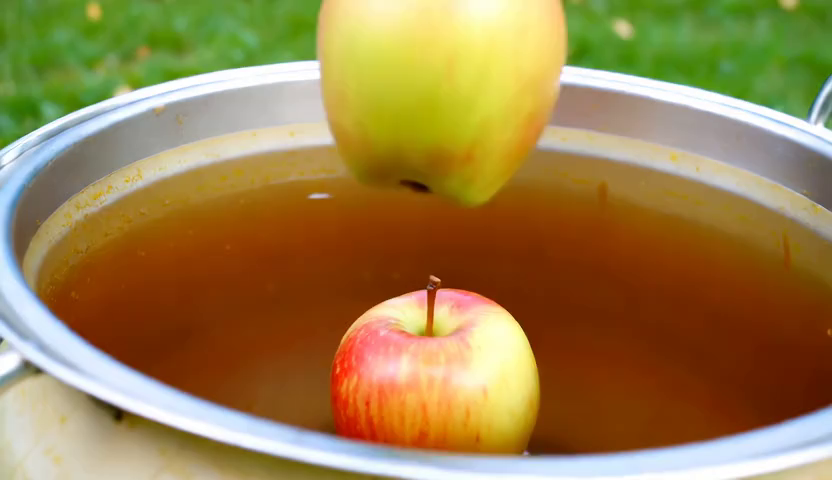}
                & \videoframe{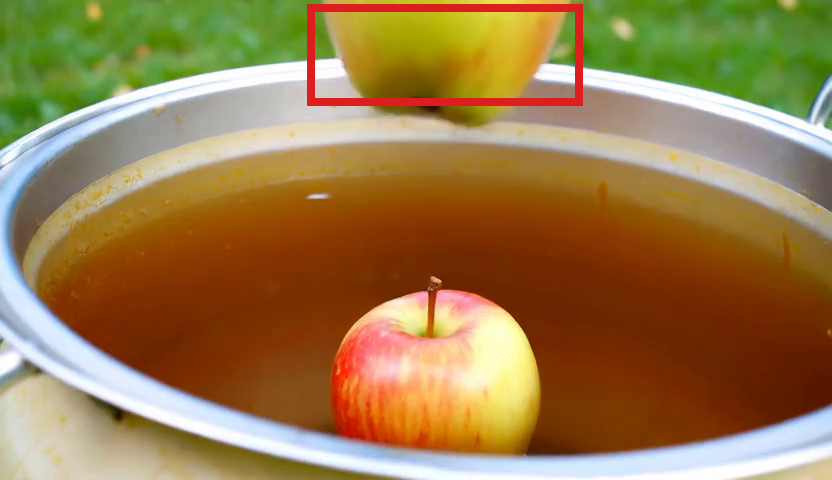}
                & \videoframe{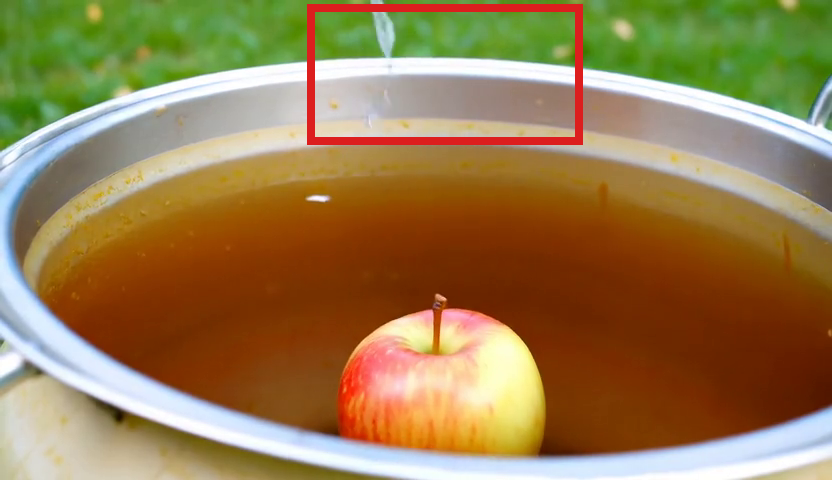}
                \\[1pt]

                \videolabel{Ours}
                & \videoframe{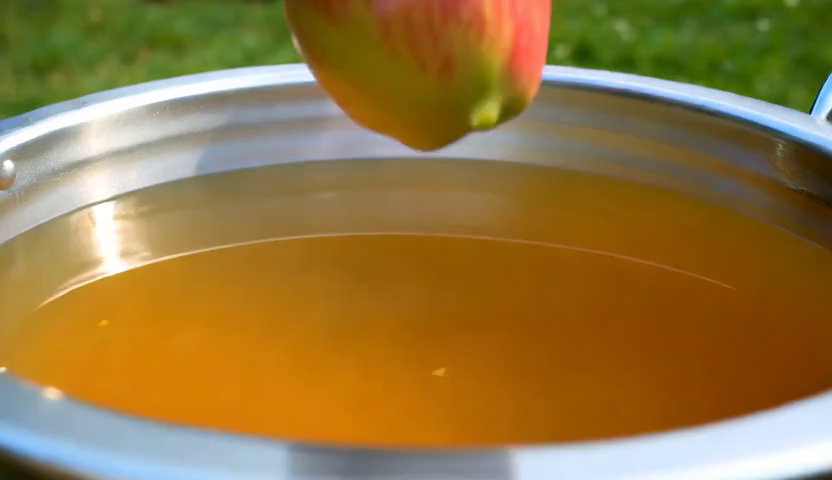}
                & \videoframe{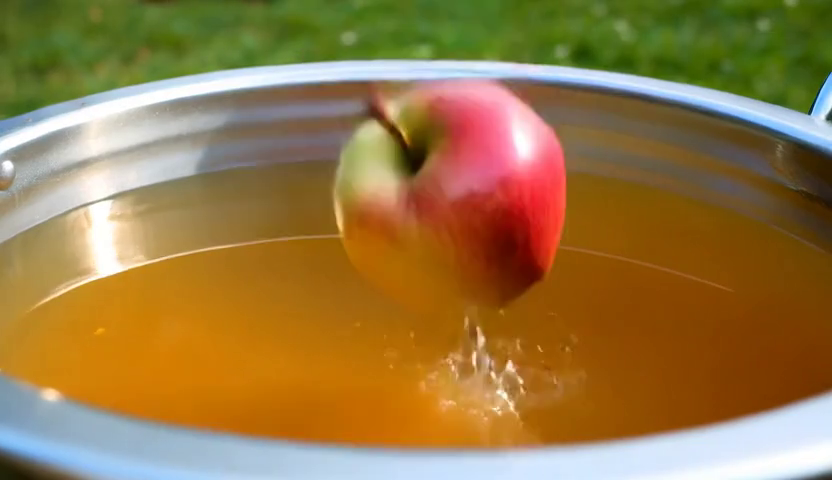}
                & \videoframe{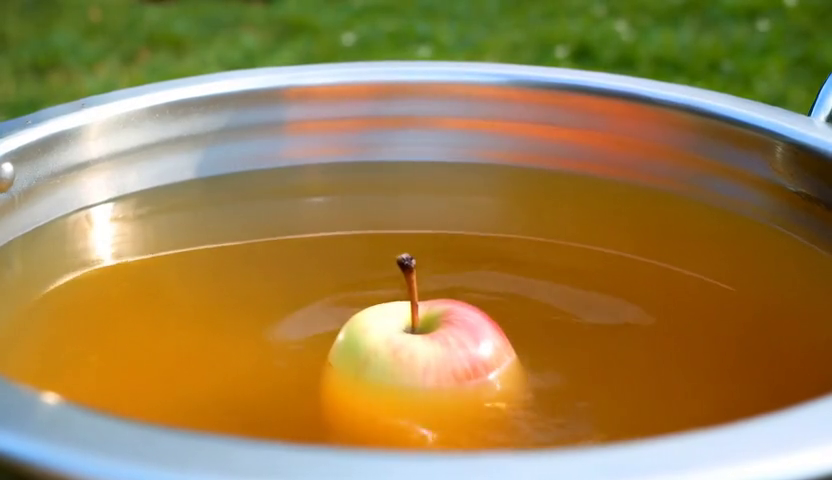}
            \end{tabular}%
        }\hspace{4pt}%
        \parbox[c]{12pt}{%
            \centering
            \rotatebox{270}{\footnotesize\bfseries\itshape VideoPhy}%
        }

        \par\vspace{8pt}

        \noindent\hspace*{16pt}%
        \parbox{\dimexpr\linewidth-32pt\relax}{%
            \centering\scriptsize\itshape
            A tennis ball rolls down a grassy hill,
            stopping short of a small pond.
        }%
        \hspace*{16pt}\par\vspace{3pt}

        \parbox[c]{\dimexpr\linewidth-16pt\relax}{%
            \begin{tabular}{
                @{}c@{\hspace{4pt}}
                c@{\hspace{2pt}}c@{\hspace{2pt}}c@{}
            }
                \videolabel{\shortstack{VideoREPA\\w/ V-JEPA 2}}
                & \videoframe{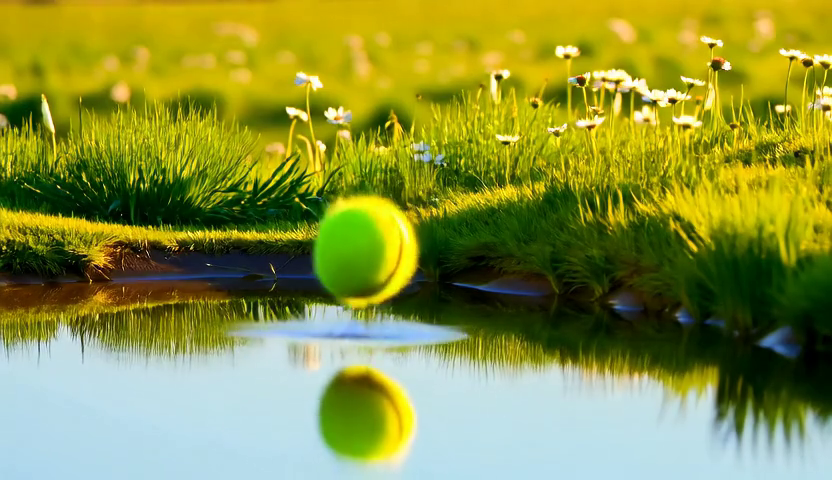}
                & \videoframe{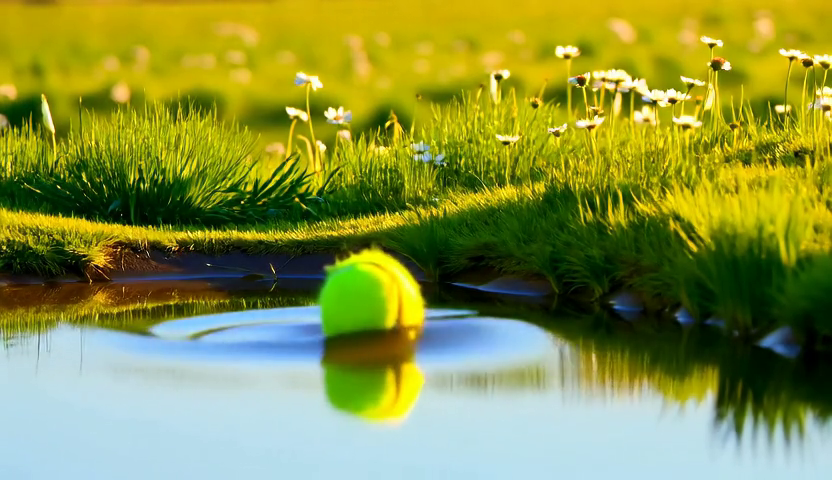}
                & \videoframe{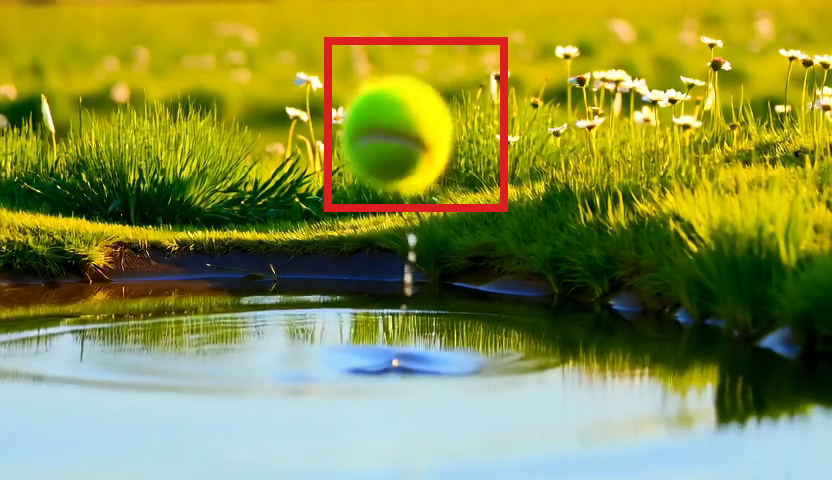}
                \\[1pt]

                \videolabel{Ours}
                & \videoframe{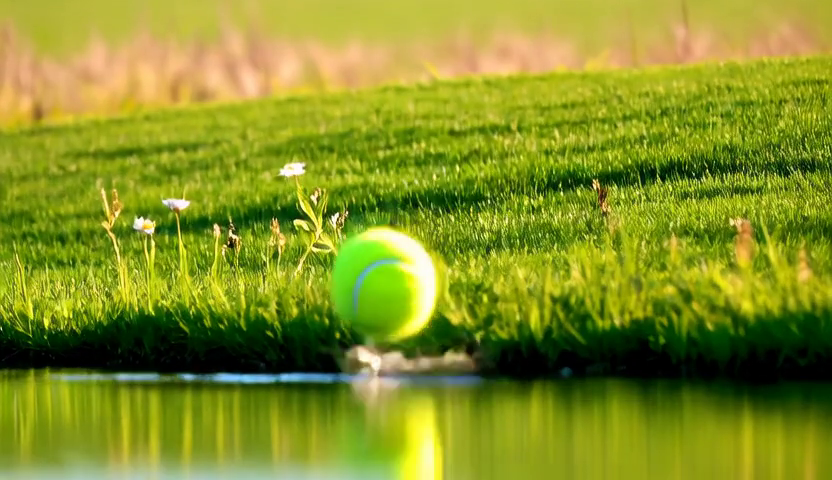}
                & \videoframe{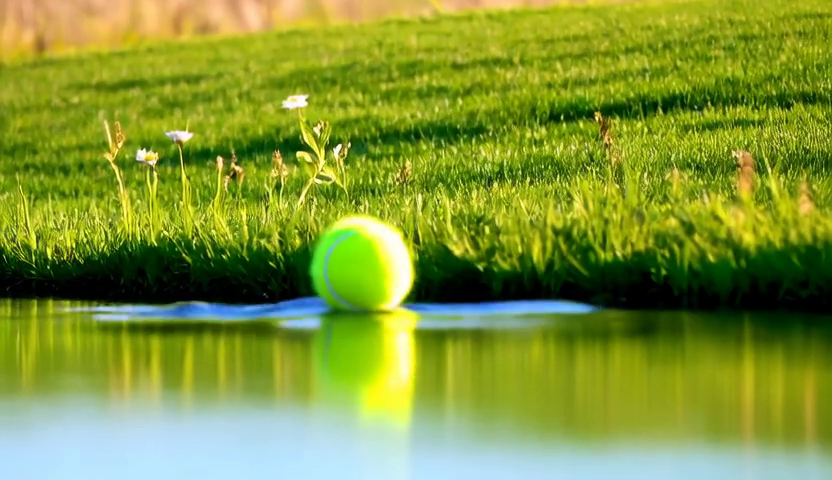}
                & \videoframe{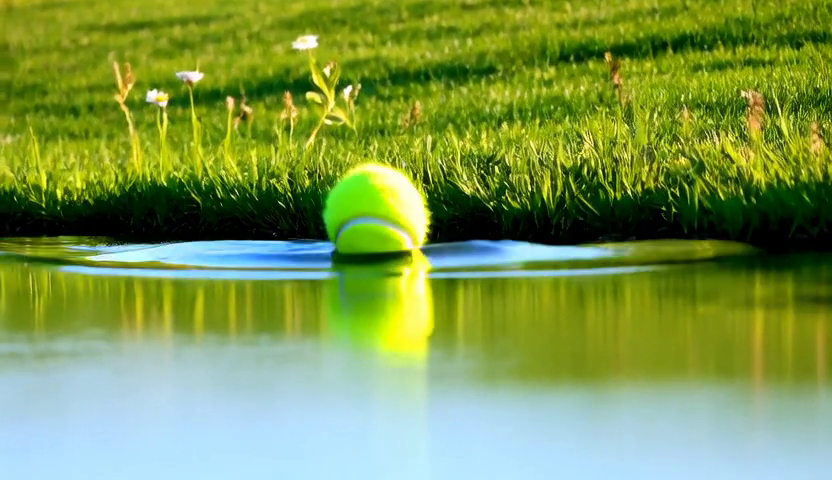}
            \end{tabular}%
        }\hspace{4pt}%
        \parbox[c]{12pt}{%
            \centering
            \rotatebox{270}{\footnotesize\bfseries\itshape VideoPhy2}%
        }

        \caption{Qualitative examples.}
        \label{fig:videophy-examples}
    \end{subfigure}

    \caption{\textbf{Text-to-video benchmarks.}
    Both \methodname{} and VideoREPA w/ V-JEPA 2 improve over the pretrained Cosmos model for both SA and PC, using VideoPhy and VideoPhy2. \methodname{}, in particular, yields significant gains in physical plausibility, having the best PC in both benchmarks. In the Qualitative examples, VideoREPA's apple flies up out of the frame (VideoPhy) and its ball leaps back out of the pond (VideoPhy2), defying gravity; ours drops the apple into the cider and stops the ball at the water's edge.}
    \label{fig:videophy-comparison}
\end{figure}

\subsection{Physical plausibility}

\paragraph{Image-to-video}
We report our results on physical plausibility for I2V in Table~\ref{tab:i2v-quantitative}, with results on the PhyCo test set, serving as an in-distribution evaluation, and Physics-IQ for out-of-distribution evaluation.
Using the Cosmos-2B backbone, we compare \methodname{} with the original pretrained model (Pretrained), the teacher obtained after interpolation training (Teacher), a supervised fine-tuning (SFT) baseline following~\cite{phyco}, and VideoREPA with two different foundation models (VideoMAE V2 and V-JEPA 2) for feature alignment.
Note that the SFT baseline is effectively our training with $\lambda_{\mathrm{rel}}=0$ and no EMA updates.
We outperform all Cosmos-2B baselines on both datasets and across all metrics.
In particular, VideoREPA with V-JEPA 2 improves the Overall score by +2.89/+2.58 points over SFT on PhyCo/Physics-IQ, reaching 34.19/34.41.
In comparison, \methodname{} yields gains of +6.54/+4.94 points, reaching 37.84/36.77.
These gains over SFT are $2.26\times$/$1.91\times$ those obtained with VideoREPA with V-JEPA 2 on PhyCo/Physics-IQ.
Notably, we outperform the Teacher model without keyframes, showing we benefit specifically from interpolation. We also obtain higher Overall scores than all larger pretrained models on both datasets. Note that we also outperform the PhyCo+ControlNet+VLM model reported in~\cite{phyco} under the same setting (120 frames at 24\,fps), \textit{without using inference-time supervision on physical parameters} as they do.
We report visual examples generated by \methodname{} and VideoREPA in Figure~\ref{fig:qualitative-i2v}.
\methodname{} avoids object duplication and produces plausible motion dynamics, whereas VideoREPA training fails to consistently reproduce physically plausible videos.\looseness=-1

\vspace{-5px}
\paragraph{Text-to-video.}
We also compare against VideoREPA with V-JEPA 2 on text-to-video generation, using VideoPhy and VideoPhy2 as benchmarks.
The quantitative results in Figure~\ref{tab:videophy-comparison} show that both methods substantially improve over the pretrained Cosmos backbone.
\methodname{} achieves higher Physical Commonsense (PC) scores on both benchmarks, notably reaching 64.3 on VideoPhy2 compared to 57.9 for VideoREPA.
These results support interpolation as an effective alternative to external foundation models for physical guidance.
Prompt following capabilities highlighted by Semantic Adherence (SA) also improve over pretrained Cosmos, but remain below VideoREPA.
We hypothesize that this gap reflects the strong semantic representations learned by self-supervised encoders~\cite{yu2025repa}. Nevertheless, our results suggest that video interpolation with \methodname{} captures better physical commonsense in DiT features than foundation model-based supervision. Note also our results on VBench discussed in the next paragraph for an additional discussion on prompt following.
Visually, the examples in Figure~\ref{fig:videophy-examples} show improved physical plausibility for \methodname{} over the VideoREPA baseline. The apple resulting from the prompt in VideoPhy exhibits a gravity violation in VideoREPA, and the tennis ball in VideoPhy2 bounces unrealistically on water. Instead, \methodname{} renders realistic videos.

\begin{table}[t]
    \centering
    \small
    \setlength{\tabcolsep}{1.5pt}
    \renewcommand{\arraystretch}{1.12}

    \begin{tabular*}{\columnwidth}{
        @{\extracolsep{\fill}}lcccc@{}
    }
        \toprule
        \textbf{Method}
        & Quality$\uparrow$ & Semantic$\uparrow$
        & I2V$\uparrow$ & Total$\uparrow$ \\
        \midrule

        \multicolumn{5}{@{}l}{
            \textbf{\textit{Text-to-video (VBench)}}
        } \\[2pt]
        Pretrained
        & {80.74} & {71.49} & -- & {78.89} \\
        VideoREPA \scriptsize{w/ V-JEPA 2}
        & {83.66} & {79.73} & -- & {82.87} \\
        \methodname{} (ours)
        & \textbf{83.97} & \textbf{79.76} & -- & \textbf{83.12} \\
        \midrule

        \multicolumn{5}{@{}l}{
            \textbf{\textit{Image-to-video (VBench-I2V)}}
        } \\[2pt]
        Pretrained
        & 79.89 & -- & 93.96 & 86.93 \\
        VideoREPA \scriptsize{w/ V-JEPA 2}
        & 80.35 & -- & \textbf{97.25} & \textbf{88.80} \\
        \methodname{} (ours)
        & \textbf{80.41} & -- & 96.99 & 88.70 \\
        \bottomrule
    \end{tabular*}

    \caption{\textbf{General video generation.}
    We evaluate the T2V and I2V models separately.
    Quality and Total follow the respective benchmark protocols;
    dashes indicate metrics outside evaluation setups. \methodname{} achieves best T2V score and comparable I2V performance.}
    \label{tab:vbench}
\end{table}
\begin{figure*}[t]
    \centering
    \setlength{\tabcolsep}{0pt}
    \setlength{\arrayrulewidth}{0.4pt}
    \setlength{\fboxsep}{0pt}
    \setlength{\fboxrule}{1.2pt}
    \renewcommand{\arraystretch}{1}

    \newcommand{\fw}{\dimexpr(\linewidth-32.4pt)/6\relax}
    \newcommand{\fh}{\dimexpr(\linewidth-32.4pt)*9/96\relax}

    \newcommand{\frameimg}[1]{%
        \includegraphics[width=\fw,height=\fh]{#1}%
    }

    \newcommand{\keyimg}[1]{%
        \raisebox{\fboxrule}{%
            \fcolorbox{keyframegreen}{white}{%
                \includegraphics[
                    width=\dimexpr\fw-2\fboxrule\relax,
                    height=\dimexpr\fh-2\fboxrule\relax
                ]{#1}%
            }%
        }%
    }
    \newcommand{\errimg}[1]{%
        \raisebox{\fboxrule}{%
            \fcolorbox{errorred}{white}{%
                \includegraphics[
                    width=\dimexpr\fw-2\fboxrule\relax,
                    height=\dimexpr\fh-2\fboxrule\relax
                ]{#1}%
            }%
        }%
    }

    \newcommand{\methodlabel}[1]{%
        \makebox[12pt]{%
            \raisebox{\dimexpr\fh/2-\height/2\relax}{%
                \rotatebox{90}{\scriptsize #1}%
            }%
        }%
    }

    \begin{tabular}{
        @{}c@{\hspace{4pt}}
        c@{\hspace{2pt}}c@{\hspace{2pt}}c
        @{\hspace{4pt}}|@{\hspace{4pt}}
        c@{\hspace{2pt}}c@{\hspace{2pt}}c@{}
    }
        & \multicolumn{3}{
            @{}>{\centering\arraybackslash}
            p{\dimexpr3\fw+4pt\relax}@{}
        }{\scriptsize\itshape
            A large white wind turbine stands over rolling farmland
            under an overcast sky, its three long blades turning
            steadily around the hub.}
        & \multicolumn{3}{
            @{}>{\centering\arraybackslash}
            p{\dimexpr3\fw+4pt\relax}@{}
        }{\scriptsize\itshape A small jar of thick red paint lies tipped over on its side on a white table. The red paint keeps flowing out of the jar and spreads slowly across the table into a puddle.}
        \\[2pt]

        \methodlabel{Pretrained}
        & \keyimg{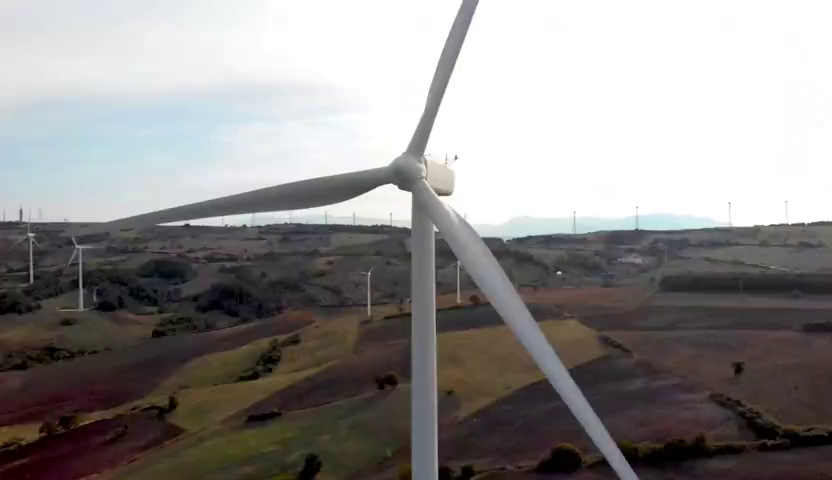}
        & \frameimg{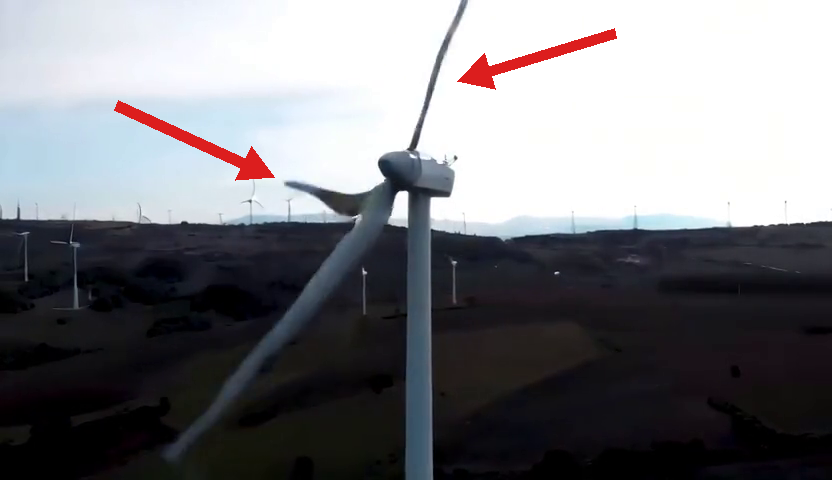}
        & \frameimg{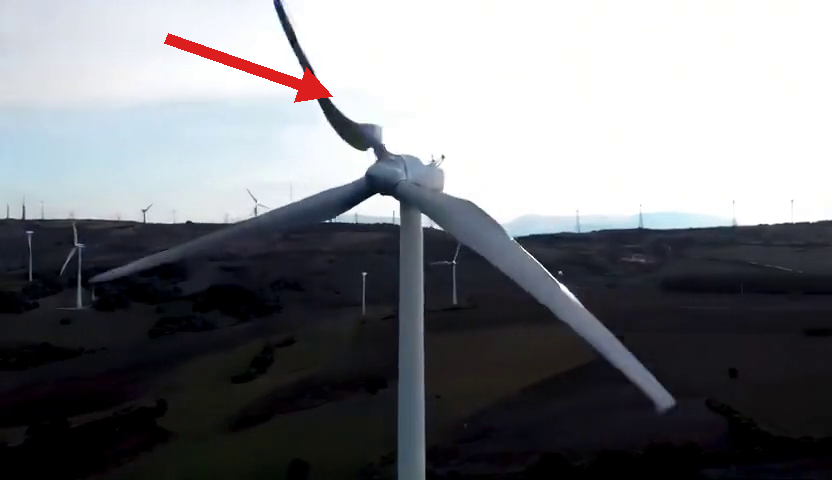}
        & \keyimg{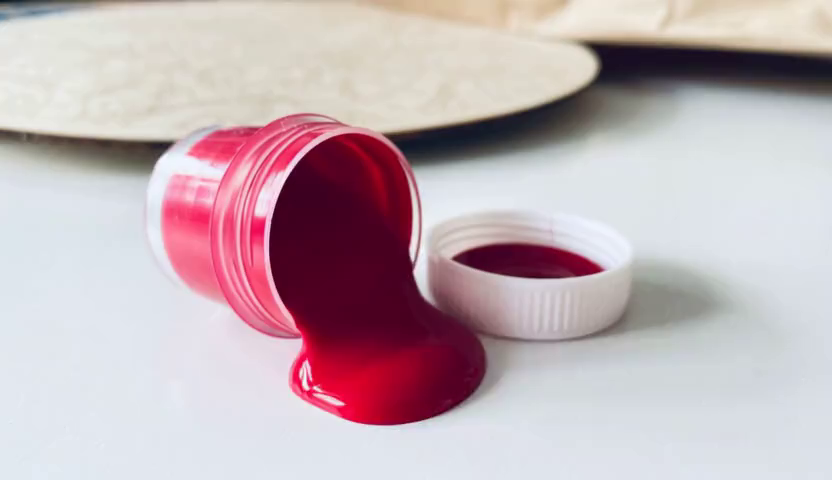}
        & \frameimg{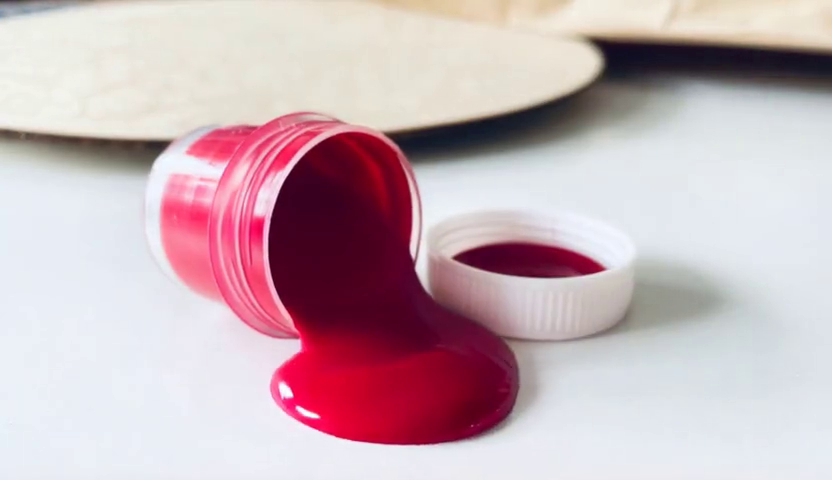}
        & \frameimg{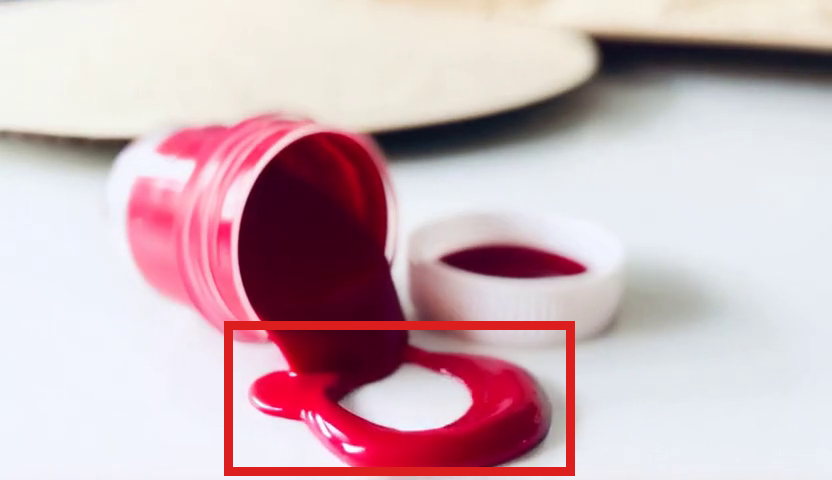} \\[1pt]

        \methodlabel{\methodname{} (ours)}
        & \keyimg{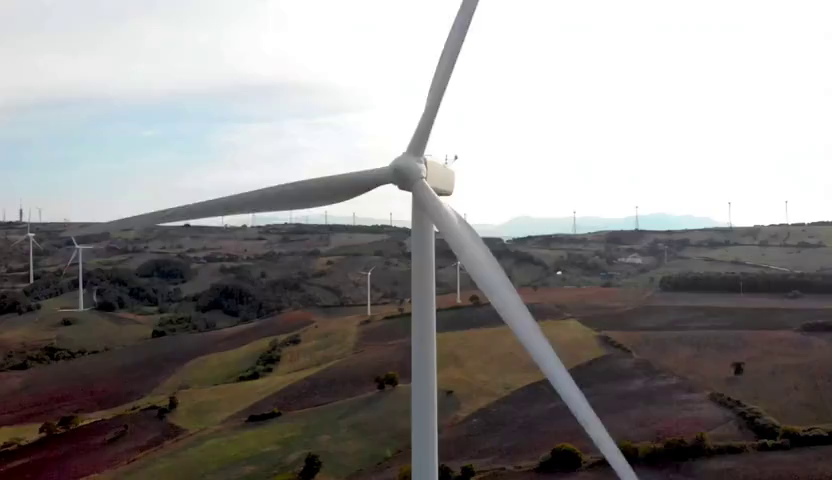}
        & \frameimg{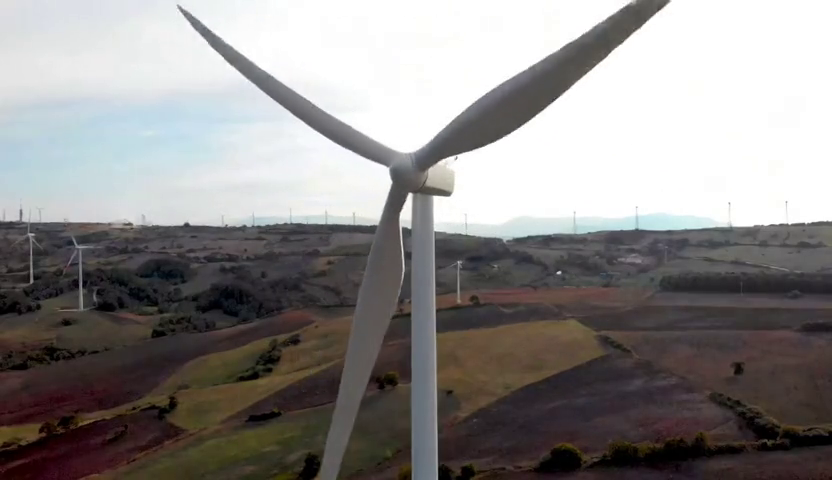}
        & \frameimg{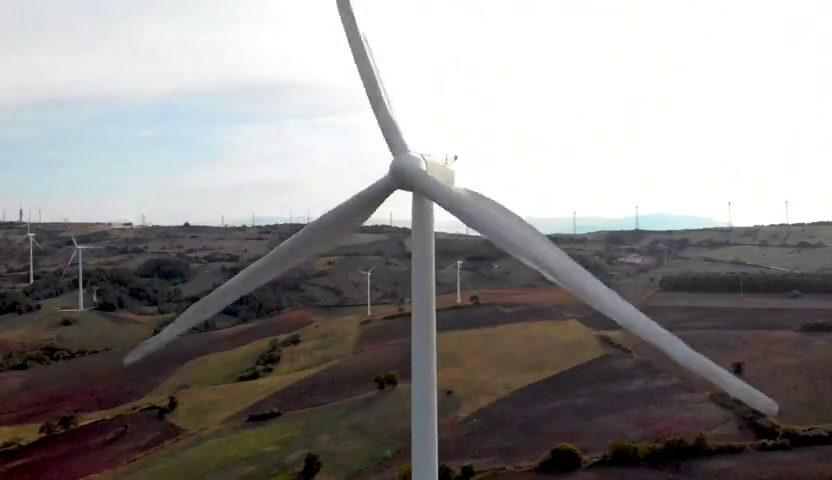}
        & \keyimg{figures/wild_i2v/red_paint/input.png}
        & \frameimg{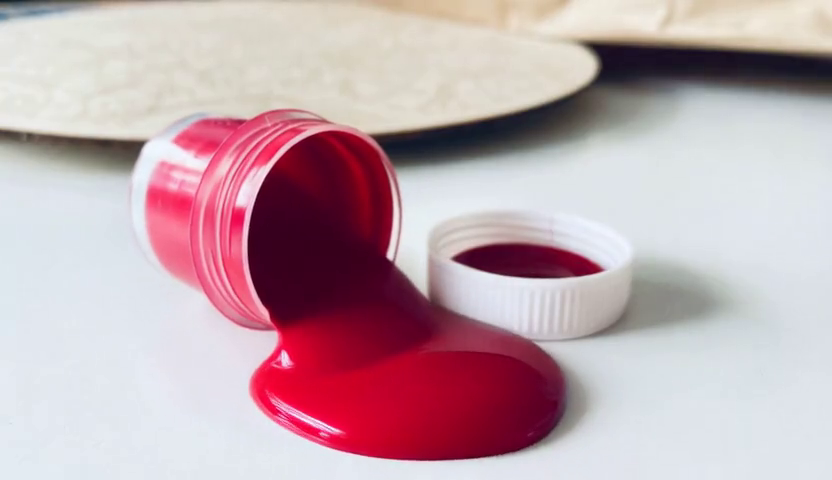}
        & \frameimg{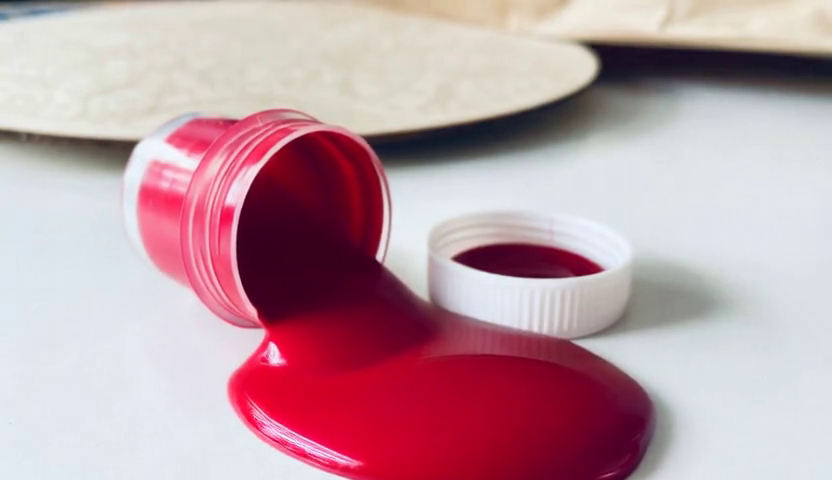}
    \end{tabular}

    \par\vspace{4pt}

    \begin{tabular}{
        @{}c@{\hspace{4pt}}
        c@{\hspace{2pt}}c@{\hspace{2pt}}c
        @{\hspace{4pt}}|@{\hspace{4pt}}
        c@{\hspace{2pt}}c@{\hspace{2pt}}c@{}
    }
        & \multicolumn{3}{
            @{}>{\centering\arraybackslash}
            p{\dimexpr3\fw+4pt\relax}@{}
        }{\scriptsize\itshape Two black ramps stand side by side on a tiled floor, one with a straight slope and one with a wavy slope. A person holds a yellow ball and a green ball at the top of the ramps and releases the green ball. The green ball rolls down the wavy ramp.}
        & \multicolumn{3}{
            @{}>{\centering\arraybackslash}
            p{\dimexpr3\fw+4pt\relax}@{}
        }{\scriptsize\itshape A chocolate chip cookie falls through the air in slow motion onto a dark glossy table next to other cookies, landing and toppling over.}
        \\[2pt]

        \methodlabel{Pretrained}
        & \keyimg{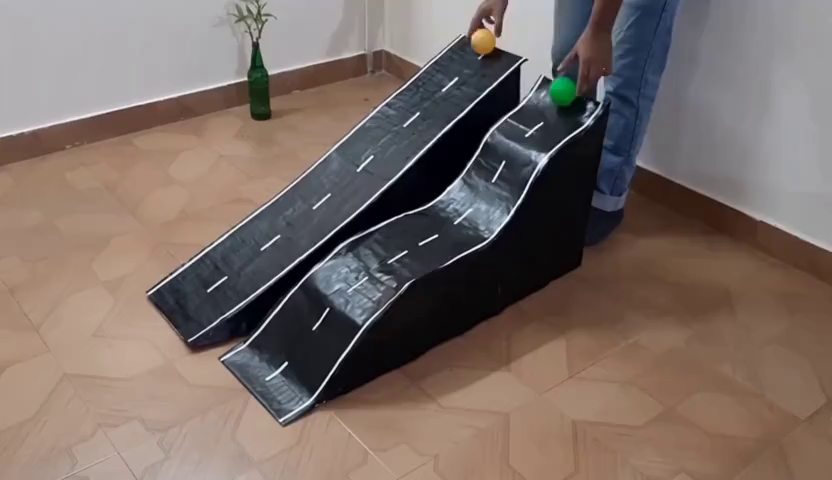}
        & \frameimg{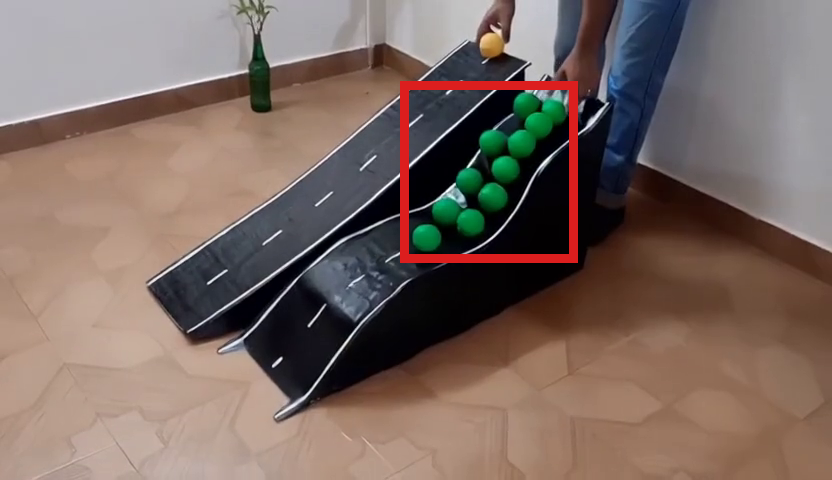}
        & \frameimg{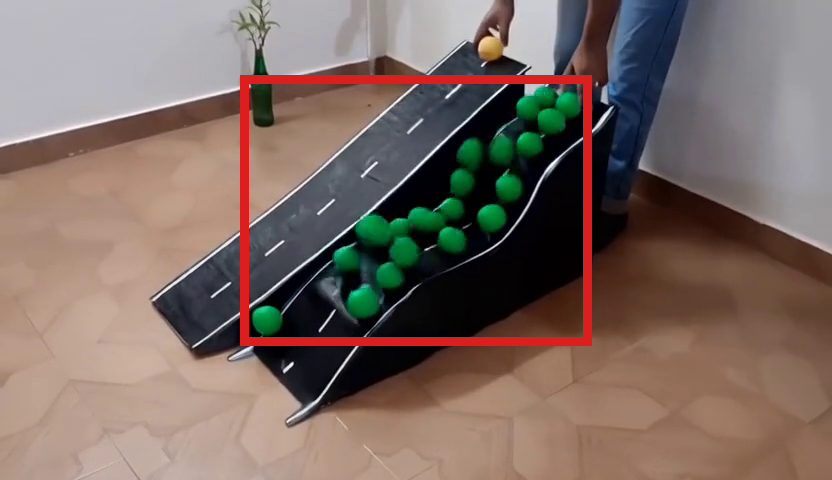}
        & \keyimg{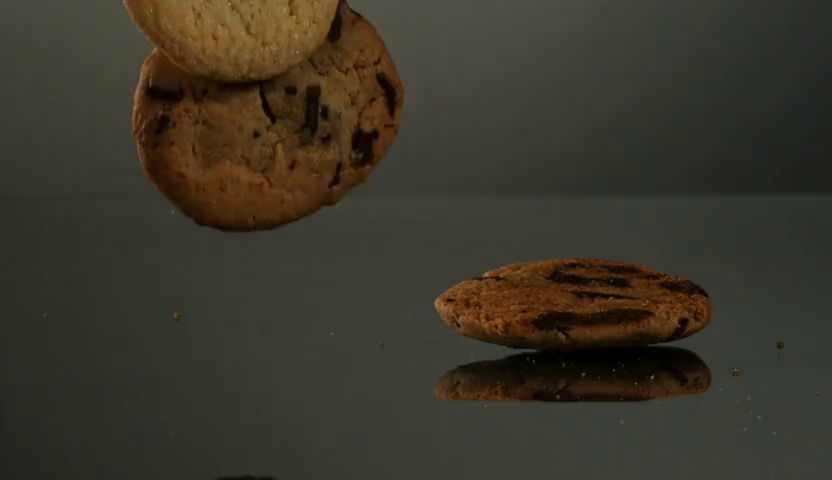}
        & \frameimg{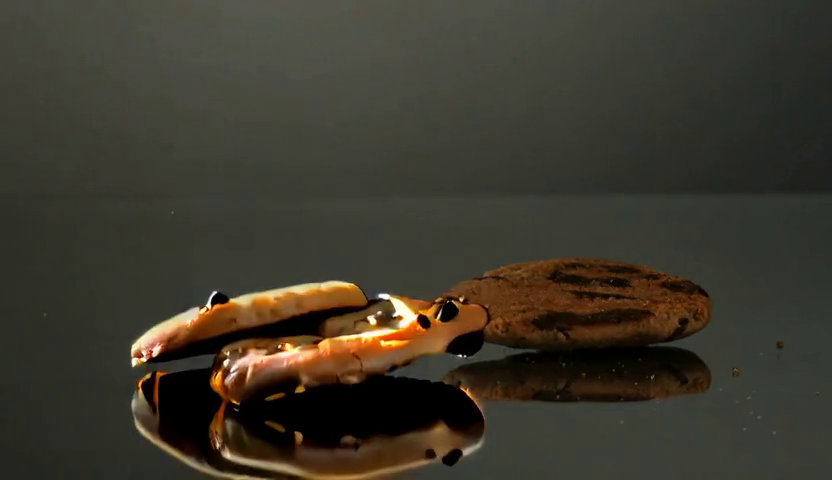}
        & \frameimg{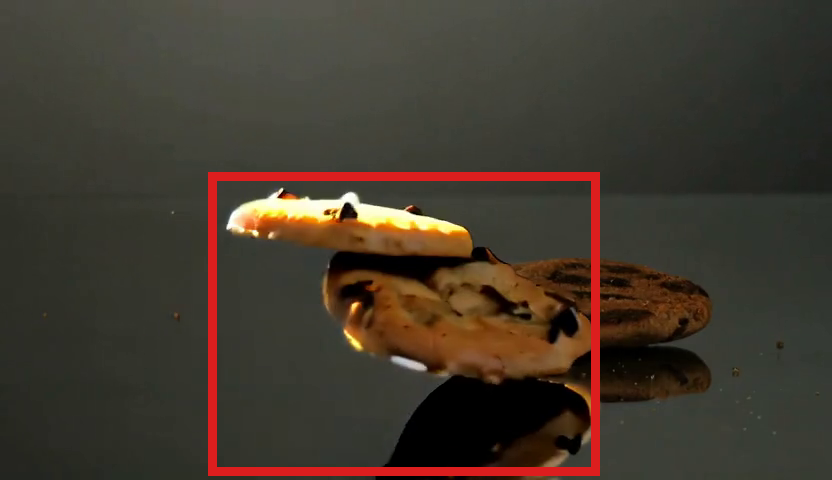} \\[1pt]

        \methodlabel{\methodname{} (ours)}
        & \keyimg{figures/wild_i2v/ball_ramp/input.png}
        & \frameimg{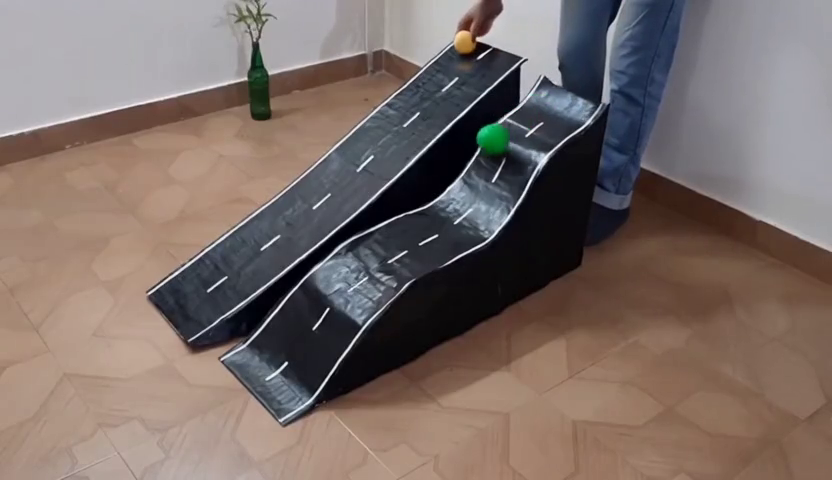}
        & \frameimg{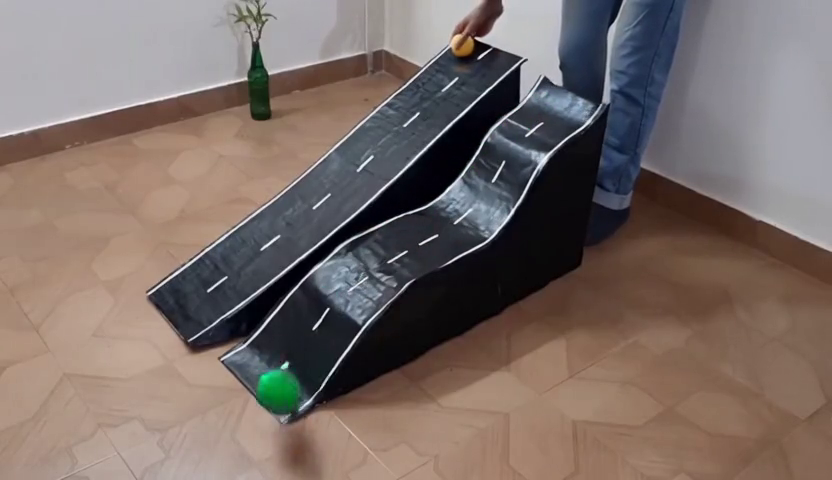}
        & \keyimg{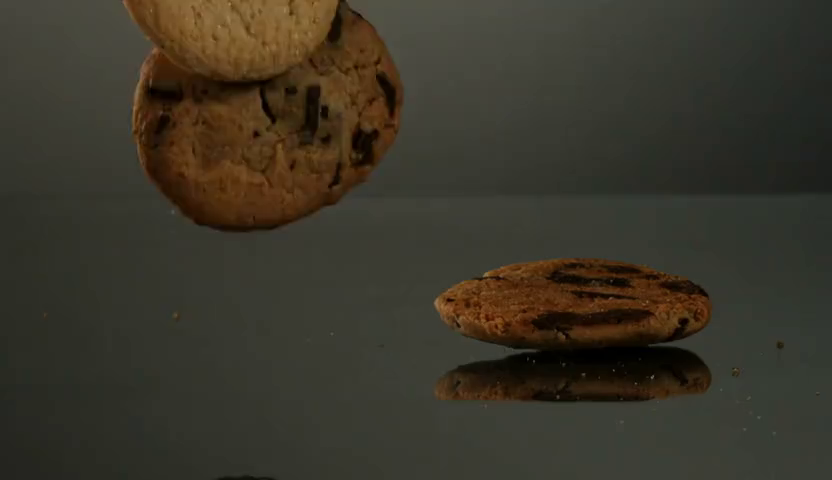}
        & \frameimg{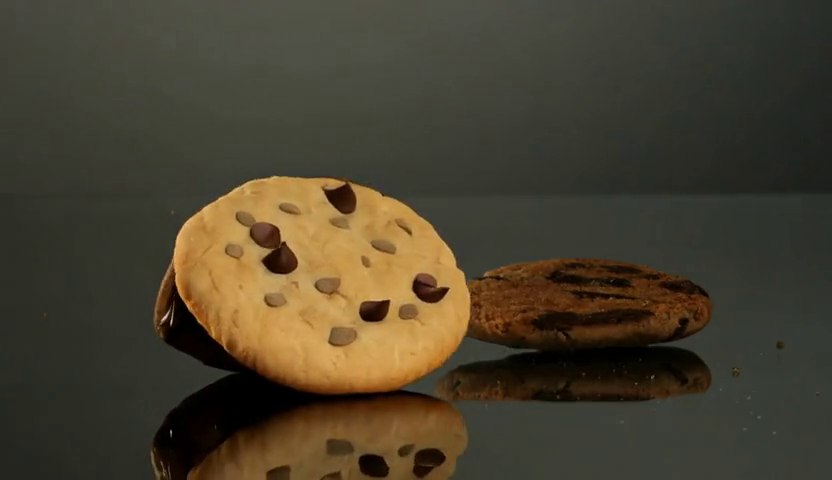}
        & \frameimg{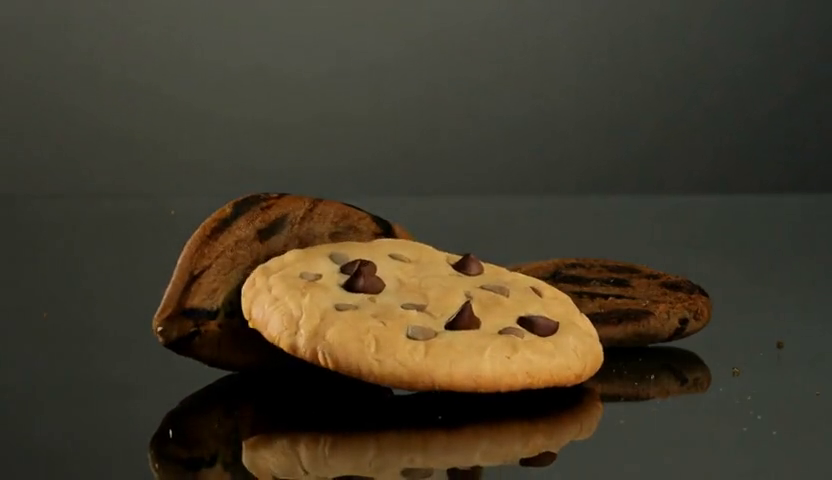}
    \end{tabular}

    \par\vspace{5pt}
    \noindent\rule{\linewidth}{0.4pt}
    \par\vspace{5pt}

    \begin{tabular}{
        @{}c@{\hspace{4pt}}
        c@{\hspace{2pt}}c@{\hspace{2pt}}c
        @{\hspace{4pt}}|@{\hspace{4pt}}
        c@{\hspace{2pt}}c@{\hspace{2pt}}c@{}
    }
    
        & \multicolumn{3}{
            @{}>{\centering\arraybackslash}
            p{\dimexpr3\fw+4pt\relax}@{}
        }{\scriptsize\itshape A small smooth grey stone is dropped from above. It enters the water with a small splash and ripples, sinks quickly and steadily through the water with a few bubbles trailing behind, and comes to rest on the bottom of the glass. The water settles.}
        & \multicolumn{3}{
            @{}>{\centering\arraybackslash}
            p{\dimexpr3\fw+4pt\relax}@{}
        }{\scriptsize\itshape A red ball rolls along a table, rolls off the edge and falls to the floor}
        \\[2pt]

        \methodlabel{Pretrained}
        & \frameimg{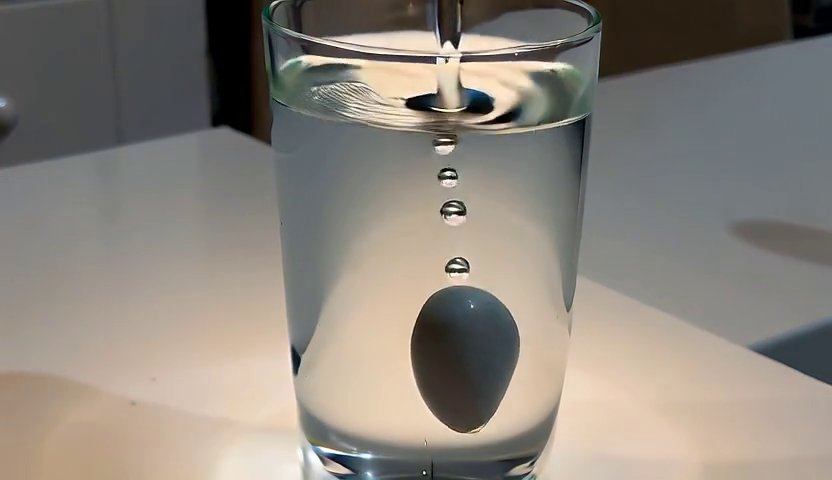}
        & \frameimg{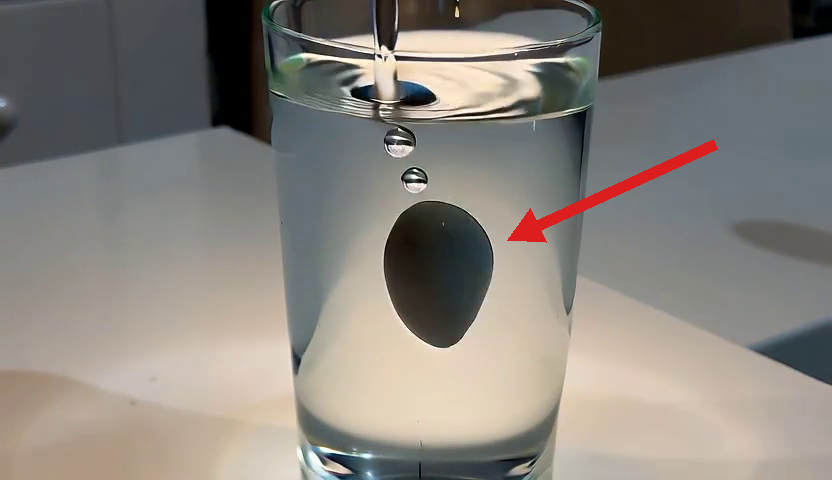}
        & \frameimg{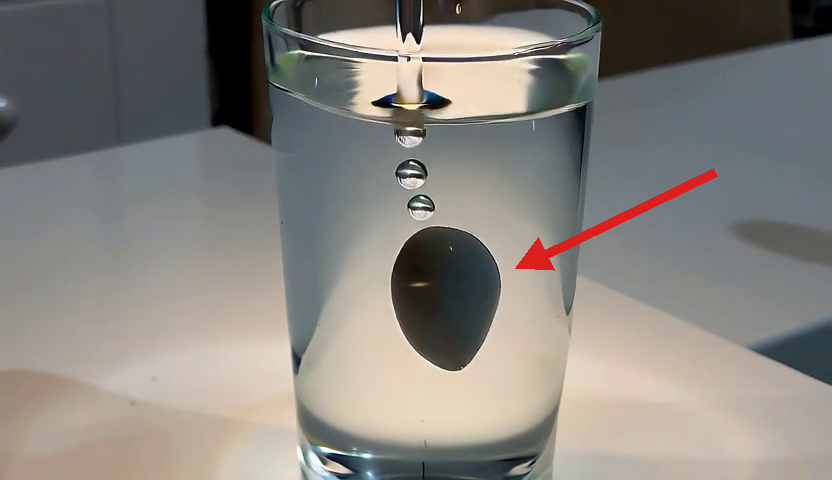}
        & \frameimg{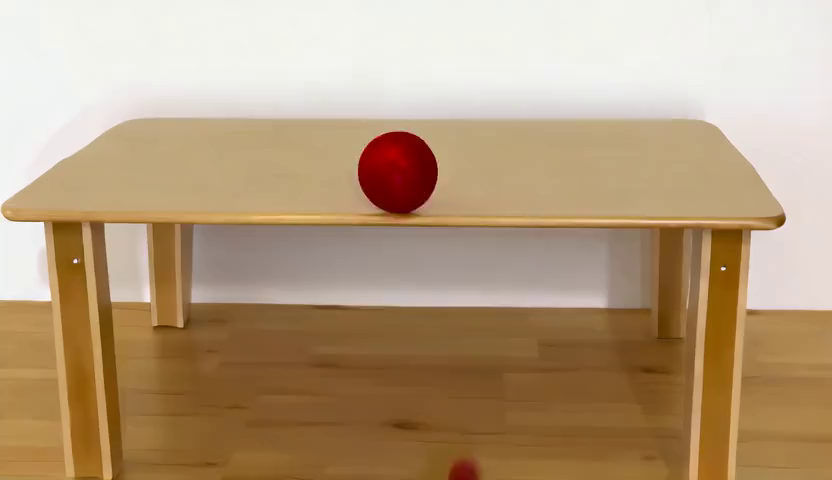}
        & \frameimg{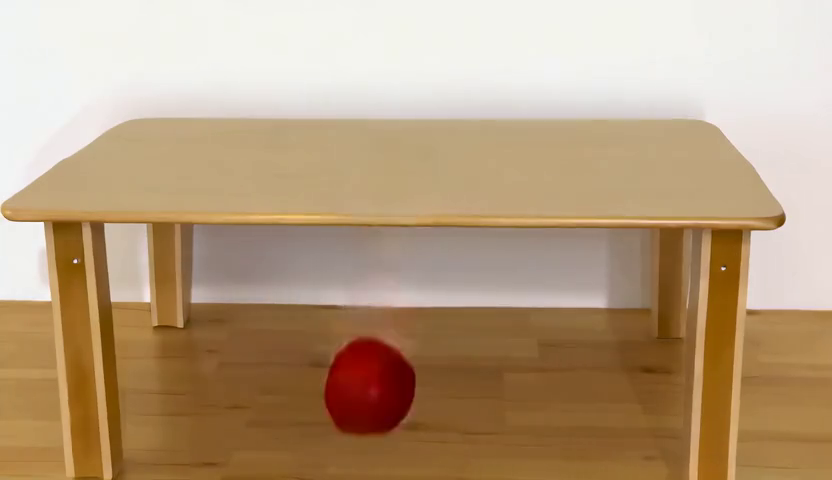}
        & \frameimg{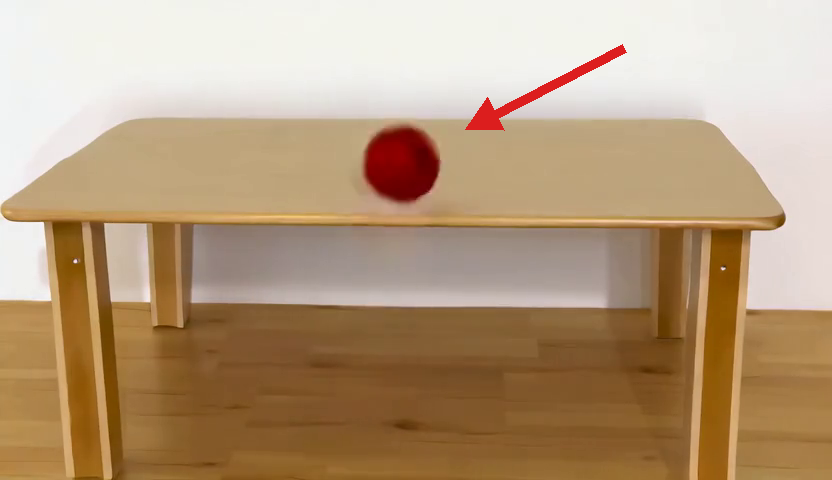} \\[1pt]

        \methodlabel{\methodname{} (ours)}
        & \frameimg{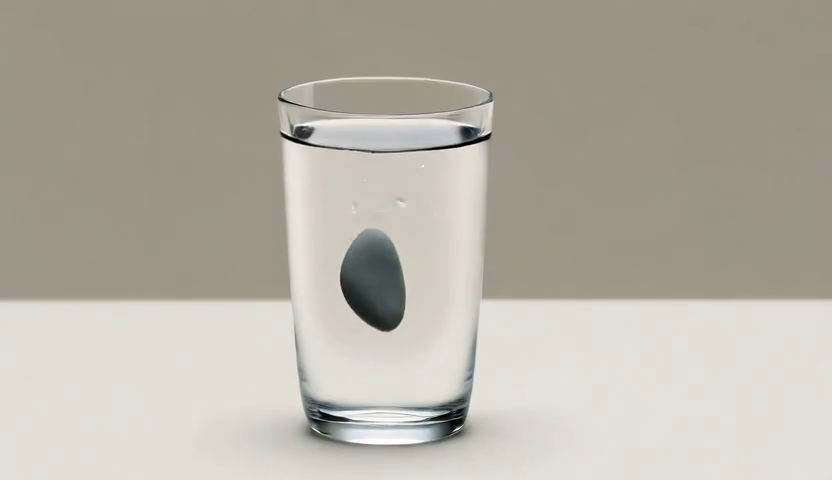}
        & \frameimg{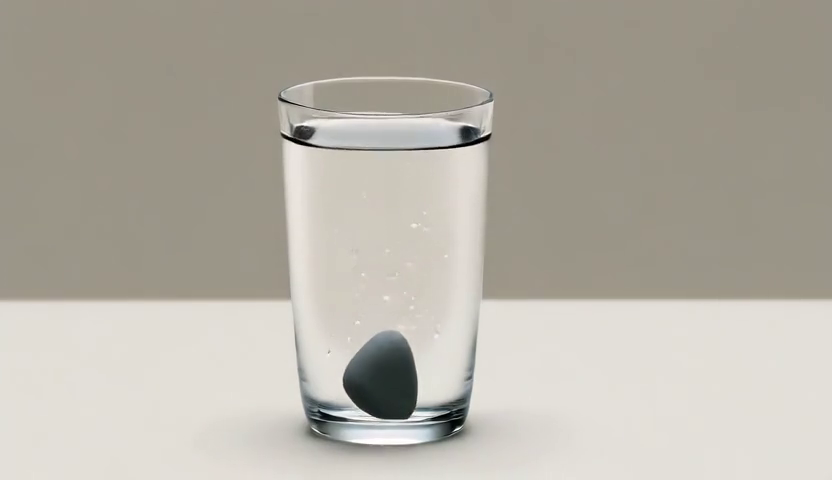}
        & \frameimg{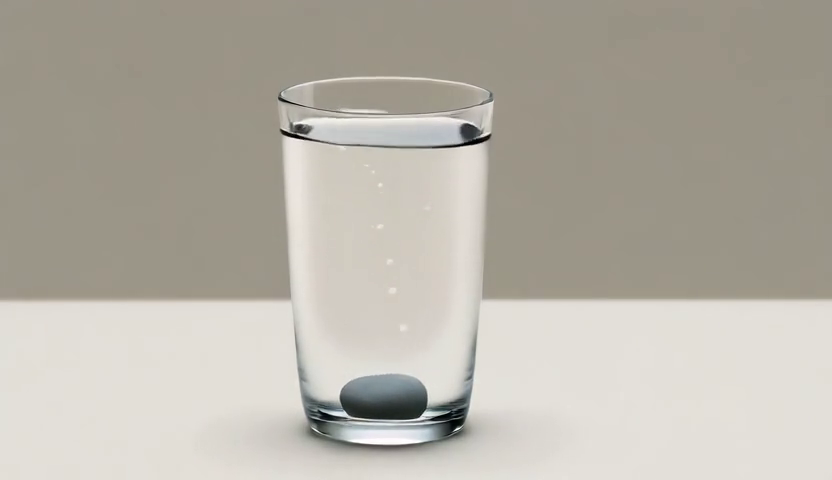}
        & \frameimg{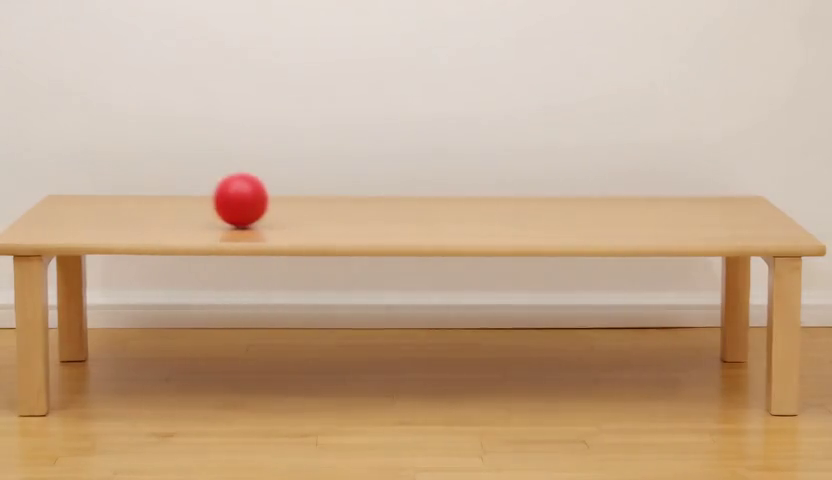}
        & \frameimg{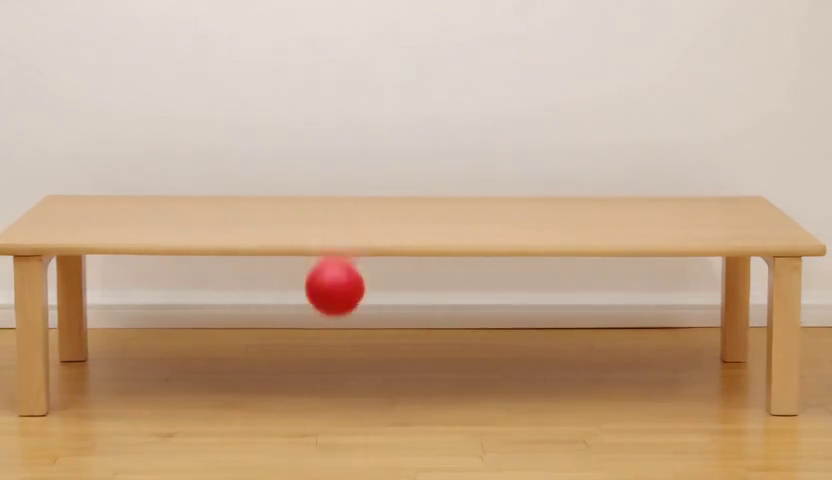}
        & \frameimg{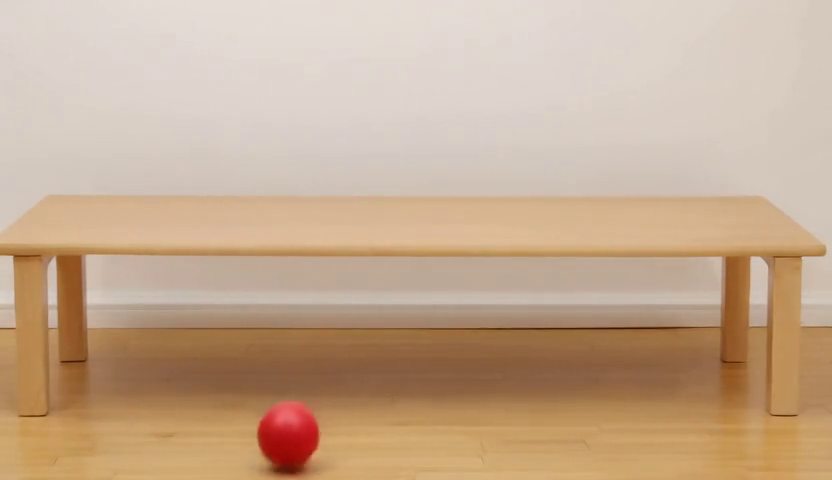}
    \end{tabular}

    \par\vspace{4pt}

    \begin{tabular}{
        @{}c@{\hspace{4pt}}
        c@{\hspace{2pt}}c@{\hspace{2pt}}c
        @{\hspace{4pt}}|@{\hspace{4pt}}
        c@{\hspace{2pt}}c@{\hspace{2pt}}c@{}
    }
        & \multicolumn{3}{
            @{}>{\centering\arraybackslash}
            p{\dimexpr3\fw+4pt\relax}@{}
        }{\scriptsize\itshape  A clear glass jug tilts in from the top of the frame and pours a smooth stream of water into the glass. The water level rises steadily with small bubbles and swirls until the glass is full, then the jug tilts back and the pouring stops.}
        & \multicolumn{3}{
            @{}>{\centering\arraybackslash}
            p{\dimexpr3\fw+4pt\relax}@{}
        }{\scriptsize\itshape  An empty clear drinking glass stands near the edge of the table. A hand brushes the glass; it tips over the edge, falls straight down to the floor, hits the tiles and shatters into many sharp glass pieces that scatter outward across the floor and come to rest.}
        \\[2pt]

        \methodlabel{Pretrained}
        & \frameimg{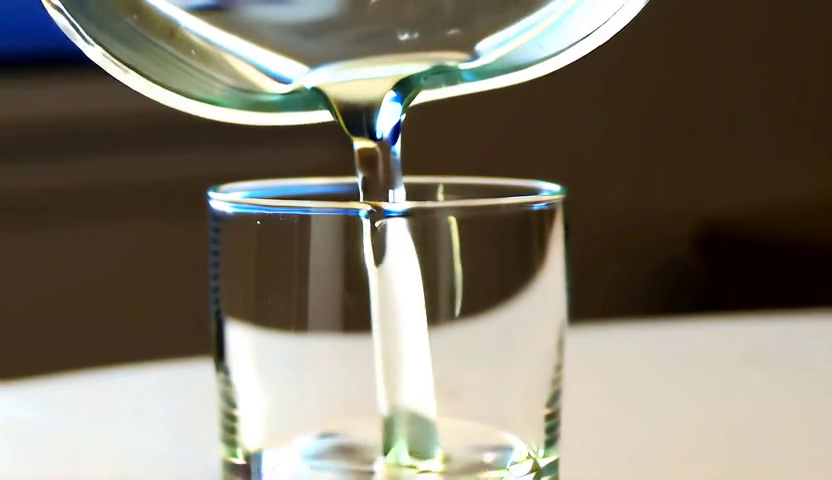}
        & \frameimg{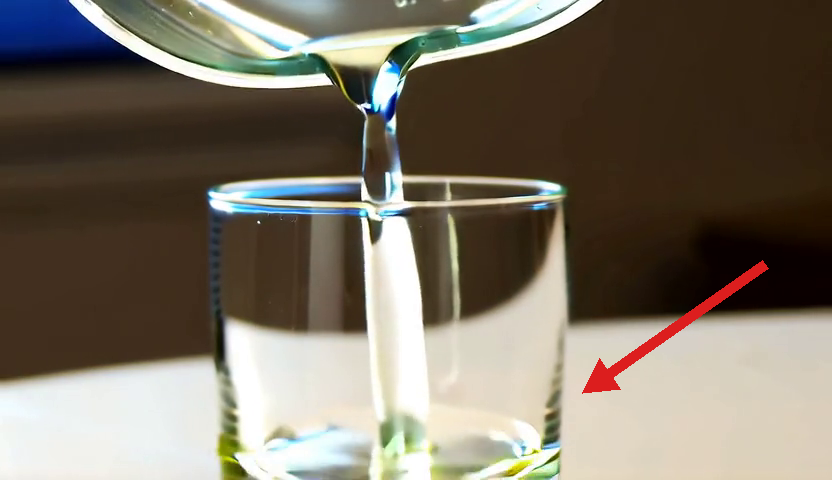}
        & \frameimg{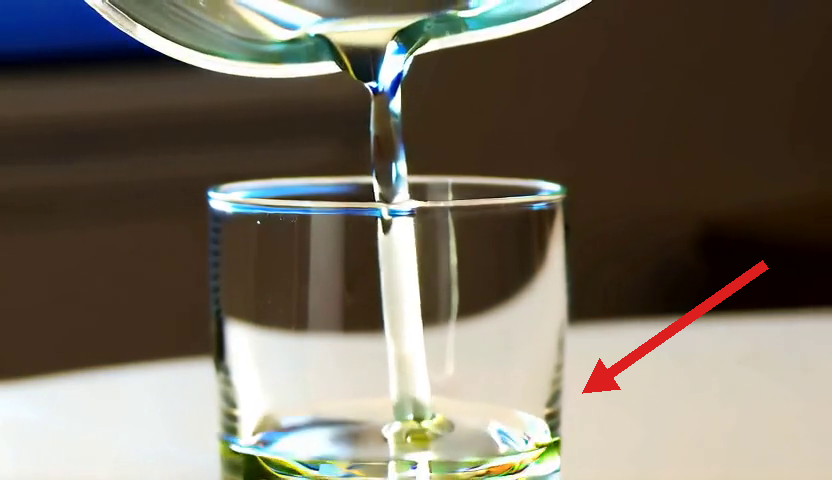}
        & \frameimg{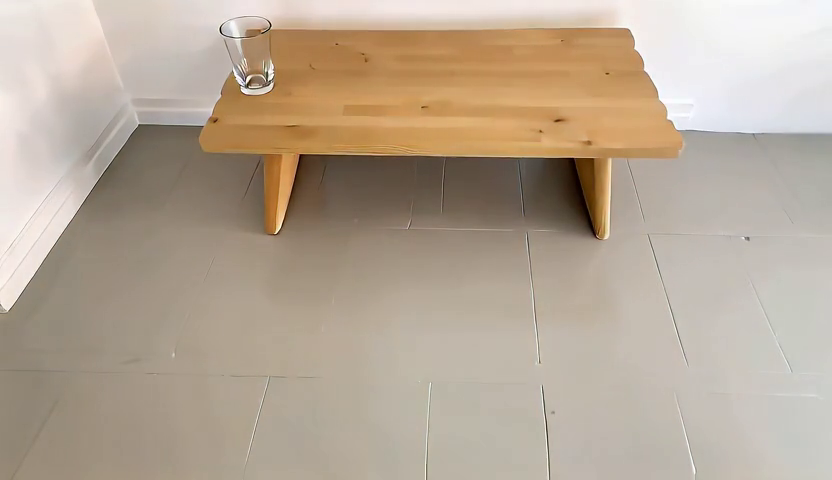}
        & \frameimg{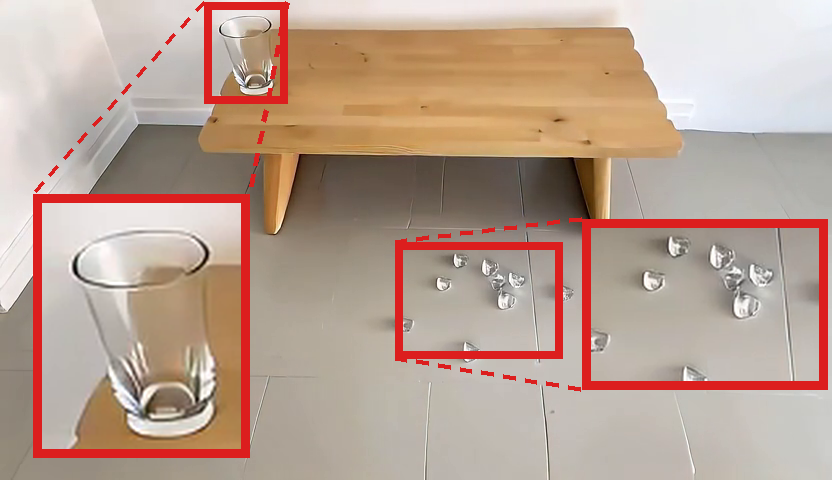}
        & \frameimg{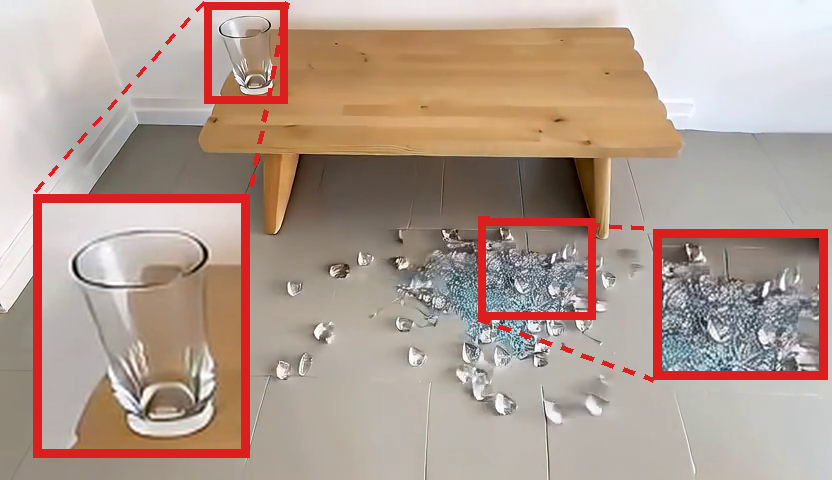} \\[1pt]

        \methodlabel{\methodname{} (ours)}
        & \frameimg{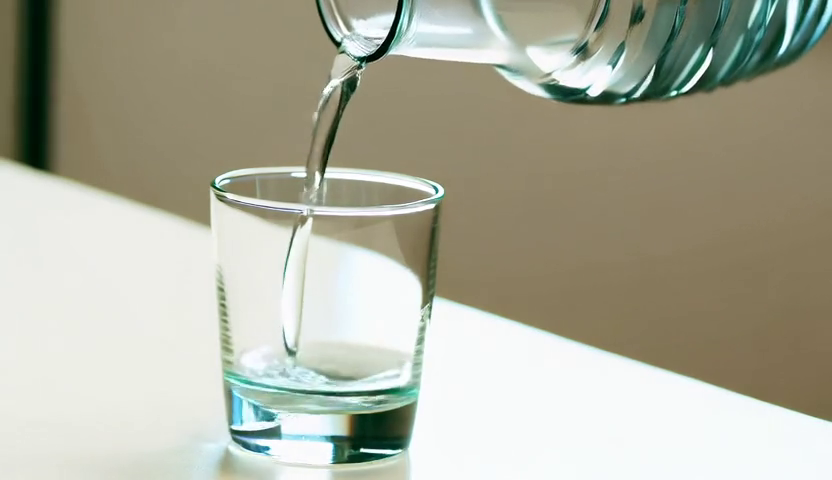}
        & \frameimg{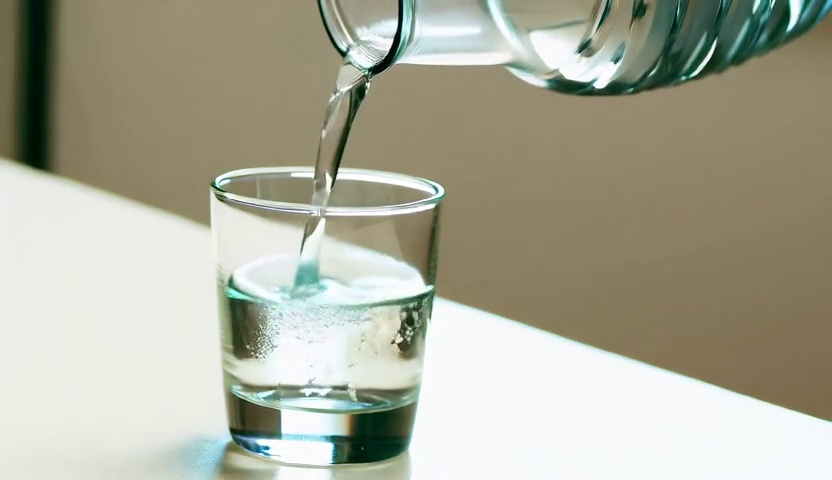}
        & \frameimg{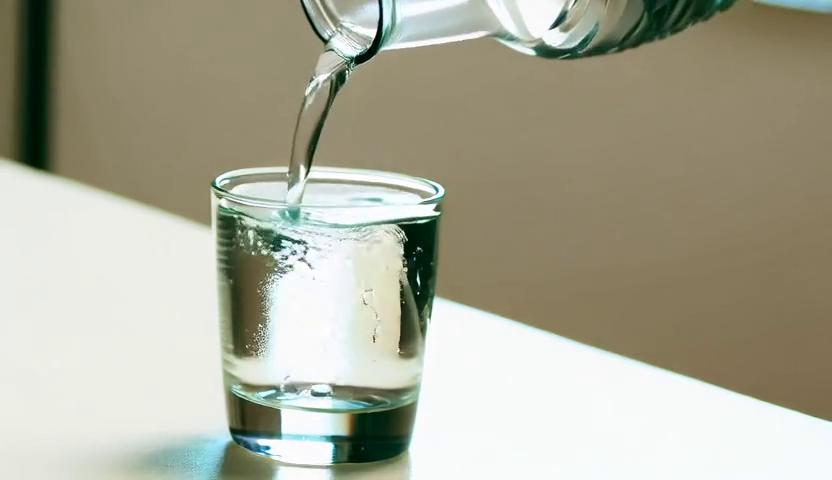}
        & \frameimg{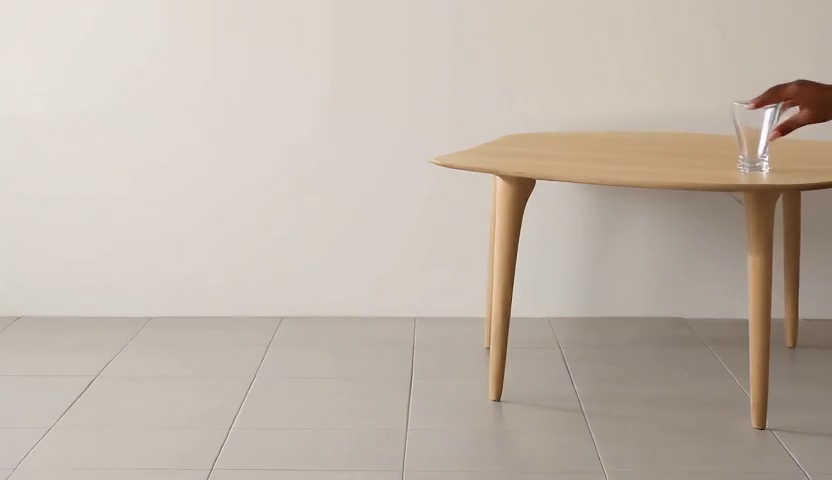}
        & \frameimg{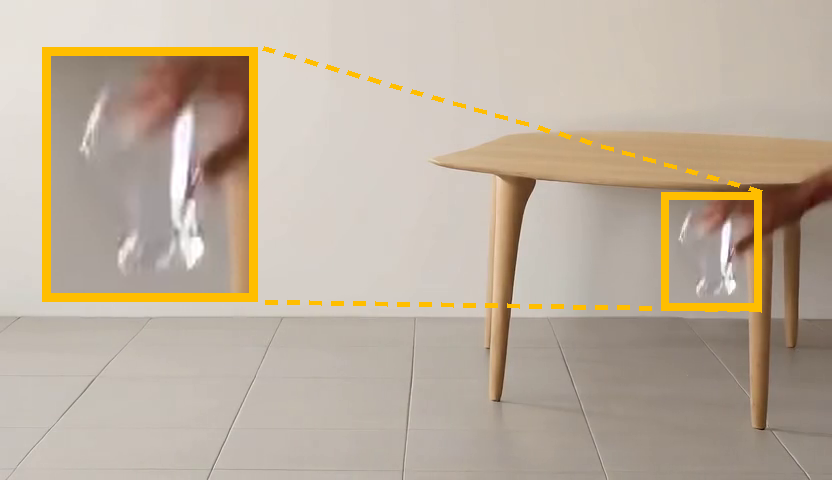}
        & \frameimg{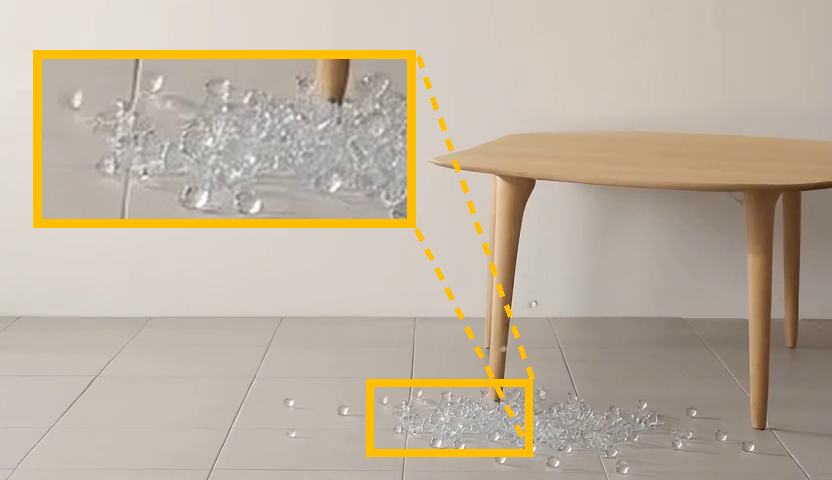}
    \end{tabular}

    \caption{\textbf{In-the-wild inference.}
    We show samples for in-the-wild I2V (top) and T2V (bottom) scenarios. For I2V, we collect images from the internet as context (green border). Red squares or arrows highlight inconsistencies. In both cases, \methodname{} improves physical plausibility over the pretrained Cosmos (Pretrained), suggesting generalization to physical commonsense.}
    \label{fig:qualitative}
\end{figure*}

\vspace{-5px}
\paragraph{In-the-wild inference}
We also show in-the-wild examples for both T2V and I2V.
For I2V, we collect input frames from the web.
In both setups, we use an LLM (Opus 4.8) to generate prompts describing scenes highlighting physical commonsense.
These examples highlight improvements in physical plausibility over the pretrained Cosmos-2B, despite its training on millions of real-world videos~\cite{cosmos}.
For I2V, for instance, the motion of the turbine (top left) illustrates more plausible rigid-body dynamics.
The red paint example (top right) further demonstrates plausible fluid dynamics \textit{beyond the training distribution}, considering we trained on simple rigid-body scenarios from PhyCo.
These results suggest that the temporal consistency learned from the teacher can transfer to more diverse scenes.
For T2V, we observe similar improvements.
For instance, the pretrained model fails to render the consequences of a glass shattering (bottom right), leaving the glass on the table even after shards appear on the floor. Additionally, it does not raise the level of water (bottom left). Instead, \methodname{} has plausible outputs, with the glass shattering and the water rising.

\vspace{-5px}\paragraph{General video quality.}
Although our evaluation focuses on physical plausibility, it is also crucial to assess whether training preserves good video quality.
To this end, we evaluate on VBench and VBench-I2V for T2V and I2V.
Both evaluate visual and temporal quality (Quality), complemented by prompt adherence for T2V (Semantic) and input-image consistency for I2V (I2V).
As shown in Table~\ref{tab:vbench}, \methodname{} and VideoREPA with V-JEPA 2 achieve comparable performance, with both improving over the pretrained Cosmos baseline in both setups.
These results indicate that our gains in physical plausibility do not come at the expense of general video quality, consistent with a regularizing effect of feature guidance.
Notably, \methodname{} achieves the highest VBench Semantic score (79.76), suggesting that its lower SA scores relative to VideoREPA on VideoPhy and VideoPhy2 do not reflect a deficit in prompt adherence.

\subsection{Analysis and ablations}

\paragraph{Interpolation and physics} We provide additional evidence on the interpolation task capturing better physics. To do so, we run the LikePhys PPE evaluation~\cite{likephys} for physical plausibility on the pretrained Cosmos, and our teacher with increasing $K$. We run this on non-keyframes. In Table~\ref{fig:teacher-ppe}, we report PPE decrease with higher $K$, suggesting that interpolation brings a meaningful physical commonsense signal. Details and visualization of the teacher's outputs are in the appendix.

\newsavebox{\abfig}
\newlength{\abrow}
\newcommand{\abstrut}{\rule[-0.35\abrow]{0pt}{\abrow}}

\begin{table}[t]
    \centering
    \footnotesize
    \renewcommand{\arraystretch}{1.08}
    \captionsetup[subtable]{font=footnotesize,skip=3pt}

    \begin{subtable}[b]{0.40\columnwidth}
        \centering
        \includegraphics[width=\linewidth]{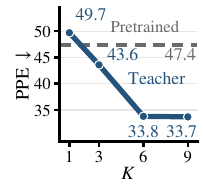}
        \caption{Teacher PPE.}
        \label{fig:teacher-ppe}
    \end{subtable}\hfill
    \begin{subtable}[b]{0.26\columnwidth}
        \centering
        \begin{tabular}{@{}c@{\hspace{6pt}}c@{}}
            \multicolumn{2}{c}{\textbf{\textit{PhyCo}}} \\
            \toprule
            $K$ & \textbf{Overall}$\uparrow$ \\
            \midrule
            3  & 34.5 \\
            6  & 34.8 \\
            \textbf{9} & \textbf{36.4} \\
            12 & 31.8 \\
            15 & 32.5 \\
            \bottomrule
        \end{tabular}
        \par\vspace*{21pt}
        \caption{Keyframes.}
        \label{tab:ablation-keyframes}
    \end{subtable}\hfill
    \begin{subtable}[b]{0.30\columnwidth}
        \centering
        \begin{tabular}{@{}c@{\hspace{6pt}}c@{}}
            \multicolumn{2}{c}{\textbf{\textit{PhyCo}}} \\
            \toprule
            \textbf{Block} & \textbf{Overall}$\uparrow$ \\
            \midrule
            15 & 29.16 \\
            \textbf{18} & \textbf{29.80} \\
            21 & 29.77 \\
            \bottomrule
        \end{tabular}
        \par\vspace*{21pt}
        \caption{DiT block.}
        \label{tab:ablation-block}
    \end{subtable}

    \caption{\textbf{Ablation studies.}
    Teacher PPE for different $K$~\subref{fig:teacher-ppe},
    and effects of the number of teacher keyframes
    \subref{tab:ablation-keyframes} and the block used for
    representation alignment~\subref{tab:ablation-block}.}
    \label{tab:ablation-keyframes-block}
\end{table}

\vspace{-5px}
\paragraph{Teacher-student setup}
We ablate the effects of our EMA-based training. With the same training configuration but frozen teacher model, \methodname{} yields 35.80 on Physics-IQ, versus 36.77 of the trained model with moving teacher. Let us highlight that already a simple teacher-student training outperforms all baselines not exploiting physical supervision at inference in Table~\ref{tab:i2v-quantitative}, proving the efficacy of interpolation as a guidance for physical plausibility.

\vspace{-5px}
\paragraph{Number of keyframes}
The number of keyframes $K$ used for the teacher model balances the realism of the reference video and the amount of prior information used for our training. In Table~\ref{tab:ablation-keyframes}, we study the effects of varying $K$ evaluating on PhyCo validation set. While lower $K$ still brings competitive performance, $K=9$ yields the best overall validation. Increasing $K$ further degrades performance. Regardless of improved PPE in Table~\ref{fig:teacher-ppe}, we believe this is due to the teacher network relying too much on ground truth information, and the interpolation task resulting in non informative features. We tuned for the best balance.

\vspace{-7px}
\paragraph{Feature block}
We additionally ablate the feature block in which we apply $\mathcal{L}_\text{rel}$, as shown in Table~\ref{tab:ablation-block}. We train for 1250 iterations for saving costs. While block 18 yields the best performance, note that applying the same loss on block 15 or 21 brings marginal differences. We believe this is due to the flexibility of our representation alignment: differently from VideoREPA, we do not need to learn a mapping between features of the video model and external foundation models representations. Instead, we can directly map any layer of the teacher, still extracting relevant feature evolution patterns. We believe this paves the way for alignment between multiple blocks, which we leave for future work.
\paragraph{}

%% file: sec/5_conclusions.tex
\vspace{-30px}
\section{Conclusions}
\label{sec:conclusions}

We presented \methodname{}, a self-distillation framework that transfers the benefits of keyframe interpolation to video generation without an external teacher.
I2V and T2V experiments show improved physical plausibility over the pretrained backbone and external representation alignment, while preserving video quality and suggesting transfer to unseen scenarios.
Future work will combine complementary guidance sources.
More broadly, our findings suggest that capabilities revealed by additional conditioning can support self-supervision for more reliable video generation.\looseness=-1

\section*{Acknowledgements}
This work was in-part supported by the Institute of Information \& communications Technology Planning \& Evaluation (IITP) grant funded by the Korean government (MSIT) (No. RS-2024-00457882, National AI Research Lab Project).

\section*{LLM Usage Statement}
We used OpenAI Codex and Anthropic Claude/Claude Code throughout development to assist with literature exploration, implementation and debugging of model and baseline code, data-processing and experiment scripts, and analysis of experimental outputs.
These tools also assisted with drafting and revising manuscript text and with designing and implementing paper diagrams and visualizations.
The authors retain responsibility for the methods, code, experimental results, citations, and final manuscript.

%% file: sec/X_suppl.tex
\clearpage
\appendix
\maketitlesupplementary

This appendix provides complementary evidence of the effectiveness of \methodname{}. Section~\ref{sec:supp-exps} reports additional experiments, Sections~\ref{sec:supp_data} and~\ref{sec:supp_impl} describe the data and implementation details, and Section~\ref{sec:supp-qual} shows more qualitative results. Videos are available on the \href{https://haiderzm.github.io/sophy/}{project page}.

\section{Additional experiments}
\label{sec:supp-exps}
\subsection{Different backbone}
We also test \methodname{} on Wan VACE 1.3B~\cite{wan2025,vace}, using its pretrained keyframe-conditioning mechanism to provide the interpolation teacher with $K=9$ keyframes. We follow the setup as for Cosmos for the rest of the parameters. For the pretrained model, SFT and \methodname{}, respectively, we obtain Overall scores of $16.64/39.79/\textbf{40.97}$ on PhyCo and $22.47/31.57/\textbf{31.91}$ on Physics-IQ. While more modest, the gains over SFT are consistent across the two benchmarks, showing adaptability to a different backbone with another conditioning mechanism for keyframe injection.

\subsection{Physics probes}
\label{sec:supp_probe}

We propose an additional experiment: inspired by~\cite{zhan2026inferring} we test whether the improved visual physical plausibility of our trained network is grounded in stronger physics-aware representations.

\paragraph{Setup.}
We use six PhyCo scenarios in which one physical parameter of the simulation is known for every clip: friction for a
block sliding on a platform, restitution for a ball dropped on a platform and for a ball rolling into a wall, the
stiffness $\mu$ of a soft cube hit by a ball and of a soft ball dropped on a platform, and the force pushing a brick.
Each scenario has 1{,}333 clips (1{,}066 for training the probe, 267 for testing). The captions do not mention these
parameters.

For every clip, we run the frozen video model once on the noised video (image-to-video, at one of five noise levels
$t$) and take the output of each DiT block, averaged over space, for the 19 generated latent frames. A probe is a
linear (ridge) regressor trained to predict the parameter from these features. For each model and noise level, we
choose the DiT block by 5-fold cross-validation on the training clips, and report the probe's $R^2$ on the test clips
(higher means the parameter is easier to read out of the features). A probe trained on shuffled labels reaches $R^2 \le 0.05$ in every scenario.

\begin{table}[t]
\centering
\small
\setlength{\tabcolsep}{3.5pt}
\begin{tabular}{lccccc}
\toprule
$t$ & 0.1 & 0.3 & 0.5 & 0.7 & 0.9 \\
\midrule
\multicolumn{6}{l}{\emph{Friction} (object $\times$ platform)} \\
Pre-trained & .946 & .932 & .898 & .833 & .369 \\
SoPhy       & \textbf{.956} & \textbf{.963} & \textbf{.934} & \textbf{.881} & \textbf{.549} \\

\midrule
\multicolumn{6}{l}{\emph{Ball drop} (ball $\times$ platform restitution)} \\
Pre-trained & .972 & .961 & .952 & .896 & .321 \\
SoPhy       & \textbf{.976} & \textbf{.976} & \textbf{.970} & \textbf{.940} & \textbf{.532} \\

\midrule
\multicolumn{6}{l}{\emph{Ball--wall collision} (ball $\times$ wall restitution)} \\
Pre-trained & .983 & .978 & .971 & .956 & .499 \\
SoPhy       & \textbf{.987} & \textbf{.987} & \textbf{.980} & \textbf{.972} & \textbf{.630} \\

\midrule
\multicolumn{6}{l}{\emph{Pushed brick} (force magnitude)} \\
Pre-trained & .793 & .812 & .788 & .714 & .083 \\
SoPhy       & \textbf{.797} & \textbf{.814} & \textbf{.795} & \textbf{.758} & \textbf{.238} \\

\midrule
\multicolumn{6}{l}{\emph{Soft cube} ($\log$ stiffness $\mu$)} \\
Pre-trained & .931 & .925 & .914 & .870 & \textbf{.448} \\
SoPhy       & \textbf{.935} & \textbf{.940} & \textbf{.943} & \textbf{.900} & .441 \\

\midrule
\multicolumn{6}{l}{\emph{Soft ball drop} ($\log$ stiffness $\mu$)} \\
Pre-trained & .717 & .686 & .607 & .423 & .017 \\
SoPhy       & \textbf{.732} & \textbf{.720} & \textbf{.680} & \textbf{.435} & \textbf{.050} \\

\bottomrule
\end{tabular}
\caption{\textbf{Physics probes.} Test $R^2$ of a ridge probe on all 19 latent frames for the main target of each
scenario, at each model's cross-validated best block. Best per column in \textbf{bold}.}
\label{tab:supp_probe}
\end{table}

\paragraph{Results.}
\cref{tab:supp_probe} shows the main target of each scenario. SoPhy is ahead in 29 of the 30 entries; the exception is
the soft cube at $t=0.9$, where both models are within $0.01$. For rigid-body parameters the gain grows with the noise
level. At low noise both models perform similarly. At $t=0.9$, where the input is almost pure noise, SoPhy improves the explained variance for friction
($0.37\rightarrow0.55$) and ball-drop restitution ($0.32\rightarrow0.53$), raises it by a quarter for ball--wall
restitution ($0.50\rightarrow0.63$) and nearly triples it for the applied force ($0.08\rightarrow0.24$). For deformable
objects the gain peaks at intermediate noise ($t=0.5$--$0.7$; up to $+0.07$ for stiffness) and vanishes at $t=0.9$,
where the soft ball's stiffness is not decodable by either model. Together, these suggest that the model trained with \methodname, alongside better visual quality for physical plausibility, possesses also a stronger representation of physical parameters with respect to the pretrained baseline.

\subsection{Distillation on non-keyframe frames only}
\label{sec:supp_nonkf}

In \methodname{} with the Cosmos backbone, the student is distilled towards the teacher at all latent frames, including the keyframes that
the teacher receives as input. To see whether the benefit comes from these keyframe positions or from the frames in
between, where the teacher has to generate the motion itself, we train a variant that applies the distillation loss
only to the latent frames that are not keyframes (11 of the 20), keeping everything else unchanged.

\begin{table}[h]
\centering
\small
\begin{tabular}{lcc}
\toprule
Model & PhyCo & Physics-IQ \\
\midrule
SFT            & 31.30 & 31.83 \\
\methodname{}, non-keyframe only & 34.87 & 36.17 \\
\methodname{}                    & \textbf{37.84} & \textbf{36.77} \\
\bottomrule
\end{tabular}
\caption{\textbf{Distillation on non-keyframe frames only (Cosmos).} Overall scores on PhyCo and Physics-IQ.}
\label{tab:supp_nonkf}
\end{table}

As shown in \cref{tab:supp_nonkf}, restricting the distillation to the non-keyframe frames keeps most of the gain on
Physics-IQ ($36.17$ versus $36.77$ for \methodname{}, and $+4.3$ over SFT) and about half of the
gain on PhyCo ($+3.6$ of $+6.5$). The frames the teacher interpolates between keyframes therefore carry most of the
physical signal that transfers to the student, while distilling the keyframe positions as well gives the best results.

\section{Data}
\label{sec:supp_data}

\paragraph{Training data (image-to-video).}
The data from PhyCo covers nine scenarios: ball drop (rigid, two variants, and soft), ball--wall collision, deformable cube, friction slide (free and with an applied force), Jenga under force, and pool table under force. Videos have a resolution of $832\times480$ at 24\,fps, and we use their first 77 frames for training. We sample videos from the PhyCo training split, using 24{,}000 distinct clips over training. For checkpoint selection, we use a validation set containing five clips per scenario. The held-out PhyCo test set contains 16--17 clips per scenario. Both sets are disjoint from the training clips. Each clip is paired with its corresponding PhyCo caption.

\paragraph{Training data (text-to-video).}
For text-to-video experiments, we construct a dataset of 17{,}994 captioned real-world clips depicting physical interactions, from two sources:
\begin{itemize}
    \item \textbf{WISA-80K} (11{,}032 clips). We retain categories corresponding to the physical phenomena covered by VideoPhy-2: rigid-body motion (3{,}070), liquid motion (2{,}508), collision (2{,}072), deformation (1{,}456), and elastic motion (1{,}374), along with smaller subsets of combustion (382) and gas motion (170). We exclude reflection, melting, solidification, and explosion. We further remove portrait and square videos, clips with large text overlays (text occupying more than $5\%$ of the frame), and clips whose captions describe static scenes. For liquid motion, we additionally exclude clips without a person or a pouring, stirring, or splashing action. We use the original WISA captions.
    \item \textbf{Panda-70M} (6{,}962 clips). We select clips based on captions describing physical events, covering seven groups: ball actions (1{,}620), pouring liquids (1{,}444), cooking (1{,}254), tool use (999), deformation (765), falling, rolling, and collisions (648), and heating or melting (232). We retain clips of 5--15\,s and use the original Panda captions.
\end{itemize}
All clips are processed to a resolution of $832\times480$ at 16\,fps, with 81 frames (approximately 5\,s) per clip. WISA clips already satisfy this format, while Panda clips are resized to cover the target resolution, center-cropped, resampled to 16\,fps, and cropped to their central 81 frames. We use the first 77 frames for training. The 10 WISA clips reserved for validation are excluded from the training set.

\paragraph{Evaluation data.}
For evaluation, we use the following datasets:
\begin{itemize}
  \item \textbf{Physics-IQ}: the original benchmark (66 scenarios $\times$ 3 views = 198 videos) with the
        original descriptions, conditioned on the switch frame; we score the 5\,s (120 frames at
        24\,fps) of each generation with the official code. 
  \item \textbf{PhyCo test150}: 150 held-out PhyCo clips, first-frame conditioned, scored with the Physics-IQ metrics
        against the ground-truth continuation.
  \item \textbf{VideoPhy} (344 test prompts) and \textbf{VideoPhy-2} (591 test prompts,
        using the benchmark's upsampled prompts), text-to-video.
 
\end{itemize}

\section{Implementation details}
\label{sec:supp_impl}

\paragraph{Cosmos-Predict2.5-2B.}
All models are LoRA fine-tunes (rank 32, $\alpha=32$) of the DiT's attention projections ($q,k,v$, output), MLP layers
and AdaLN modulation layers; the base weights are frozen. We use AdamW ($\beta=(0.9,0.999)$, $\epsilon=10^{-8}$, weight
decay $10^{-3}$, base learning rate $2^{-14.5}\approx4.3\times10^{-5}$) with Cosmos' linear schedule (500 warm-up steps,
then a linear decay from $0.5\times$ to $0.2\times$ the base rate over 20{,}000 steps), gradient clipping at 0.1 and
bfloat16. The batch is 4 clips (4 GPUs $\times$ 1 clip), 77 frames at $832\times480$ (20 latent frames). The student is
conditioned on the first frame. We use 35 steps for sampling, classifier-free guidance 7 and the default negative prompt, for all models.

\paragraph{Teacher initialization.}
We use 10 scenarios from the PhysicalAI-WorldModel Synthetic dataset, with 50 clips per scenario. These cover physical interactions such as bowling, billiards, dominoes, falling objects, and wrecking-ball collisions. We fine-tune for 2{,}000 steps using a batch size of 2 and 77 frames at a resolution of $832\times480$. The teacher is kept fixed for the first 1{,}000 student training steps and subsequently updated using the student's parameters.

\paragraph{Cost}
The extra computation per training step is one teacher forward pass on the same noisy input $z_t$
(without gradients) and the feature-matching loss on the output of one DiT block. Table~\ref{tab:supp_cost} compares
the time per training step of SFT and SoPhy for the same model, data, resolution, number of frames
and LoRA configuration, measured on the same GPU.

\begin{table}[h]
\centering
\small
\resizebox{\linewidth
}{!}{
\begin{tabular}{lccc}
\toprule
 & Time / step (s) & Relative & Peak memory (GB) \\
\midrule
SFT & 14.7 & 1.00$\times$ & 26.7 \\
\methodname           & 18.4 & 1.26$\times$ & 33.6 \\
\bottomrule
\end{tabular}}
\caption{\textbf{Training cost} per step on Cosmos-Predict2.5-2B, measured on our training setup: 4 NVIDIA RTX~6000 Ada
GPUs (48\,GB), one clip per GPU, 77 frames at $832\times480$.}

\label{tab:supp_cost}
\end{table}

Training \methodname for 6{,}000 steps on our setup (4 NVIDIA RTX~6000 Ada GPUs, one clip per GPU) takes about
31 hours (18.4\,s per step), compared with about 25 hours (14.7\,s per step) for SFT.
At inference, \methodname adds no cost: the keyframe teacher is used only during training, and the student is
conditioned on the first frame exactly like the base model. On Cosmos-Predict2.5-2B, generating a video (121 frames
at $832\times480$, 35 sampling steps, guidance 7) takes 390.1\,s with \methodname vs.\ 389.1\,s for the pre-trained
model on one RTX~6000 Ada GPU (median over the 198 Physics-IQ videos), with the same peak memory of 37.0\,GB.

\begin{figure*}[t]
\centering
\setlength{\tabcolsep}{2pt}
\renewcommand{\arraystretch}{0.6}
\begin{tabular}{@{}r@{\hspace{4pt}}c@{}}
{\scriptsize GT}    & \includegraphics[width=0.9\textwidth]{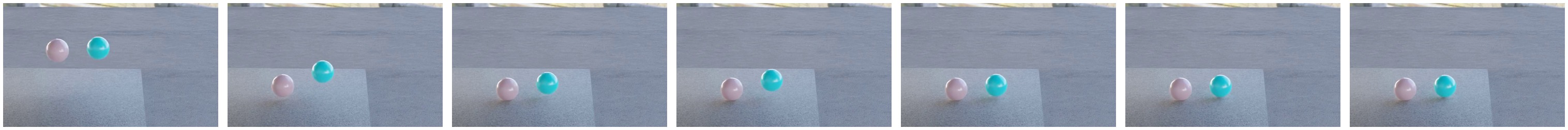}\\
{\scriptsize $K=1$} & \includegraphics[width=0.9\textwidth]{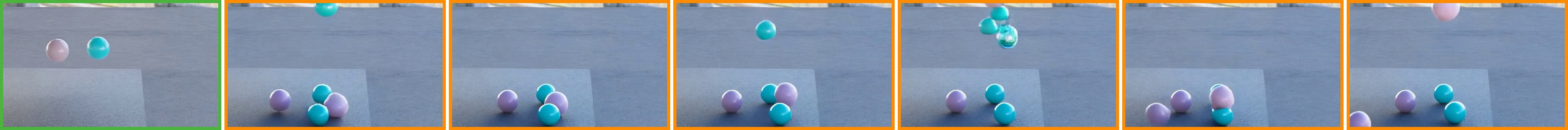}\\
{\scriptsize $K=3$} & \includegraphics[width=0.9\textwidth]{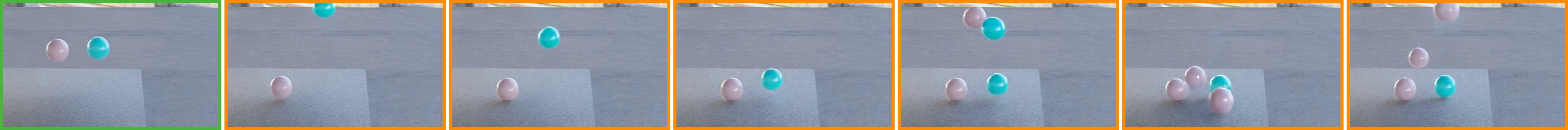}\\
{\scriptsize $K=6$} & \includegraphics[width=0.9\textwidth]{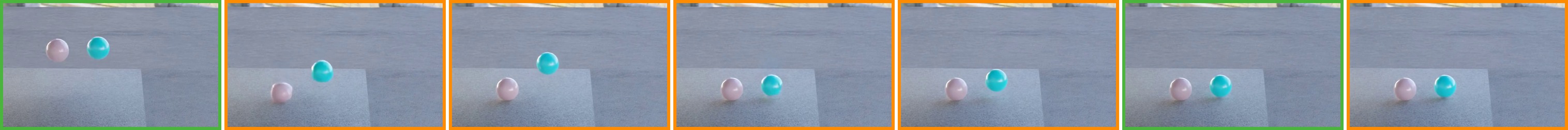}\\
{\scriptsize $K=9$} & \includegraphics[width=0.9\textwidth]{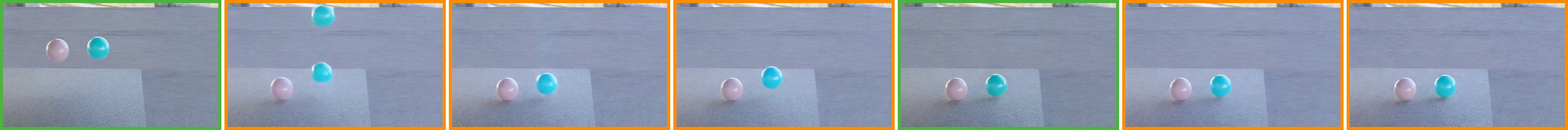}\\
\end{tabular}
\caption{\textbf{Teacher with fewer keyframes.} Ground truth and the teacher given $K$ ground-truth keyframe latents
(PhyCo two-ball drop; frames at 0, 0.5, 1, 1.5, 2, 2.5 and 3\,s). \textcolor[RGB]{75,180,60}{Green}: frame inside a
keyframe latent; \textcolor[RGB]{255,140,0}{orange}: generated. With $K=1$ (first frame only) the balls multiply and
change colour, and with $K=3$ extra balls appear mid-clip. With more keyframes the generated frames follow the ground
truth.}
\label{fig:supp_teacher_ksweep}
\end{figure*}

\paragraph{LikePhys evaluation}
Since LikePhys has no Cosmos pipeline, we adapt it to Cosmos' training setting: each $\sim$2\,s clip is sampled to
49 frames uniformly over its duration, resized to $832\times480$, and given fps tag 24 (real speed), which yields
13 latent frames. All videos use the LikePhys per-scenario prompt (identical for the valid and invalid versions), and
no classifier-free guidance is used. The loss is the unweighted rectified-flow velocity MSE, averaged over 10 noise
levels $t_i=(i+0.5)/10$ mapped through Cosmos' training timestep shift ($\sigma\in[0.21,0.99]$). One noise tensor is
drawn per (subgroup, noise level) and shared by all videos and models, so every comparison is paired.
The loss is computed only on latent frames that are not given as conditioning.
\Cref{fig:supp_teacher} shows outputs of the teacher with different keyframes. Given the ground-truth video at 9 latent positions, the teacher
generates the frames in between. On PhyCo we use the same 9 positions as in SoPhy's training; on Physics-IQ, whose clips
are longer, the 9 positions are spread evenly over the clip. The generated frames (orange) follow the ground-truth
motion closely: the balls fall, bounce and roll, the dominoes topple in sequence and the box is lowered over the ball as
in the real videos. This is the behaviour the student learns to match from the first frame alone. \Cref{fig:supp_teacher_ksweep}
shows the teacher with fewer keyframes. As expected, less keyframes for guidance yield lower adherence with ground truth, and corresponding lower physical plausibility.

\newcommand{\teacherrow}[2]{%
  \multicolumn{2}{l}{\small\emph{#2}}\\
  {\scriptsize GT}      & \includegraphics[width=0.9\textwidth]{figures/teacher/#1/gt.jpg}\\
  {\scriptsize Teacher} & \includegraphics[width=0.9\textwidth]{figures/teacher/#1/teacher.jpg}\\[4pt]}

\begin{figure*}[t]
\centering
\setlength{\tabcolsep}{2pt}
\renewcommand{\arraystretch}{0.6}
\begin{tabular}{@{}r@{\hspace{4pt}}c@{}}
\teacherrow{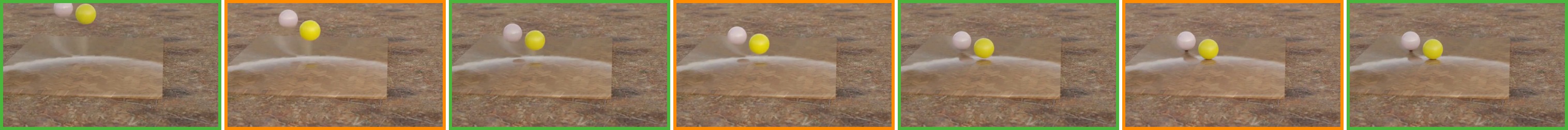}{PhyCo: ball drop (two balls)}
\teacherrow{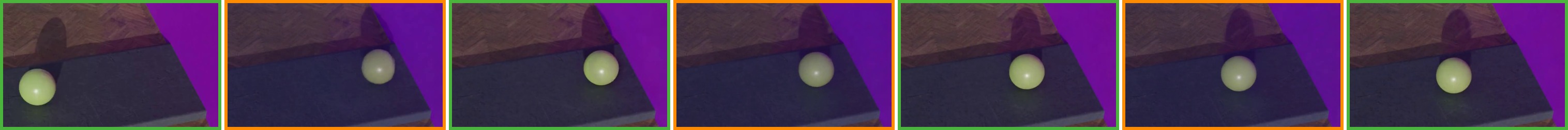}{PhyCo: ball--wall collision}
\teacherrow{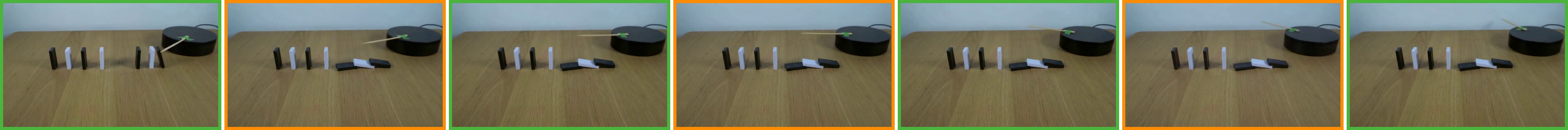}{Physics-IQ: dominoes}
\teacherrow{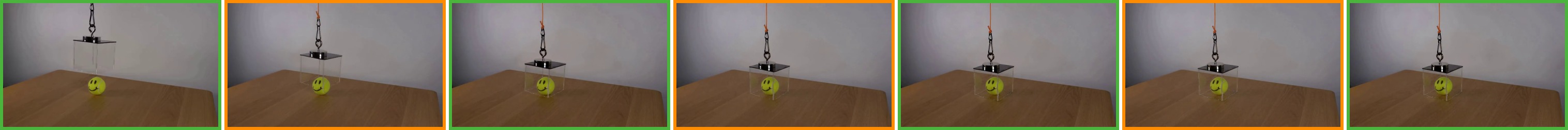}{Physics-IQ: box lowered over a ball}
\end{tabular}
\caption{\textbf{Keyframe teacher.} Ground truth (GT) and the teacher's output given 9 ground-truth keyframe latents.
PhyCo frames at 0, 0.6, 1.1, 1.3, 1.9, 2.5 and 3.1\,s; Physics-IQ frames at 0, 0.9, 1.8, 2.1, 3.1, 3.9 and 4.9\,s.
\textcolor[RGB]{75,180,60}{Green}: frame inside a keyframe latent (given to the teacher);
\textcolor[RGB]{255,140,0}{orange}: generated by the teacher.}
\label{fig:supp_teacher}
\end{figure*}

\def\pqdir{figures/supp_physics_iq}
\newlength{\pqw}\setlength{\pqw}{0.72\textwidth}   
\newcommand{\pqstrip}[2]{%
  \IfFileExists{\pqdir/#1/#2.jpg}%
    {\includegraphics[width=\pqw]{\pqdir/#1/#2.jpg}}%
    {\fcolorbox{gray}{gray!15}{\parbox[c][\dimexpr0.1125\pqw-2\fboxsep-2\fboxrule][c]{\dimexpr\pqw-2\fboxsep-2\fboxrule}%
      {\centering\scriptsize\ttfamily \pqdir/#1/#2.jpg}}}}

\newcommand{\pqlabel}[1]{%
  \raisebox{0pt}[0pt][0pt]{%
    \rotatebox[origin=lt]{90}{%
      \parbox[c]{0.55in}{%
        \centering\tiny #1%
      }%
    }%
  }%
}

\newcommand{\pqtimes}[4]{
  \parbox{\pqw}{\scriptsize
    \makebox[0.2\pqw]{cond.}\makebox[0.2\pqw]{+#1\,s}\makebox[0.2\pqw]{+#2\,s}%
    \makebox[0.2\pqw]{+#3\,s}\makebox[0.2\pqw]{+#4\,s}}}

\newcommand{\pqexample}[5]{%
  \noindent{\small #3}\par\vspace{1pt}
  \setlength{\tabcolsep}{2pt}
  \renewcommand{\arraystretch}{0.5}
  \begin{tabular}{@{}c@{\hspace{2pt}}c@{}}
    \pqlabel{GT} & \pqstrip{#1}{gt}\\
    \pqlabel{Pre-trained} & \pqstrip{#1}{pretrained}\\
    \pqlabel{SFT} & \pqstrip{#1}{sft}\\
    \pqlabel{VideoREPA w/ VideoMAE} & \pqstrip{#1}{videomae}\\
    \pqlabel{VideoREPA w/ V-JEPA} & \pqstrip{#1}{vjepa}\\
    \pqlabel{\textbf{SoPhy (Ours)}} & \pqstrip{#1}{ours}\\
  \end{tabular}\par
  \vspace{1pt}
  \noindent\parbox{\textwidth}{\scriptsize #4}\par
}

\section{Additional qualitative results}\label{sec:supp-qual}
\paragraph{Image-to-video}
\label{sec:supp_physiq}

We show three qualitative examples from each of the Physics-IQ and PhyCo benchmarks, comparing SoPhy with the pre-trained model, SFT, and VideoREPA with VideoMAE and V-JEPA. For Physics-IQ, we select scenarios that illustrate improvements in physical plausibility over the pre-trained model. For PhyCo, we show clips from the held-out test set where SoPhy achieves the largest score improvements over the best competing model. The first column shows the conditioning frame, while the remaining columns show later frames. Physics-IQ examples are shown in \cref{fig:supp_pq_1,fig:supp_pq_2} and PhyCo examples in
\cref{fig:supp_phyco_1,fig:supp_phyco_3}.

\begin{figure*}[p]
\centering
\pqexample{ball_hits_nothing}{}{A light-colored wooden coffee table with a few small objects on it including a tennis ball and a smaller red ball. An orange ball rolls out of a black pipe that is sitting on the table towards the right side.}
  {Pre-trained: a pipe appears from nowhere. SFT: the ball reverses and turns into a cup.
   VideoREPA w/ VideoMAE: the ball barely moves. VideoREPA w/ V-JEPA: the ball rolls the wrong way and stops.
   \textbf{SoPhy (Ours):} follows the ground-truth trajectory.}
  {}
\vspace{8pt}
\pqexample{transparent_box}{}{A clear acrylic box suspended from a cord hangs above a tennis ball with a smiley face drawn on it positioned on a wooden table. The box is lowered to cover the ball.}
  {Pre-trained and VideoREPA w/ V-JEPA: the box never comes down and stays above the ball.
   SFT and VideoREPA w/ VideoMAE: the box stays up, then only partly drops onto the ball late in the clip.
   \textbf{SoPhy (Ours):} the box is lowered over the ball and encloses it, as in the ground truth.}
  {}
  \caption{\textbf{Physics-IQ.} Additional qualitative examples.}
  \label{fig:supp_pq_1}
\end{figure*}

\begin{figure*}[p]
\centering
\pqexample{magnet_wrench}{}{A powerful magnet is placed on the table facing a black rotating platform that rotates clockwise. A small metal wrench is placed on the platform and is rotating towards the magnet.}
  {Pre-trained: the wrench keeps riding around on the platform and the lighting changes.
   SFT: the wrench keeps riding on the platform, ignoring the magnet.
   VideoREPA w/ VideoMAE: the wrench rides on the platform and then fades away.
   VideoREPA w/ V-JEPA: the wrench is pulled to the magnet and stays there.
   \textbf{SoPhy (Ours):} the wrench is pulled to the magnet and stays there.}
  {}
\caption{\textbf{Physics-IQ.} The first column is the conditioning frame; the remaining columns
are later frames of the generated video, at the same time points.}
\label{fig:supp_pq_2}
\end{figure*}

\def\pqdir{figures/supp_phyco}

\label{sec:supp_phyco}
\renewcommand{\pqdir}{figures/supp_phyco}
\begin{figure*}[p]
\centering
\pqexample{friction_slide}{}{A rectangular brick of mass 1kg is placed on a slab and given an initial velocity of 2m/s. This initial velocity makes it move along the slab in a straight fashion.}
  {Pre-trained: the block turns into a long red brick. SFT: the block grows and slides too far.
   VideoMAE and V-JEPA: the block keeps sliding and never stops where it should. SoPhy: the block stops
   close to the ground-truth position.}
  {}
\vspace{8pt}
\pqexample{ball_drop_1}{}{A ball falls onto the ground naturally due to gravity.}
  {Pre-trained: the ball grows, changes texture and bounces erratically. SFT and VideoMAE: the ball
   keeps bouncing high. V-JEPA: the ball comes to rest, then bounces up again by itself. SoPhy: the ball
   lands and stays, as in the ground truth.}
  {}
\caption{\textbf{PhyCo.} In each example the first column is the conditioning frame; the remaining
columns are later frames of the generated video, at the same time points for every row.}
\label{fig:supp_phyco_1}
\end{figure*}

\begin{figure*}[p]
\centering

\pqexample{ball_drop_2}{}{Three balls are dropped onto a platform with low restitution.}
  {Pre-trained: the scene distorts and the balls multiply. SFT and V-JEPA: the balls keep bouncing
   and change places. VideoMAE: extra balls appear. SoPhy: the three balls land and stay in place, as in
   the ground truth.}
  {}
\caption{\textbf{PhyCo.} In each example the first column is the conditioning frame; the remaining
columns are later frames of the generated video, at the same time points for every row.}
\label{fig:supp_phyco_3}
\end{figure*}

\paragraph{Qualitative results on real-world videos}
\label{sec:supp_i2v_stock}
\def\pqdir{figures/supp_i2v}
\newcommand{\isexample}[3]{%
  \noindent{\small #2}\par\vspace{1pt}
  \setlength{\tabcolsep}{2pt}
  \renewcommand{\arraystretch}{0.5}
  \begin{tabular}{@{}c@{\hspace{2pt}}c@{}}
    \pqlabel{Pre-trained} & \pqstrip{#1}{pretrained}\\
    \pqlabel{SFT} & \pqstrip{#1}{sft}\\
    \pqlabel{VideoREPA w/ VideoMAE} & \pqstrip{#1}{videomae}\\
    \pqlabel{VideoREPA w/ V-JEPA} & \pqstrip{#1}{vjepa}\\
    \pqlabel{\textbf{SoPhy (Ours)}} & \pqstrip{#1}{ours}\\
  \end{tabular}\par
  \vspace{1pt}
  \noindent\parbox{\textwidth}{\scriptsize #3}\par
}

To evaluate generalization beyond benchmarks, we show three examples from real-world stock video clips
(\cref{fig:supp_i2v_a,fig:supp_i2v_b}). We condition each model on the first frame and generate 77 frames at 24\,fps.

\begin{figure*}[p]
\centering
\isexample{ink_in_water}{A blob of black ink drops into clear water against a white background, spreading downward and outward in billowing, curling tendrils.}
  {Pre-trained: a white cup appears under the ink. SFT, VideoMAE and V-JEPA: the ink collects in a
   white blob at the bottom. SoPhy: the ink plume spreads down and outwards through the water.}
\vspace{8pt}
\isexample{water_sloshing}{Close-up of clear water sloshing inside a glass against a white background, the surface forming waves that splash against the side and settle again.}
  {Pre-trained: a column of water rises out of the surface. SFT, VideoMAE and V-JEPA: the wave
   barely moves. SoPhy: the wave travels on and the surface settles.}
\caption{\textbf{Real-world image-to-video (1/2).} Rows: pre-trained, SFT, VideoREPA w/ VideoMAE,
VideoREPA w/ V-JEPA, SoPhy (Ours).}
\label{fig:supp_i2v_a}
\end{figure*}

\begin{figure*}[p]
\centering
\isexample{box_jump}{A person in black sportswear on an outdoor green training court crouches, swings their arms and jumps up onto a low orange plyometric box, landing in a squat on top of it.}
  {SFT: the person crouches on the box. VideoMAE: the person lands straddling the edge of the box.
   SoPhy: the person jumps, lands on top of the box and stands up.}
\caption{\textbf{Real-world image-to-video (2/2).} Rows: pre-trained, SFT, VideoREPA w/ VideoMAE,
VideoREPA w/ V-JEPA, SoPhy (Ours).}
\label{fig:supp_i2v_b}
\end{figure*}

\paragraph{Text-to-video}
\label{sec:supp_videophy}
\def\pqdir{figures/supp_t2v}

\newcommand{\tvexample}[3]{%
  \noindent{\small\emph{``#2''}}\par\vspace{1pt}
  \setlength{\tabcolsep}{2pt}
  \renewcommand{\arraystretch}{0.5}
  \begin{tabular}{@{}c@{\hspace{2pt}}c@{}}
    \pqlabel{Pre-trained} & \pqstrip{#1}{pretrained}\\
    \pqlabel{VideoREPA w/ V-JEPA} & \pqstrip{#1}{vjepa}\\
    \pqlabel{\textbf{SoPhy (Ours)}} & \pqstrip{#1}{ours}\\
  \end{tabular}\par
  \vspace{1pt}
  \noindent\parbox{\textwidth}{\scriptsize #3}\par
}

We show three text-to-video examples from VideoPhy (\cref{fig:supp_vp1a,fig:supp_vp1b}) and VideoPhy-2
(\cref{fig:supp_vp2a,fig:supp_vp2b}), comparing the pre-trained model, VideoREPA with V-JEPA, and SoPhy. All models are evaluated using the same prompts. The corresponding generated videos are also available on the project page.

\begin{figure*}[p]
\centering
\tvexample{videophy_1}{Water flowing out from a pipe.}
  {V-JEPA: the water pours \emph{into} the pipe from above.
   Pre-trained: a thin trickle from a tap.
   SoPhy: a steady stream flows out of the pipe into the water.}
\vspace{8pt}
\tvexample{videophy_2}{Skateboard rolls swiftly over the bumpy sidewalk.}
  {Pre-trained: the board stays in place.
   SoPhy: the board rolls over the sidewalk under the rider's foot.}
\caption{\textbf{VideoPhy.} Rows: pre-trained, VideoREPA w/ V-JEPA, SoPhy (Ours).}
\label{fig:supp_vp1a}
\end{figure*}

\begin{figure*}[p]
\centering
\tvexample{videophy_3}{Water flows out of a silver faucet into a sink.}
  {Pre-trained: cartoon-like water falling into a drain.
   V-JEPA: a short, almost static stream.
   SoPhy: a continuous stream from the faucet into the sink.}
\caption{\textbf{VideoPhy.} Rows: pre-trained, VideoREPA w/ V-JEPA, SoPhy (Ours).}
\label{fig:supp_vp1b}
\end{figure*}

\begin{figure*}[p]
\centering
\tvexample{videophy2_1}{A surfer performs a sharp turn on their board, creating a spray of water.}
  {V-JEPA: the surfer flips in the air and then grows to several times their size.
   SoPhy: the surfer turns on the wave with a consistent size and spray.}
\vspace{8pt}
\tvexample{videophy2_2}{A luger's sled impacts a small snowbank at the edge of the track, causing a slight spray of snow.}
  {Pre-trained: a go-kart instead of a sled. V-JEPA: the sled turns into a snowboarder.
   SoPhy: the sled slides into the snow with a spray.}
\caption{\textbf{VideoPhy-2.} Rows: pre-trained, VideoREPA w/ V-JEPA, SoPhy (Ours).}
\label{fig:supp_vp2a}
\end{figure*}

\begin{figure*}[p]
\centering
\tvexample{videophy2_3}{A person wades through thick mud, their boots sinking deeply with each step, leaving distinct footprints.}
  {V-JEPA: the person crawls out of a mound of mud before walking.
   SoPhy: the boots sink into the mud with each step.}
\caption{\textbf{VideoPhy-2.} Rows: pre-trained, VideoREPA w/ V-JEPA, SoPhy (Ours).}
\label{fig:supp_vp2b}
\end{figure*}

\label{sec:supp_t2v_demo}
\def\pqdir{figures/supp_t2v_demo}
\newcommand{\tdexample}[3]{%
  \noindent{\small\emph{``#2''}}\par\vspace{1pt}
  \setlength{\tabcolsep}{2pt}\renewcommand{\arraystretch}{0.5}
  \begin{tabular}{@{}r@{\hspace{4pt}}c@{}}
    \pqlabel{Pre-trained}    & \pqstrip{#1}{pretrained}\\
    \pqlabel{VideoREPA w/ V-JEPA} & \pqstrip{#1}{vjepa}\\
    \pqlabel{\textbf{SoPhy(ours)}} & \pqstrip{#1}{ours}\\
  \end{tabular}\par\vspace{1pt}
  \noindent\parbox{\textwidth}{\scriptsize #3}\par}

We further show three text-to-video generations of everyday physical events (\cref{fig:supp_t2v_demo}) using prompts designed by us and refined with Claude Opus, comparing the pre-trained model, VideoREPA with V-JEPA, and SoPhy. The corresponding generated videos are available on the project page.

\begin{figure*}[t]
\centering
\tdexample{ice_cube}{An ice cube is dropped into a glass of orange juice, splashes and floats at the surface.}
  {Pre-trained and VideoREPA w/ V-JEPA: the liquid level does not rise when the cube enters the glass.
   SoPhy: the cube drops into the juice and floats.}
\vspace{6pt}
\tdexample{water_pour}{Water is poured from a clear jug into an empty glass until the glass is full.}
  {Pre-trained: water pours throughout, but the level in the glass does not rise. VideoREPA w/ V-JEPA: the glass fills
   with dark liquid. SoPhy: clear water fills the glass.}
\vspace{6pt}
\tdexample{stone}{A grey stone is dropped into a tall glass of water and sinks to the bottom.}
  {Pre-trained: the stone stops and floats in the middle of the water. VideoREPA w/ V-JEPA: a second stone appears,
   one in the water and one at the bottom. SoPhy: the stone sinks and comes to rest on the bottom of the glass.}
\caption{\textbf{Text-to-video demonstrations.} Rows: pre-trained, VideoREPA w/ V-JEPA, SoPhy.}
\label{fig:supp_t2v_demo}
\end{figure*}